%% file: main.tex
\documentclass[10pt]{article}

\usepackage{icml2027_local}
\usepackage{amsmath,amssymb,amsthm,mathtools}
\usepackage{booktabs}
\usepackage{graphicx}
\usepackage{xcolor}
\usepackage{colortbl}
\usepackage{algorithm}
\usepackage{algorithmic}
\usepackage{enumitem}
\usepackage{hyperref}

\hypersetup{
  colorlinks=true,
  linkcolor=blue!55!black,
  citecolor=blue!55!black,
  urlcolor=blue!55!black,
  pdftitle={Decoupling Time and State: Non-Autonomous Semi-Linear Caching for Diffusion and Flow Transformers},
  pdfauthor={Wenjie Chen, Yixin Wang, Wenqi Zeng, Li Zhou, Evgeny Burnaev, Jie Sun, Jinqiao Duan, Ting Gao}
}

\definecolor{oursbg}{RGB}{235,244,253}

\AtBeginDocument{\setlength{\abovedisplayskip}{3.6pt plus 1.0pt minus 1.0pt}\setlength{\belowdisplayskip}{3.6pt plus 1.0pt minus 1.0pt}}
\makeatletter
\renewcommand\paragraph{\@startsection{paragraph}{4}{\z@}{0.65ex \@plus0.15ex \@minus.15ex}{-0.6em}{\normalfont\normalsize\bfseries}}
\makeatother

\newtheorem{proposition}{Proposition}

\newcommand{\R}{\mathbb{R}}

\newcommand{\inner}[2]{\langle #1, #2 \rangle}
\newcommand{\klam}{\kappa_{\lambda}^2}
\newcommand{\Obar}{\bar{O}}
\newcommand{\Ibar}{\bar{I}}
\newcommand{\Nfc}{N_{\mathrm{fc}}}
\newcommand{\Fmac}{\mathcal{F}}

\begin{document}

\icmltitleblock
  {Decoupling Time and State: Non-Autonomous Semi-Linear Caching for Diffusion and Flow Transformers}
  {%
    {\small\bfseries
    Wenjie Chen$^{1,2,*}$,\hspace{0.4em}Yixin Wang$^{3,4,*}$,\hspace{0.4em}Wenqi Zeng$^{5}$,\hspace{0.4em}Li Zhou$^{5}$,\hspace{0.4em}Evgeny Burnaev$^{6}$,\hspace{0.4em}Jie Sun$^{5}$,\hspace{0.4em}Jinqiao Duan$^{7,8}$,\hspace{0.4em}Ting Gao$^{3,4,9,\dagger}$}\\[0.28em]
    {\scriptsize
    $^{1}$School of Mathematics, Sun Yat-sen University, Guangzhou, China \quad
    $^{2}$School of Sciences, Great Bay University, Dongguan, China\\
    $^{3}$School of Mathematics and Statistics, Huazhong University of Science and Technology, Wuhan, China \quad
    $^{6}$Skolkovo Institute of Science and Technology, Moscow, Russia\\
    $^{4}$Center for Mathematical Sciences, Huazhong University of Science and Technology, Wuhan, China \quad
    $^{5}$Huawei Technologies Ltd.\\
    $^{7}$Department of Mathematics and Department of Physics, Great Bay University, Dongguan, China\\
    $^{8}$Guangdong Provincial Key Laboratory of Mathematical and Neural Dynamical Systems, Dongguan, China\\
    $^{9}$Steklov-Wuhan Institute for Mathematical Exploration, Huazhong University of Science and Technology, Wuhan, China\\
    $^{*}$Equal contribution. \quad $^{\dagger}$Corresponding author: Ting Gao (\texttt{tgao0716@hust.edu.cn})}%
  }

\begin{abstract}
Training-free feature caching accelerates diffusion and flow-matching transformers by predicting skipped macro residuals $O_t = \Fmac(I_t, \mathbf{e}_t)$. Because reverse sampling integrates a \emph{non-autonomous} ODE $\mathrm{d}x/\mathrm{d}t = v(x(t), t)$, finite-difference probes show strong explicit time sensitivity and directional opposition across backbones, confounding raw spatial secants while leaving open-loop extrapolators blind to skipped-step state drift. We propose \textbf{SemiLinearCache}, a zero-calibration, zero-probe predictor per batch row on free inputs $(I_t, \mathbf{e}_t)$. Centered ridge extrapolation $(\Obar(t), \Ibar(t))$ first removes the open-loop trend with exact BF16 constant-anchor reproduction. A recursive rank-1 Good Broyden update then corrects only the closed-loop innovation $\delta r_{I,t} = I_t - \Ibar(t)$ without matrix inversion, selectively gated by ridge-projection retention $\klam(t) \le \cos^2\theta$ so $\Obar(t)$ incurs zero lag. Adding $1.25$\,ms per skip and zero extra peak allocated VRAM on FLUX.1-dev, one frozen predictor across five backbones leads all metrics on SD3.5-Large (up to $1.49\times$ iso-quality speedup), wins 18/18 BD-Latency comparisons on FLUX.1-dev and Wan2.1-1.3B, and achieves strong structural fidelity on DiT-XL/2 and SANA-600M, while open-loop extrapolation and direct step reduction remain competitive on smoother or lightweight models.
\end{abstract}

\section{Introduction}
\label{sec:intro}

Diffusion and rectified-flow transformers~\citep{peebles2023dit,lipman2023flow,liu2023rectified,flux2024,sd35large2024,wan2025wan} synthesize high-resolution images and videos, yet sequential sampling remains bottlenecked by repeated multi-billion-parameter evaluations. Training-free caching~\citep{ma2024deepcache,selvaraju2024fora,liu2025teacache,ma2025magcache,liu2025taylorseer,bu2026dicache,chung2026seacache,zhao2026resilphase} reduces full transformer calls ($\Nfc$) without retraining by predicting skipped residuals from cached history.

Despite rapid progress, training-free caches split along a fault line inherited from the \emph{non-autonomous} reverse-diffusion ODE $\mathrm{d}x/\mathrm{d}t = v(x(t), t)$. Along a trajectory $I(t)$, the macro transformer residual $O_t = \Fmac(I_t, \mathbf{e}_t)$ evolves via its total derivative:
\begin{equation}
  \frac{\mathrm{d}O}{\mathrm{d}t} \;=\; \underbrace{J_t}_{\text{explicit time drift}} \;+\; \underbrace{J_x\,\frac{\mathrm{d}I}{\mathrm{d}t}}_{\text{on-trajectory state drift}}.
  \label{eq:nonauto_first_order}
\end{equation}
Predicting $O_t$ at a skipped step therefore separates into an \emph{open-loop} trend predictable from past anchors alone, and a \emph{closed-loop innovation} revealed only once the skipped-step input $I_t$ arrives, capturing local curvature and rollout drift.

Existing predictors lack joint time detrending and closed-loop secant updates (Table~\ref{tab:taxonomy}), despite probes showing $46.1\%$--$67.9\%$ periodic ($46.9\%$--$75.0\%$ single-step) explicit time energy opposing state drift (cosine $-0.926$/$-0.790$ on SD3.5, Table~\ref{tab:app_exp27}). \emph{Zero-order reuse}~\citep{liu2025teacache,ma2025magcache,chung2026seacache} freezes $O_{a_{K-1}}$ with first-order lag. \emph{Open-loop extrapolators}~\citep{liu2025taylorseer,liu2026d2cache,zhao2026resilphase} fit $\mathrm{d}O/\mathrm{d}t$ yet ignore input innovation $\delta r_{I,t} = I_t - \Ibar(t)$: under curved classifier-free guidance (CFG) on SD3.5-8, omitting closed-loop correction raises LPIPS by $14.4\%$ ($0.3086$ to $0.3530^*$), increases FID2FC by $+1.86^*$ ($54.14$ to $56.00^*$), and lowers ImageReward by $-0.075^*$, while on DiT-14 it drops PSNR by $-2.43^*$\,dB and raises 50K FID by $+0.239$ ($2.634$ to $2.873$). \emph{Probe and hybrid caches}~\citep{bu2026dicache,son2026rfc} inspect skipped states (RFC combines temporal Taylor direction with input-conditioned magnitude and scheduling) without jointly detrending $(I_t, O_t)$ for recursive secants on $\delta r_{I,t}$. Stripping $(\Obar(t), \Ibar(t))$ first isolates $\delta r_{I,t}$.

We unify both components in \textbf{SemiLinearCache} per batch row on free inputs $(I_t, \mathbf{e}_t)$:
\begin{enumerate}[leftmargin=1.2em,itemsep=0.2pt,topsep=1pt]
  \item \textbf{Joint Detrending and Closed-Loop Broyden (\S\ref{sec:method_time}--\S\ref{sec:method_broyden}).} Centered ridge extrapolation $(\Obar(t), \Ibar(t))$ ($W{=}5, r{=}0.10$) strips the open-loop trend with exact BF16 constant-anchor reproduction. A regularized, finite-memory rank-1 Good Broyden update~\citep{broyden1965class} ($m_x{\le}4, \eta{=}0.85$) maps $\delta r_{I,t}$ without $N{\times}N$ inversion or $G_{\mathrm{dev}}^{-1}$ on $R_O$, beating batch multisecant by $-1.91^*$ FID2FC and $-0.020^*$ LPIPS on SD3.5-8.
  \item \textbf{Ridge-Projection Gate (\S\ref{sec:method_tr}).} $\klam(t) = \|H_\lambda \delta r_{I,t}\|_2^2/(\|\delta r_{I,t}\|_2^2{+}\varepsilon) \le \cos^2\theta$ gates off-subspace and weak modes while preserving $\Obar(t)$ (Propositions~\ref{prop:lebesgue}--\ref{prop:trust_region}).
  \item \textbf{Five-Backbone Benchmark (\S\ref{sec:exp}--\S\ref{sec:limitations}).} At $1.251$\,ms/skip ($0.83\%$ skip-only, $+0.0$\,MiB allocated on FLUX-10), one frozen predictor wins 18/18 BD-Latency comparisons on FLUX and Wan2.1, 24/24 on SD3.5 ($1.39\times$--$1.49\times$ IQS), leads SANA 6/8 NFC and DiT sFID BD-Latency, and isolates predictor vs.\ schedule across all five models.
\end{enumerate}

\section{Background and Problem Formulation}
\label{sec:background}

Consider a $T$-step deterministic diffusion or flow-matching sampler ($t \in \{0, \dots, T{-}1\}$) integrating $\mathrm{d}x/\mathrm{d}t = v(x(t), t)$. At each step, the backbone maps latent $x_t$ and timestep embedding $\mathbf{e}_t \in \R^{D_e}$ into a zero-cost macro input $I_t \in \R^N$ and transformer block residual $O_t = \Fmac(I_t, \mathbf{e}_t) \in \R^N$. Given a budget of $\Nfc$ refresh (\emph{anchor}) steps $\mathcal{A} = \{a_0 < \dots < a_{\Nfc-1}\}$, a zero-probe macro cache predicts $\hat{O}_t \approx O_t$ at every skipped step $t \notin \mathcal{A}$ strictly from $(I_t, \mathbf{e}_t)$ and cached anchor history without executing any transformer blocks.

\begin{table}[t]
\centering
\caption{\textbf{Mechanism taxonomy of training-free caching predictors} (extended literature review in Appendix~\ref{app:related}).}
\label{tab:taxonomy}
\setlength{\tabcolsep}{1.4pt}
\renewcommand{\arraystretch}{0.88}
\scriptsize
\begin{tabular}{@{}lccc@{}}
\toprule
Predictor Family & Time Extrap. & Skipped $I_t$ & Detrends $t$ \\
\midrule
Zero-order reuse (Tea/Mag/SeaCache) & No & Gate only & -- \\
Open-loop time (Taylor/Resil/D2) & Yes & No (open-loop) & -- \\
Probe/hybrid (DiCache, RFC) & Probe/Taylor & Yes & No \\
\rowcolor{oursbg} \textbf{SemiLinearCache (Ours)} & \textbf{Yes} & \textbf{Yes (closed-loop)} & \textbf{Yes} \\
\bottomrule
\end{tabular}
\end{table}

Table~\ref{tab:taxonomy} groups training-free caches by how they handle time and state. \emph{Zero-order reuse}~\citep{liu2025teacache,ma2025magcache,zhou2025easycache,chung2026seacache} gates refreshes while copying $O_{a_{K-1}}$. \emph{Open-loop extrapolators}~\citep{liu2025taylorseer,zheng2026foca,zheng2026hyca,feng2026hicache,liu2026d2cache,zhao2026resilphase} forecast along $t$ without inspecting $I_t$. \emph{Probe and hybrid caches}~\citep{bu2026dicache,son2026rfc} inspect skipped states (RFC pairs temporal Taylor direction with input-conditioned magnitude and scheduling) without jointly detrending $(I_t, O_t)$ for secant updates. Adapting quasi-Newton and Anderson acceleration~\citep{broyden1965class,walker2011anderson}, \emph{SemiLinearCache} detrends $(I_t, O_t)$ over a local $\mathbf{e}_t$ window ($W{=}5$) and corrects innovation in $O(WN)$ memory without probes or calibration.

\section{Method: SemiLinearCache}
\label{sec:method}

At each anchor $a_k \in \mathcal{A}$, SemiLinearCache observes $(I_{a_k}, \mathbf{e}_{a_k}, O_{a_k})$. All five architectures share one frozen predictor configuration: time window $W{=}5$, dimensionless time ridge $r{=}0.10$, innovation buffer $m_x{\le}4$, recursive forgetting $\eta{=}0.85$, spatial ridge $r_x{=}10^{-4}$, and floor $\varepsilon{=}10^{-12}$. Under batched or two-branch CFG inference (SD3.5, DiT, SANA, Wan2.1), every batch row $b \in \{0,\dots,B{-}1\}$ maintains its own anchor ring, FP64 Gram matrices, recursive Good Broyden state, and gate $\klam$, so unconditional and conditional branches never mix.

\subsection{Joint Open-Loop Time Extrapolation and Detrending}
\label{sec:method_time}

Given the $K \le W{=}5$ most recent anchors $\{(I_{a_j}, \mathbf{e}_{a_j}, O_{a_j})\}_{j=0}^{K-1}$ centered at $a_{K-1}$, let $\Delta E_j = \mathbf{e}_{a_j} - \mathbf{e}_{a_{K-1}}$ ($j{=}0,\dots,K{-}2$) and $\Delta \mathbf{e}_t = \mathbf{e}_t - \mathbf{e}_{a_{K-1}}$. Forming $(G_{\mathrm{time}})_{ij} = \inner{\Delta E_i}{\Delta E_j}$ and $(b_{\mathrm{time}})_i = \inner{\Delta E_i}{\Delta \mathbf{e}_t}$ in FP64, we solve the tiny $(K{-}1){\times}(K{-}1)$ scale-invariant ridge system with $\lambda_{\mathrm{time}} = r\operatorname{tr}(G_{\mathrm{time}})/(K{-}1) + \varepsilon$:
\begin{equation}
  (G_{\mathrm{time}} + \lambda_{\mathrm{time}} I_{K-1})\,\tilde{w} = b_{\mathrm{time}}, \qquad w_{K-1} = 1 - \sum_{j=0}^{K-2} \tilde{w}_j, \label{eq:w_time}
\end{equation}
enforcing exact partition of unity $\sum_{j=0}^{K-1} w_j = 1$ in FP64. Both baselines are evaluated in \emph{centered difference form}:
\begin{align}
  \Obar(t) &= O_{a_{K-1}} + \sum_{j=0}^{K-2} \tilde{w}_j (O_{a_j} - O_{a_{K-1}}), \nonumber\\
  \Ibar(t) &= I_{a_{K-1}} + \sum_{j=0}^{K-2} \tilde{w}_j (I_{a_j} - I_{a_{K-1}}). \label{eq:Obar}
\end{align}
Unlike raw sums $\sum_j w_j O_{a_j}$, Eq.~\eqref{eq:Obar} guarantees \emph{exact constant-anchor reproduction} ($\Obar(t) \equiv c$ whenever $O_{a_j} \equiv c$) in BF16. Because $\Obar(t)$ already embeds the predictable state drift $J_x \Ibar(t)$ (Proposition~\ref{prop:exactness}), forming $\Ibar(t)$ with identical weights $\tilde{w}$ removes that shared open-loop trend from $I_t$. Offline FP64 screening (Appendix~\ref{app:evolution}) explains the choice of $\mathbf{e}_t$ and $(W{=}5, r{=}0.10)$: scalar 1D $\tau_t$ drives lifted $m{=}4$ Gram P95 condition numbers to $341$--$1{,}518$ ($2.4\times$--$5.0\times$ worse than $\mathbf{e}_t$), while wide windows ($W{=}16, r{=}10^{-2}$) reach $449$--$1{,}151$ and induce Runge oscillations ($-3.76$\,dB on Wan2.1).

\begin{proposition}[Windowed Ridge Conditioning and Weight-Norm Stability]
\label{prop:lebesgue}
Let $G_{\mathrm{time}} \succeq 0$ have mean eigenvalue $\bar{\sigma} = \operatorname{tr}(G_{\mathrm{time}})/(K{-}1) > 0$. Under Eq.~\eqref{eq:w_time} with $r > 0$,
\begin{equation*}
  \kappa(G_{\mathrm{time}} + \lambda_{\mathrm{time}} I) \le 1 + \tfrac{K-1}{r}, \quad
  \|w\|_2 \le 1 + \sqrt{K}\,\tfrac{\|\Delta \mathbf{e}_t\|_2}{2\sqrt{r\bar{\sigma}}},
\end{equation*}
bounding the $\ell_1$ Lebesgue constant by $\|w\|_1 \le \sqrt{K}\|w\|_2$. For $W{=}5$ ($K{\le}5$) and $r{=}0.10$, $\kappa \le 41$ universally even when raw $\kappa(G_{\mathrm{time}}) \gg 10^4$, and Eq.~\eqref{eq:Obar} satisfies exact constant-anchor reproduction in BF16.
\end{proposition}

\subsection{Closed-Loop Innovation Good Broyden Update}
\label{sec:method_broyden}

At skipped step $t$, $\delta r_{I,t} = I_t - \Ibar(t)$ is the \emph{input innovation}, representing the component of the current latent state unforeseen by the open-loop baseline. Whenever a new anchor $a_k$ arrives ($K{\ge}2$), we causally record its leave-past-out prediction error \emph{before} inserting $a_k$ into the time ring,
\begin{equation}
  r_{I,k} = I_{a_k} - \Ibar_{\mathrm{prev}}(t_{a_k}), \qquad r_{O,k} = O_{a_k} - \Obar_{\mathrm{prev}}(t_{a_k}), \label{eq:dev_pair}
\end{equation}
and push $(r_{I,k}, r_{O,k})$ into a FIFO buffer $(R_I, R_O)$ of size $m \le m_x = 4$, incrementally updating its $m{\times}m$ FP64 Gram matrix $(G_{\mathrm{dev}})_{ij} = \inner{r_{I,i}}{r_{I,j}}$.

Batch multisecant normal equations $R_O G_{\mathrm{dev}}^{-1} R_I^\top \delta r_{I,t}$ amplify noise under near-collinear innovations (Table~\ref{tab:app_phase0}), and even ridge-regularized batch multisecant trails recursive Good Broyden on identical SD3.5-8 anchors ($-1.91^*$ FID2FC, $+0.46^*$\,dB, $-0.020^*$ LPIPS at equal latency, Table~\ref{tab:app_sd35_matched}). We instead update a low-rank local Jacobian $J_{m-1}$ via our regularized, finite-memory rank-1 Good Broyden adaptation~\citep{broyden1965class} from $J_{-1} = 0$ with forgetting $\eta{=}0.85$ and ridge $\lambda_k = r_x \|r_{I,k}\|_2^2 + \varepsilon$:
\begin{align}
  J_k &= \eta J_{k-1} + \frac{(r_{O,k} - \eta J_{k-1} r_{I,k})\, r_{I,k}^\top}{\|r_{I,k}\|_2^2 + \lambda_k}, \nonumber\\
  J_{m-1}\delta r_{I,t} &= \sum_{j=0}^{m-1} c_j\, r_{O,j}. \label{eq:rec_broyden}
\end{align}
Each rank-1 step adjusts $J$ only along $r_{I,k}$ and decays stale history by $\eta{=}0.85$. By induction, computing $c \in \R^m$ requires $O(m^3)$ FP64 operations purely from $G_{\mathrm{dev}}$ and $b_{\mathrm{dev}} = R_I^\top \delta r_{I,t}$, with no $N{\times}N$ storage or inversion and no $G_{\mathrm{dev}}^{-1}$ applied to $R_O$ (time weights and $\klam$ solve only $\le 4{\times}4$ regularized FP64 systems).

\input{generated_tables/tab_main_flagship.tex}
\begin{figure*}[t]
  \centering
  \includegraphics[width=0.83\textwidth]{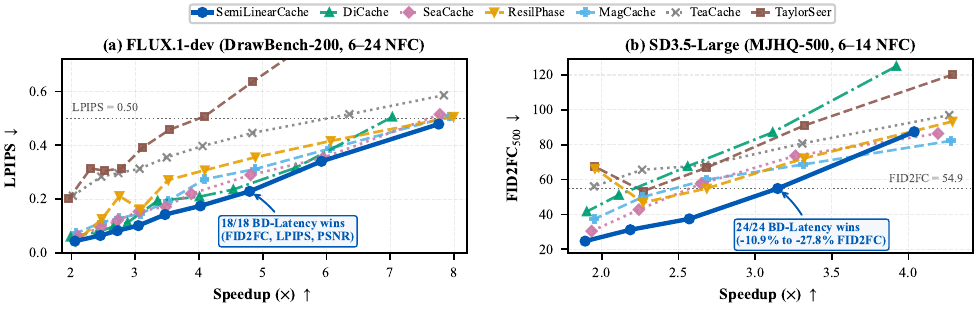}
  \caption{\textbf{Same-GPU even-NFC Pareto frontiers on high-resolution text-to-image backbones.} \textbf{(a)} FLUX.1-dev (6--24 NFC, $2.06\times$--$7.76\times$): 18/18 BD-Latency wins on FID2FC, LPIPS ($-8.59\%$ to $-54.03\%$), and PSNR ($1.28\times$--$2.19\times$ IQS at $\text{LPIPS}{\le}0.50$). \textbf{(b)} SD3.5-Large (6--14 NFC, $1.89\times$--$4.04\times$): 24/24 BD-Latency wins ($-10.91\%$ to $-27.77\%$ FID2FC, $1.39\times$--$1.49\times$ IQS at $\text{FID2FC}_{500}{\le}54.9$).}
  \label{fig:pareto}
\end{figure*}

\subsection{Ridge-Regularized Projection Retention (\texorpdfstring{$\klam$}{kappa\_lambda\string^2})}
\label{sec:method_tr}

Because $J_{-1}{=}0$, every update in Eq.~\eqref{eq:rec_broyden} satisfies $\operatorname{row}(J_{m-1}) \subseteq \mathcal{S}_I = \operatorname{span}(R_I)$, so $J_{m-1}\delta r_{I,t} = J_{m-1}\Pi_{\mathcal{S}_I}\delta r_{I,t}$ ignores $\delta r_{I,t}^\perp$. When $\delta r_{I,t}$ rotates outside $\mathcal{S}_I$ or excites only weakly supported singular directions of $R_I$, trusting $J_{m-1}$ risks overshoot, whereas global damping $g<1$ blurs $\Obar(t)$. Defining $H_\lambda := R_I(R_I^\top R_I + \lambda_p I_m)^{-1}R_I^\top$ with $(G_{\mathrm{dev}} + \lambda_p I_m)p = b_{\mathrm{dev}}$ ($\lambda_p = r_x\operatorname{tr}(G_{\mathrm{dev}})/m + \varepsilon$ in FP64), we gate \emph{only} the state update by the \emph{ridge-regularized projection retention}:
\begin{align}
  \klam(t) &= \frac{\|H_\lambda \delta r_{I,t}\|_2^2}{\|\delta r_{I,t}\|_2^2 + \varepsilon} = \frac{p^\top G_{\mathrm{dev}} p}{\|\delta r_{I,t}\|_2^2 + \varepsilon} \in [0, 1], \nonumber\\
  \hat{O}_t &= \Obar(t) + \klam(t)\sum_{j=0}^{m-1} c_j\, r_{O,j}. \label{eq:pred_final}
\end{align}
With thin SVD $R_I = U\Sigma V^\top$, $H_\lambda = U\operatorname{diag}(\sigma_i^2/(\sigma_i^2{+}\lambda_p))U^\top$ satisfies $0 \preceq H_\lambda \preceq \Pi_{\mathcal{S}_I}$, yielding $\klam(t) = \sum_i (\frac{\sigma_i^2}{\sigma_i^2+\lambda_p})^2(u_i^\top \delta r_{I,t})^2/(\|\delta r_{I,t}\|_2^2{+}\varepsilon) \le \cos^2\theta(\delta r_{I,t}, \mathcal{S}_I)$. This single scalar screens off-subspace rotation and suppresses ill-conditioned historical modes ($\sigma_i^2 \lesssim \lambda_p$) while keeping $\Obar(t)$ unattenuated.

\begin{proposition}[Exactness Limit and Perturbed Recursion]
\label{prop:exactness}
Let $\Fmac(I, \mathbf{e}) = g(\mathbf{e}) + J_x I + \xi(I, \mathbf{e})$ with $\delta\xi_t := \xi(I_t, \mathbf{e}_t) - \sum_{j=0}^{K-1} w_j \xi(I_{a_j}, \mathbf{e}_{a_j})$.
\textbf{(a)}~For any deployed $(r, r_x, \eta)$,
\begin{align*}
  \|\hat{O}_t - O_t\|_2 &\le \Big\|\sum_{j=0}^{K-1} w_j g(\mathbf{e}_{a_j}) - g(\mathbf{e}_t)\Big\|_2 + \|\delta \xi_t\|_2 \\[-1pt]
  &\quad + \klam(t)\|(J_{m-1} - J_x)\delta r_{I,t}\|_2 \\[-1pt]
  &\quad + (1 - \klam(t))\|J_x \delta r_{I,t}\|_2.
\end{align*}
\textbf{(b)}~With $q_k := r_{O,k} - J_x r_{I,k}$, as $r_x, \varepsilon \to 0, \eta \to 1$ (skipping $r_{I,k}{=}0$), $E_k := J_x - J_k$ obeys $E_k = E_{k-1}(I - P_k) - q_k r_{I,k}^\top / \|r_{I,k}\|_2^2$ ($P_k = r_{I,k}r_{I,k}^\top/\|r_{I,k}\|_2^2$). If $g$ is affine, $\xi \equiv 0$, $r \to 0$, and both $\Delta\mathbf{e}_t \in \operatorname{span}(\Delta E)$ and $\Delta\mathbf{e}_{a_k} \in \operatorname{span}(\Delta E_{\mathrm{prev},k})$ hold for every non-zero FIFO pair, then $q_k{=}0$, $E_{m-1} = J_x\prod_{k=0}^{m-1}(I - P_k)$, and $\hat{O}_t = O_t$ \emph{exactly} for $\delta r_{I,t} \in \operatorname{span}(r_{I,m-1})$ (or any $\delta r_{I,t} \in \mathcal{S}_I$ when $\{r_{I,k}\}$ are orthogonal).
\end{proposition}
Under time-varying $J_x(t)$, the drift $(J_x(t) - J_x(a_k))r_{I,k}$ enters $q_k$, motivating $\eta{=}0.85 < 1$ to decay stale secants. Propositions~\ref{prop:lebesgue}--\ref{prop:trust_region} provide analytical design properties rather than nonlinear rollout convergence bounds.

\begin{proposition}[Selective Ridge-Projection Scaling vs.\ Global Damping]
\label{prop:trust_region}
Let $e_t^{\mathrm{time}} = \Obar(t) - O_{a_{K-1}}$ and $e_t^{\mathrm{dev}} = J_{m-1}\delta r_{I,t} = J_{m-1}\Pi_{\mathcal{S}_I}\delta r_{I,t}$. Global damping $O_{a_{K-1}} + g(e_t^{\mathrm{time}} + e_t^{\mathrm{dev}})$ ($g \in [0,1)$) incurs lag $(1-g)\|e_t^{\mathrm{time}}\|_2$ even when $\Obar(t)$ is exact. Eq.~\eqref{eq:pred_final} incurs \emph{zero} time-baseline lag while bounding state amplification by $\klam(t)\|J_{m-1}\delta r_{I,t}\|_2 \le \|J_{m-1}\|_2 \cos^3\theta(\delta r_{I,t}, \mathcal{S}_I)\|\delta r_{I,t}\|_2$.
\end{proposition}
Full proofs (including $0 \preceq H_\lambda \preceq \Pi_{\mathcal{S}_I}$ and the $q_k$ recursion) appear in Appendix~\ref{app:proofs}.

\subsection{Implementation and Analytical Schedule Setup}
\label{sec:method_sched}

\paragraph{Matrix-free BF16 fusion (Algorithm~\ref{alg:slc}).}
Centered stacks $\Delta I, \Delta O \in \R^{B\times (K-1)\times N}$ stay in native dtype. Each skipped step executes three cuBLAS \texttt{baddbmm} calls: $\Obar = \texttt{baddbmm}(O_{a_{K-1}}, \tilde{w}, \Delta O)$, in-place $\delta r_{I,t} = (I_t - I_{a_{K-1}}).\texttt{baddbmm\_}(\tilde{w}, \Delta I, \alpha{=}-1)$, and in-place $\Obar.\texttt{baddbmm\_}(\klam c, R_O)$, allocating zero additional $[B,N]$ outputs. Inner products $(b_{\mathrm{dev}}, \|\delta r_{I,t}\|_2^2)$ use chunked FP32 accumulation with one GPU-to-CPU scalar synchronization per skip.

\paragraph{Analytical image schedule (\texttt{half\_tail\_free}).}
Our predictor works on any anchor grid (\S\ref{sec:exp_ablation}). For zero-calibration image deployment, stiffness $\gamma^2$ (giving DiT $1.19$, FLUX $7.25$, SD3.5 $13.25$, SANA $33.125$, and Wan2.1 $42.50$, Table~\ref{tab:app_anchors}) and \texttt{half\_tail\_free} ($\delta_{\max}{=}0.30$) are defined by
\begin{align}
  \gamma^2 &= \big(1 + f_{\mathrm{cfg}}(s_{\mathrm{eff}} - 1)^2\big)\,\alpha_{\mathrm{solver}}, \label{eq:gamma_sq}\\
  p &= \min\!\big(1{+}\tfrac{1}{2}\ln\max(\gamma^2, 1),\; \max(1, 0.30(\Nfc{-}1.5))\big), \label{eq:sched_p}\\
  a_0 &= 0,\;\; a_{u+1} = 1 + \operatorname{round}\!\big((T{-}1)(u / (\Nfc{-}1.5))^p\big), \label{eq:sched_a}
\end{align}
for $u{=}0,\dots,\Nfc{-}2$, producing strictly increasing anchors with $a_1{=}1$ locked and $a_{\Nfc-1}$ free. For video synthesis on Wan2.1, sustained late-step motion favors a locked-tail power-law grid at 12 and 15 NFC and a periodic tail ($[0..10]$ plus stride 4--5 to step 49) at 20 NFC.

\begin{algorithm}[t]
\caption{\textbf{SemiLinearCache} (per row, $W{=}5, r{=}0.10, m_x{=}4, \eta{=}0.85$)}
\label{alg:slc}
\scriptsize
\begin{algorithmic}[1]
\STATE \textbf{Init (per row $b$):} ring ($K{\le}5$), FIFO ($R_I, R_O, G_{\mathrm{dev}}, m{\le}4$).
\FOR{$t = 0, \dots, T-1$}
  \STATE Read zero-cost block-0 input $I_t$ and embedding $\mathbf{e}_t$.
  \IF{$t \in \mathcal{A}$}
    \STATE Evaluate full transformer $O_t = \Fmac(I_t, \mathbf{e}_t)$.
    \STATE \textbf{if} $K{\ge}2$: solve $\tilde{w}$ (Eq.~\eqref{eq:w_time}), form $(r_I,r_O)$ via \texttt{baddbmm\_}, push FIFO, update $G_{\mathrm{dev}}$ (1 sync).
    \STATE Push $(I_t, \mathbf{e}_t, O_t)$ ($K{\le}5$) and rebuild $\Delta I, \Delta O$, FP64 $G_{\mathrm{time}}$.
  \ELSE
    \STATE Solve $\tilde{w}$ (FP64) and compute $\Obar \leftarrow \texttt{baddbmm}(O_{a_{K-1}}, \tilde{w}, \Delta O)$.
    \IF{$m > 0$}
      \STATE $\delta r_{I,t} \leftarrow (I_t - I_{a_{K-1}}).\texttt{baddbmm\_}(\tilde{w}, \Delta I, \alpha{=}-1)$.
      \STATE Chunked FP32 dots $(b_{\mathrm{dev}}, \|\delta r_{I,t}\|_2^2)$ (1 sync), FP64 Good Broyden $c$ (Eq.~\eqref{eq:rec_broyden}) \& $\klam$ (Eq.~\eqref{eq:pred_final}) per row, $\Obar.\texttt{baddbmm\_}(\klam c, R_O)$.
    \ENDIF
    \STATE Return $\hat{O}_t \leftarrow \Obar$ ($1.251$\,ms/skip on FLUX-10).
  \ENDIF
\ENDFOR
\end{algorithmic}
\end{algorithm}

\section{Experiments}
\label{sec:exp}

\subsection{Experimental Setup and Baseline Protocol}
\label{sec:exp_setup}

\paragraph{Backbones, baselines, and timing protocol.}
We evaluate one frozen predictor ($W{=}5, r{=}0.10, m_x{=}4, \eta{=}0.85, r_x{=}10^{-4}$, Table~\ref{tab:app_anchors}) across five backbones (Table~\ref{tab:app_crosswalk}): \textbf{FLUX.1-dev}~\citep{flux2024} (DrawBench-200~\citep{saharia2022imagen} 6--24 NFC, 4-seed GenEval $N{=}2{,}212$~\citep{ghosh2023geneval}, MJHQ-2K~\citep{li2024mjhq}), \textbf{SD3.5-Large}~\citep{sd35large2024} (MJHQ-2K at 8 NFC, MJHQ-500 6--14 NFC), \textbf{Wan2.1-T2V-1.3B}~\citep{wan2025wan} (excluded from Phase-0, VBench-160~\citep{huang2024vbench}, 12/15/20 NFC), \textbf{DiT-XL/2}~\citep{peebles2023dit} (ImageNet-50K ADM~\citep{deng2009imagenet,dhariwal2021adm} plus 1K paired, 7--20 NFC), and \textbf{SANA-600M}~\citep{xie2025sana} (MJHQ-30K plus 2K paired, DPM++2M~\citep{lu2022dpmpp}, 4--12 NFC). Per backbone, all methods share one dedicated GPU (RTX PRO 6000D for FLUX.1-dev/SANA-600M, RTX A6000 for SD3.5-Large/Wan2.1-1.3B/DiT-XL/2) and pass exact full-step identity verification. We evaluate training-free 2025--2026 baselines (zero-calibration or budget-matched thresholds) per family---\texttt{Reuse} (TeaCache, MagCache, EasyCache, SeaCache), \texttt{Time} (TaylorSeer, D2Cache, ResilPhase, HiCache on FLUX-10 in Table~\ref{tab:app_flux_sens_hicache}), and \texttt{Space} (DiCache, RFC)---giving six symmetric FLUX/SD3.5 baselines (Table~\ref{tab:app_baseline_configs}), while adaptive step-size caches (e.g., SoftCache~\citep{malnick2026softcache}) alter the sampling grid outside our fixed-grid protocol. Metrics cover FID~\citep{heusel2017fid}, sFID~\citep{nash2021sfid}, FID2FC, PSNR, SSIM~\citep{wang2004ssim}, LPIPS~\citep{zhang2018lpips}, ImageReward~\citep{xu2023imagereward}, CLIPScore~\citep{radford2021clip,hessel2021clipscore}, HPSv2.0~\citep{wu2023hpsv2}, Overshoot\%, GenEval, and VBench. Across paired tests, $^*$ marks a 95\% paired bootstrap CI (1,000 draws, Appendix~\ref{app:proofs}) excluding zero (for FID2FC, $^*$ requires all three CIs [percentile, centered, basic] to exclude zero, while $^{\dagger}$ marks percentile/centered excluding zero with basic crossing zero).

\subsection{Main Cross-Architecture Results}
\label{sec:exp_main}

\input{generated_tables/tab_dit_sana.tex}

Tables~\ref{tab:main_flagship}--\ref{tab:dit_sana} and Figure~\ref{fig:pareto} report same-GPU speedups with discrete iso-quality speedup $\mathrm{IQS}(Q^*) = T_{\mathrm{base}}(Q^*)/T_{\mathrm{ours}}(Q^*)$ and PCHIP log-latency \textbf{BD-Latency} ($\Delta_{\mathrm{BD}} < 0$ means lower latency at matched quality, summarized in Table~\ref{tab:app_bd_summary}).

\paragraph{FLUX.1-dev (Table~\ref{tab:main_flagship} left, Fig.~\ref{fig:pareto}a, Tables~\ref{tab:app_flux_mjhq}--\ref{tab:app_bd_summary}).}
\begin{figure*}[t]
  \centering
  \includegraphics[width=0.73\textwidth]{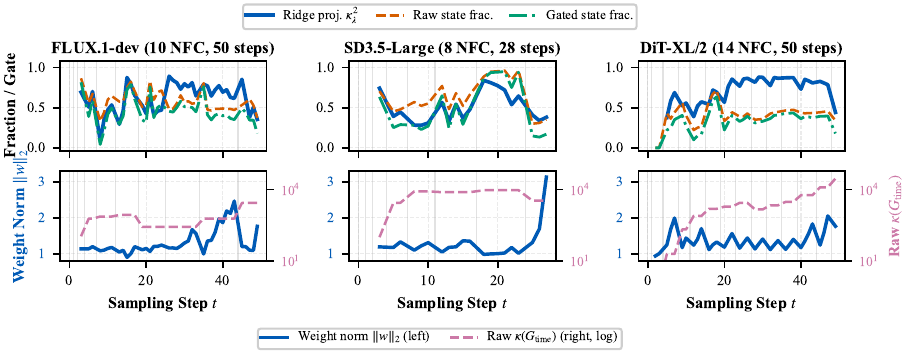}
  \caption{\textbf{Three-architecture step-wise diagnostics} (20 trajectories, gray verticals mark anchors). \textbf{Top:} $\klam(t)$ attenuates off-subspace and weak updates on curved SD3.5 and FLUX while staying near $0.85$ on smooth DiT. \textbf{Bottom:} Windowed ridge ($W{=}5, r{=}0.10$) bounds $\|w\|_2 \in [1.0, 3.1]$ even as raw $\kappa(G_{\mathrm{time}})$ reaches $10^3$--$3{\times}10^4$.}
  \label{fig:diagnostics}
\end{figure*}
\input{generated_tables/tab_ablation_4arch.tex}
Across nine even tiers (6--24 NFC), SemiLinearCache wins \textbf{18/18 BD-Latency comparisons} on FID2FC ($-10.74\%$ to $-51.51\%$), LPIPS ($-8.59\%$ to $-54.03\%$), and PSNR ($-8.88\%$ to $-59.98\%$), plus 4/6 on ImageReward ($-8.30\%$ to $-34.54\%$, trailing DiCache $+5.85\%$ and ResilPhase $+7.16\%$). At 6 NFC ($7.76\times$), TaylorSeer collapses ($0.8168$ LPIPS) while SemiLinearCache leads LPIPS ($0.4789$), ImageReward ($0.888$), and HPSv2.0 ($0.2869$, $1.28\times$--$2.19\times$ IQS at $\text{LPIPS}{\le}0.50$). At 10 NFC ($4.79\times$), it leads PSNR ($20.56$\,dB), LPIPS ($0.2287$), and HPSv2.0 ($0.2970$), matching Teacher GenEval ($0.6672$ vs.\ $0.6526$, tied across top five). It sweeps pixels at 12--20 NFC and 5/8 MJHQ-2K metrics (FID$_{2\text{K}}$ $24.773$, FID2FC $14.171$, PSNR $21.24$, LPIPS $0.2368$, ImageReward $0.9287$), while at 24 NFC ($2.06\times$) ResilPhase edges LPIPS/FID2FC ($0.0412$/$10.61$ vs.\ $0.0436$/$11.60$).

\paragraph{SD3.5-Large (Table~\ref{tab:main_flagship} right, Fig.~\ref{fig:pareto}b, Table~\ref{tab:app_pareto}).}
Under curved CFG, DiCache ($35.06$ FID$_{2\text{K}}$) and TaylorSeer ($12.71$\,dB) degrade sharply, whereas SemiLinearCache sweeps \textbf{5/5 metrics at 8 and 12 NFC} and wins \textbf{24/24 BD-Latency comparisons} (FID2FC $-10.91\%$ to $-27.77\%$, LPIPS $-12.94\%$ to $-27.77\%$, PSNR $-7.84\%$ to $-27.21\%$, ImageReward $-6.19\%$ to $-29.98\%$, yielding $1.18\times$--$1.49\times$ IQS at $\text{FID2FC}_{500}{\le}56$ and $1.39\times$--$1.49\times$ at $\le 54.9$). At 6 NFC ($4.04\times$), MagCache ($82.27$) and SeaCache ($86.45$) edge FID2FC ($87.43$). At 14 NFC, fixed-interval $(\texttt{first\_enhance}{=}1, \texttt{interval}{=}2)$ leaves one initial anchor and degrades TaylorSeer/ResilPhase (excluded from PCHIP).

\paragraph{Wan2.1-T2V-1.3B (Table~\ref{tab:dit_sana}A, Tables~\ref{tab:app_pareto_part2}E and~\ref{tab:app_wan_matched}).}
Across 12, 15, and 20 NFC ($3.81\times$, $3.12\times$, $2.39\times$ vs.\ Full-50 $335.68$\,s), SemiLinearCache wins \textbf{18/18 BD-Latency comparisons} on VBench ($-8.8\%$ to $-33.6\%$), LPIPS ($-12.0\%$ to $-31.9\%$), and PSNR ($-0.1\%$ to $-33.9\%$, $1.29\times$--$1.66\times$ IQS). At 12 NFC, D2Cache collapses ($14.89$\,dB) and DiCache drops to $0.7585$, while Ours leads SSIM ($0.8129$) and LPIPS ($0.1106$) with $0.7732$ VBench ($+0.88$/$+1.47$\,pp$^*$ over MagCache/DiCache). On identical 12-NFC anchors (Table~\ref{tab:app_wan_matched}), it beats Zero ($-0.0347^*$ LPIPS) and ties ResilPhase ($0.7732$ vs.\ $0.7752$), showing schedule and zero-probe efficiency drive end-to-end gains at $+5.25$\,GiB allocated VRAM ($23.18$ vs.\ $17.93$\,GiB, $+1.50$\,GiB and $+0.95\%$ over Time-only $87.27$\,s). It leads 15-NFC pixels ($25.88$\,dB, $0.0678$) and 20-NFC VBench ($0.7787$ vs.\ Full $0.7767$), Quality ($0.8212$), and LPIPS ($0.0373$). At equal 20-NFC latency ($140.44$ vs.\ $140.47$\,s), locked-tail raises PSNR $+0.60^*$\,dB but lowers VBench $-0.47^*$\,pp and Semantic $-1.87^*$\,pp.
\begin{figure*}[t]
  \centering
  \includegraphics[width=0.73\textwidth]{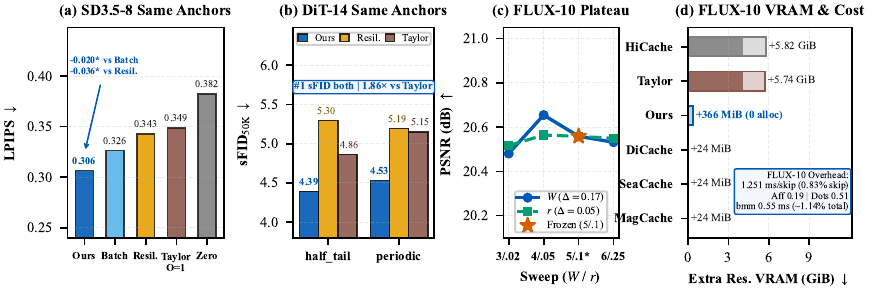}
  \caption{\textbf{Matched-anchor isolation, FLUX-10 sensitivity plateau, and VRAM.} \textbf{(a)} SD3.5-8 (Table~\ref{tab:app_sd35_matched}): beats Batch Multisecant ($-0.020^*$ LPIPS, $-1.91^*$ FID2FC), ResilPhase ($-0.036^*$ LPIPS), TaylorSeer $O{=}1$, and Zero. \textbf{(b)} DiT-14 (Table~\ref{tab:app_dit14_matched}): first in sFID on both grids, $1.86\times$ faster than TaylorSeer. \textbf{(c)} FLUX-10 $W$/$r$ sensitivity spans $0.174$/$0.048$\,dB. \textbf{(d)} FLUX-10: $+0.0$\,MiB allocated, $+366$\,MiB reserved, $1.251$\,ms/skip ($0.83\%$ skip-only, $1.14\%$ total).}
  \label{fig:analysis_systems}
\end{figure*}
\begin{figure}[t]
  \centering
  \includegraphics[width=0.95\columnwidth]{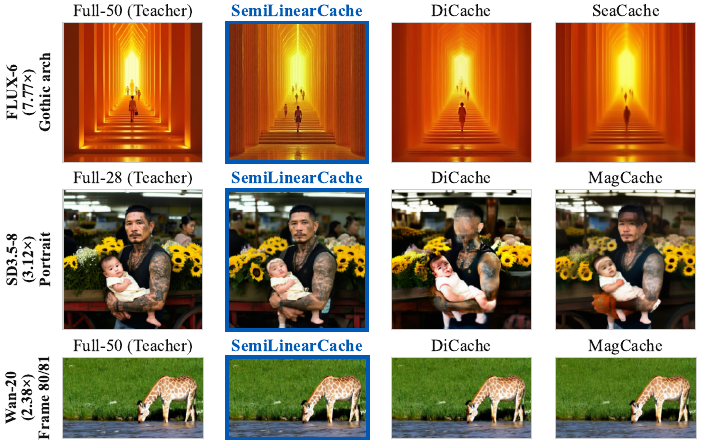}
  \caption{\textbf{Qualitative comparison} (blue: Ours, baselines per row). \textbf{Top (FLUX-6):} sharper arches. \textbf{Mid (SD3.5-8):} faithful portrait. \textbf{Bot (Wan-20, f80/81):} crisper coat/water (Fig.~\ref{fig:app_qual}).}
  \label{fig:qualitative}
\end{figure}

\paragraph{DiT-XL/2 and SANA-600M (Table~\ref{tab:dit_sana}B--C, Tables~\ref{tab:app_pareto_part2}--\ref{tab:app_bd_summary}, \ref{tab:app_sana_matched}).}
On ImageNet-50K DiT-XL/2, SemiLinearCache leads sFID across 10--20 NFC ($4.754$, $4.479$ vs.\ $5.737$, $4.391$, $4.430$) and PSNR/SSIM across 7--12 NFC ($27.20$ vs.\ $26.96$\,dB and $1.528\%$ vs.\ $2.398\%$ overshoot vs.\ ResilPhase-12), running $1.93\times$--$2.52\times$ faster than RFC ($1.81\times$/$1.71\times$/$1.55\times$, $+2.86$\,GiB) and $1.85\times$--$2.59\times$ faster than TaylorSeer ($+1.59$\,GiB). Over $\{8,10,12,14,20\}$, it wins sFID BD-Latency ($-25.85\%$ ResilPhase, $-57.91\%$ RFC, $-63.87\%$ TaylorSeer) and FID vs.\ RFC/TaylorSeer ($-49.13\%$/$-52.65\%$), while ResilPhase leads FID ($2.744$ vs.\ $2.995$ at 12 NFC, $+12.04\%$ BD, or $+2.72\%$ on $\{7,8,10,14,20\}$ where sFID is $-18.85\%$, and \texttt{cap25\_free} cuts 10-NFC FID $3.915 \to 3.406$). On SANA-600M, SemiLinearCache sweeps 6/6 cache metrics at 6 and 8 NFC ($8.862$/$7.492$ FID$_{30\text{K}}$), leads 10-NFC FID$_{30\text{K}}$ ($7.328$), ImageReward, and HPSv2.0, and leads caches at 4 NFC ($26.00$ vs.\ $28.68$--$93.84$), while Reduced-NFE ($22.15$) edges 4 NFC overall. Across 4--8 NFC, FID BD-Latency beats 4/6 competitors ($-0.34\%$ to $-27.82\%$) while trailing ResilPhase ($+0.80\%$) and Reduced-NFE ($+7.81\%$), and TeaCache/ResilPhase ($6.666$/$6.800$) lead 12 NFC ($7.205$).

\subsection{Diagnostics, Causal Ablations, and Isolation}
\label{sec:exp_ablation}

\paragraph{Mechanism diagnostics (Figure~\ref{fig:diagnostics}).}
Across 20 trajectories per backbone, state deviations carry $35\%$--$95\%$ of step energy on SD3.5 and FLUX while $\klam(t)$ ($0.28$--$0.88$) damps unreliable directions ($0.75$--$0.88$ on smooth DiT), and $(W{=}5, r{=}0.10)$ bounds $\|w\|_2 \in [1.0, 3.1]$ at raw $\kappa(G_{\mathrm{time}}){\sim}10^3$--$3{\times}10^4$ (Proposition~\ref{prop:lebesgue}).

\paragraph{Two-level causal ablation (Table~\ref{tab:ablation_4arch}).}
Panel~A (SD3.5-8) shows monotonic Zero $\to$ Time $\to$ No~TR $\to$ Full gains in FID2FC ($59.91^* \to 56.00^* \to 55.84^{\dagger} \to 54.14$), SSIM ($0.7032 \to 0.7416$), and LPIPS ($0.3849 \to 0.3086$), with $\klam$ recovering $+0.432^*$/$+0.372^*$\,dB over No~TR and Space-only. Panel~B exposes \emph{regime-dependent} roles across FLUX-10, SD3.5-8, 50K DiT-14, and 160-video Wan-20. Omitting the closed-loop innovation (\textit{Time only}) hurts FLUX ($+2.07^{\dagger}$ FID2FC, $+0.010^*$ LPIPS), SD3.5 ($+0.044^*$ LPIPS, $+1.86^*$ FID2FC, $-0.075^*$ ImageReward), and DiT ($-2.43^*$\,dB, $+0.239$ FID). Omitting time detrending (\textit{Space only}) degrades SD3.5 ($+2.09^*$ FID2FC, $+0.028^*$ LPIPS) and DiT ($+0.353$ FID to $2.987$, $-1.90$\,dB to $28.46$) while tying FLUX-10 FID2FC/LPIPS ($+0.25^*$\,dB). Disabling $\klam$ (\textit{No TR}) hurts SD3.5 ($+1.70^{\dagger}$ FID2FC, $-0.43^*$\,dB), SANA ($10.01$/$7.81$ vs.\ $8.86$/$7.49$ FID), and Wan-20 ($28.10^*$\,dB and $0.0455^*$ LPIPS vs.\ $29.26$/$0.0373$), while trading $+1.04^*$\,dB and $-0.027$ FID on smooth DiT-14 (sFID $+0.012$). On Wan-20, \texttt{half\_tail} drops VBench $-0.63^*$\,pp ($0.7724^*$) despite $+0.39^*$\,dB PSNR.

\paragraph{Four-regime matched-anchor isolation (Fig.~\ref{fig:analysis_systems}a--c, Tables~\ref{tab:app_flux10_matched}--\ref{tab:app_sana_matched}).}
On \textbf{SD3.5} (8/12 NFC, Table~\ref{tab:app_sd35_matched}), moving Zero from MagCache's grid ($68.69$) onto \texttt{half\_tail\_free} cuts FID2FC to $60.47$. On identical anchors, SemiLinearCache beats \textbf{Batch Multisecant} ($-1.91^*$ FID2FC, $+0.46^*$\,dB, $-0.020^*$ LPIPS, $+0.0275^*$ ImageReward at $7.629$/$7.628$\,s, $+0.00$\,GiB) and \textbf{ResilPhase} at 8/12 NFC ($-0.0362^*$/$-0.0230^*$ LPIPS, $+0.0171^*$/$+0.0107^*$ SSIM, $+0.0496^*$/$+0.0289^*$ ImageReward, $+0.0015^*$/$+0.0014^*$ HPSv2.0, $-1.61^{\dagger}$/$-0.94^{\dagger}$ FID2FC), plus TaylorSeer $O{=}1$/Zero ($-4.87^*$/$-5.58^*$ and $-3.71^*$/$-5.80^*$ FID2FC). A 16-trajectory radial power-band check (Table~\ref{tab:app_sd35_freq_diag}) shows Zero suffers mid-band collapse ($0.638\times$) and high-band overshoot ($1.362\times$), while Ours tracks Teacher ($1.000\times$) closest in mid ($0.862\times$), high ($1.157\times$), and Laplacian variance ($1.097\times$).
On \textbf{SANA} (6/8 NFC, Table~\ref{tab:app_sana_matched}), Ours beats matched ResilPhase ($8.86$ vs.\ $10.90$, $7.49$ vs.\ $8.81$), TaylorSeer, Zero, No~TR ($10.01$/$7.81$), and Reduced-NFE ($10.66$/$8.04$, $+1.93^*$\,dB, $-0.0645^*$ LPIPS at 8 NFC), while \textit{Time only} ($8.72$/$7.46$) matches Full (Full edges 8-NFC ImageReward/HPSv2.0$^*$). On \textbf{FLUX-10} (Table~\ref{tab:app_flux10_matched}), Ours beats Zero ($-7.55^*$ FID2FC, $-0.0402^*$ LPIPS) and Time-only ($-2.07^{\dagger}$ FID2FC, $-0.0101^*$ LPIPS), while macro TaylorSeer $O{=}1$ edges LPIPS ($0.2155$ vs.\ $0.2287$). On \textbf{DiT-14} (Table~\ref{tab:app_dit14_matched}), Broyden cuts 50K FID $-0.239$ vs.\ Time ($2.873 \to 2.634$, $+2.432^*$\,dB), leads sFID on both grids ($4.391$/$4.529$, gains $-0.786$/$-0.547$), and runs $1.86\times$ faster than TaylorSeer ($+0.00$ vs.\ $+1.59$\,GiB). Lowering $r$ to $0.01$/$0.001$ closes only $9.9\%$--$19.0\%$ ($2.612$/$2.592$) of the $+0.218$/$+0.225$ FID gap while worsening sFID ($4.39 \to 4.45 \to 4.54$) and raising PSNR ($30.36 \to 30.94 \to 31.12$\,dB).

\subsection{Breadth, Sensitivity, Systems, and Visuals}
\label{sec:exp_systems}

\paragraph{Breadth, sensitivity, and HiCache (Fig.~\ref{fig:analysis_systems}c, Tables~\ref{tab:app_breadth}, \ref{tab:app_flux_sens_hicache}).}
Across seven frozen tests vs.\ ResilPhase/DiCache, Ours leads FID2FC/PSNR on 6/6 quality axes and LPIPS on 5/6: 28-step ($44.86$ vs.\ $69.54^*$/$66.07^*$), widescreen ($53.31$), DPM++2M ($51.86$), FLUX \texttt{g=7.0} ($55.46$), 3-seed ($49.33$), SD3.5 \texttt{CFG=7.0} ($106.41$ vs.\ $147.08^*$, ImageReward $0.850$ vs.\ $0.042^*$), and \texttt{torch.compile} ($-2.6\%$ latency, $+2.7\%$ speedup). On FLUX-10, $W$/$r$ span $0.174$/$0.048$\,dB, $\delta_{\max}{\in}\{0.25,0.30,0.35\}$ yield one grid, and $2\times\gamma^2$ shifts FID2FC negligibly ($-0.60$). Against official \textbf{HiCache} (10 NFC), Ours wins $-29.98^*$ FID2FC ($47.01$ vs.\ $76.99$), $+4.19^*$\,dB, $-0.156^*$ LPIPS, and $+0.83\times$ speedup ($4.80\times$ vs.\ $3.97\times$).

\paragraph{Systems footprint and visuals (Figs.~\ref{fig:analysis_systems}d, \ref{fig:qualitative}, Table~\ref{tab:app_systems_vram}).}
FLUX-10 \texttt{predict()} costs \textbf{$1.251$\,ms/skip} ($0.187$ affine, $0.510$ dots/FP64, $0.553$ \texttt{baddbmm}), $458\times$ below one forward ($573.24$\,ms, $50.04$\,ms/img, $0.83\%$ skip-only, $\approx 1.14\%$ total in $6.02$\,s E2E), with $+0.0$\,MiB allocated ($24.748$\,GiB) and $+366$\,MiB reserved ($16\times$ below TaylorSeer/HiCache). Dual-branch Wan2.1 adds $+5.25$\,GiB allocated ($23.18$ vs.\ $17.93$\,GiB, $+1.50$\,GiB and $+0.95\%$ vs.\ Time-only $87.27$\,s), and SANA incurs $8.4\%$--$9.6\%$ overhead (Figure~\ref{fig:qualitative}).

\section{Limitations and Conclusion}
\label{sec:limitations}

\paragraph{Limitations.}
\textbf{DiT FID$_{50\text{K}}$:} On smooth trajectories ($67.9\%$ time energy), Ours trails ResilPhase on FID ($+12.04\%$ BD-Latency) and lowering $r$ closes $9.9\%$--$19.0\%$ while worsening sFID, leaving a predictor gap while winning sFID BD-Latency ($-25.85\%$) at $1.93\times$--$2.52\times$ RFC speed.
\textbf{SD3.5-6/14 and SANA:} MagCache/SeaCache edge SD3.5-6 FID2FC, and 14-NFC fixed-interval hurts Taylor/ResilPhase. On SANA, Reduced-NFE edges 4 NFC, Time-only matches Full at 6/8 NFC, ResilPhase/Reduced-NFE lead 4--8 NFC BD-Latency, TeaCache/ResilPhase lead 12 NFC, and overhead is $8.4\%$--$9.6\%$.
\textbf{Video and low-compression regimes:} Wan2.1 adds $+5.25$\,GiB VRAM, matched 12-NFC ties ResilPhase, and non-periodic tails trail at 20 NFC. On FLUX, ResilPhase edges 24-NFC LPIPS/FID2FC, ImageReward BD-Latency trails DiCache/ResilPhase, TaylorSeer $O{=}1$ edges FLUX-10 LPIPS, $\klam$ trades $1.04^*$\,dB on DiT-14, and \texttt{torch.compile} adds $-2.6\%$ latency.

\paragraph{Conclusion.}
Decoupling non-autonomous caching into centered time detrending and $\klam$-gated Good Broyden unifies temporal extrapolation and closed-loop state correction without probes or calibration ($1.251$\,ms/skip, $+0.0$\,MiB allocated on FLUX-12B, 18/18 BD-Latency wins on FLUX/Wan2.1, 24/24 on SD3.5).

\clearpage
\section*{Impact Statement}
This paper presents a training-free inference acceleration method for pretrained diffusion and flow-matching models. By reducing full transformer evaluations by $2\times$--$7.8\times$ without retraining, and with $+0.0$\,MiB extra peak allocated ($+366$\,MiB reserved) VRAM on FLUX-10, SemiLinearCache lowers serving latency and expected computational energy cost for generative image and video synthesis (direct wall-power energy was not measured). Because the method accelerates existing pretrained models without altering their training distributions, it inherits the dual-use and safety considerations of the underlying backbones, including synthetic media misuse and generative bias, which should be addressed through provenance watermarking and content safeguards at deployment.

\bibliographystyle{plainnat}
\bibliography{references}

\clearpage
\appendix
\counterwithin{table}{section}
\counterwithin{figure}{section}

\section{Extended Related Work}
\label{app:related}

Training-free diffusion acceleration spans fast ODE/SDE solvers~\citep{song2021ddim,lu2022dpmpp,zhao2023unipc}, parallel-in-time Picard or Anderson iteration~\citep{pokle2022deq,shih2023paradigms,tang2024parataa}, and feature caching. Early caching exploited U-Net skip-feature reuse (DeepCache~\citep{ma2024deepcache}), periodic attention and MLP reuse (FORA~\citep{selvaraju2024fora}), stage-dependent block caching ($\Delta$-DiT~\citep{chen2024deltadit}), temporally gated attention reuse (T-GATE~\citep{liu2025tgate}), multi-frequency attention broadcast (PAB~\citep{zhao2025pab}), and adaptive token-wise caching (ToCa~\citep{zou2025toca}). Adaptive scheduling methods decide refresh steps via timestep-embedding drift (TeaCache~\citep{liu2025teacache}), magnitude decay (MagCache~\citep{ma2025magcache}), runtime relative change (EasyCache~\citep{zhou2025easycache}), spectral evolution (SeaCache~\citep{chung2026seacache}), dynamic-programming cumulative-error minimization (CEM~\citep{shao2026cem}), phase-dispersion anchor scheduling (PACE~\citep{du2026pace}), or input- and timestep-sensitivity criteria (SenCache~\citep{haghighi2026sencache}).

To reduce truncation error over long skipped intervals, forecasting and calibration caches predict features using Taylor differences (TaylorSeer~\citep{liu2025taylorseer}), BDF2 forecasting with Heun calibration (FoCa~\citep{zheng2026foca}), dimension-wise hybrid ODE solvers (HyCa~\citep{zheng2026hyca}), scaled-Hermite forecasting (HiCache~\citep{feng2026hicache}), second-order residual deltas (D2Cache~\citep{liu2026d2cache}), phase-mapped barycentric global-drift extrapolation (ResilPhase~\citep{zhao2026resilphase}), learned per-timestep linear predictors (L2P~\citep{shen2026l2p}), offline paired-trajectory feature-dynamics calibration (CalibCache~\citep{liang2026calibcache}), Gaussian-process online rectification (GP-Refiner~\citep{shen2026gprefiner}), and postdictive smoothing or hindsight reintegration (PoSTCache~\citep{lan2026postcache}, HintCache~\citep{masoud2026hintcache}). Other recent directions estimate average velocities via cached JVPs (MeanCache~\citep{gao2026meancache}), select solver-aware cache targets (AutoTarget~\citep{yang2026autotarget}), control guided risk under CFG (RA-CFGCache~\citep{liu2026racfgcache}), adapt step sizes without per-model calibration (SoftCache~\citep{malnick2026softcache}), or combine error rectification with timestep adjustment (ERTACache~\citep{peng2026ertacache}). Closest in spirit on a fixed grid, GeoShrink~\citep{li2026geoshrink} retains a geometrically scaled fraction of the latest innovation, whereas SemiLinearCache jointly detrends both input and output trajectories and applies a selectively gated recursive low-rank secant operator to the resulting innovation. Separately, probe, hybrid, and subspace caches incorporate state or channel structure via shallow-block probing (DiCache~\citep{bu2026dicache}), temporal Taylor extrapolation paired with input-conditioned magnitude estimation and relative-change scheduling (RFC~\citep{son2026rfc}), channel-aware SVD increment calibration (ICC~\citep{chen2025icc}), or principal-subspace forecasting with residual stabilization (SVD-Cache~\citep{chen2026svdcache}). Classical quasi-Newton and multisecant methods~\citep{broyden1965class,fang2009two,walker2011anderson} inspire our inversion-free rank-1 update, which we adapt to the non-autonomous semi-linear ODE setting by decoupling the centered affine time baseline from a selectively ridge-projection-gated state-deviation operator.

\section{Mathematical Proofs, Sensitivity Diagnostics, Bootstrap Protocol, and Schedules}
\label{app:proofs}

\paragraph{Finite-difference sensitivity diagnostic, off-manifold caveats, and local probes.}
To probe explicit time sensitivity alongside state sensitivity along teacher trajectories across all four image backbones (DiT-XL/2, SANA-600M, SD3.5-Large, and FLUX.1-dev), we evaluate the telescoping split $\Delta O_{\mathrm{time}} = \Fmac(z_a, t) - \Fmac(z_a, a)$ and $\Delta O_{\mathrm{state}} = \Fmac(z_t, t) - \Fmac(z_a, t)$, whose sum $\Delta O_{\mathrm{time}} + \Delta O_{\mathrm{state}} \equiv \Delta O_t$ holds identically. Because evaluating $\Fmac(z_a, t)$ across multi-step periodic gaps pairs an anchor latent $z_a$ with a later timestep $t$ off the noise-level manifold, we treat this strictly as a \emph{finite-difference sensitivity diagnostic} rather than an on-manifold derivative estimate, and supplement it with minimal adjacent single-step \texttt{bridge} probes ($\Delta t{=}1$ step, 8 trajectories per architecture) in Table~\ref{tab:app_exp27}. Even at single-step scale, explicit time sensitivity remains strong ($75.0\%$ DiT, $60.5\%$ SANA, $49.4\%$ SD3.5, and $46.9\%$ FLUX) with persistent negative cosine similarity ($-0.444$, $-0.409$, $-0.790$, and $-0.628$). We also ran local finite-difference perturbation probes ($\epsilon \in \{0.10, 0.05\}$): on FP32/TF32 DiT at $\epsilon{=}0.10$, explicit time energy remains $77.0\%$ with moderate linearization error (median $\text{LinErr}{=}0.212$, mean $0.293$, rising to $0.291$ and $0.387$ at $\epsilon{=}0.05$), whereas on native BF16 backbones (SANA, SD3.5, and FLUX) halving $\epsilon$ amplifies quantization error (median $\text{LinErr}$ rising from $1.77$ to $3.20$, $3.30$ to $5.78$, and $4.18$ to $7.57$), so we do not claim converged automatic-differentiation tangent estimates. Finally, on SD3.5-8 closed-loop trajectories (Table~\ref{tab:app_sd35_freq_diag}, 16 trajectories, 320 skipped steps), the pooled raw $\ell_2$ relative macro residual after correction ($0.412$ joint, $0.198$ CFG cosine) differs from Zero-order reuse ($0.347$, $0.282$), ruling out a simple low-pass blur or cross-trajectory CFG-cosine explanation: Zero exhibits mid-band energy collapse ($0.638\times$ Teacher) paired with high-band overshoot ($1.362\times$), whereas SemiLinearCache brings mid-band ($0.862\times$), high-band ($1.157\times$), and 4-neighbor Laplacian variance ($1.097\times$) closest to the Teacher ($1.000\times$).

\paragraph{Paired bootstrap significance protocol and distributional bias disclosure.}
Throughout the paper, we apply a unified 95\% paired bootstrap significance rule (1,000 replicates, fixed seed):
\begin{itemize}[leftmargin=1.3em,itemsep=1pt,topsep=1.5pt]
  \item \textbf{Per-image and per-video metrics (PSNR, SSIM, LPIPS, ImageReward, CLIPScore, HPSv2.0, Overshoot\%, VBench-160):} $^*$ marks a 95\% paired bootstrap CI excluding zero (stratified by category or VBench dimension where applicable). Wan2.1 VBench-160 ablations use all 160 videos, with 7--8/10 valid detector returns on the color dimension and 10/10 on all other 15 dimensions.
  \item \textbf{4-seed GenEval cluster bootstrap:} Following the official 6-task equal-weight macro-average ($N{=}2{,}212 = 553$ prompts $\times$ 4 seeds), each of 1,000 replicates resamples 553 prompt clusters with replacement, keeping all four seeds per prompt together, and recomputes the six task accuracies and equal-weight Overall score. SemiLinearCache ($0.66723$) matches or slightly exceeds the Full-50 Teacher ($0.65265$, delta $+0.01458$, 95\% CI $[+0.00294, +0.02655]$, which we do not interpret as an accuracy advantage over the Teacher) and beats Reduced-10 ($+0.02795$, $[+0.01001, +0.04678]$) and TeaCache ($+0.03154$, $[+0.01335, +0.05032]$). Confidence intervals against ResilPhase ($+0.00282$, $[-0.01044, +0.01670]$), MagCache ($+0.00537$, $[-0.00657, +0.01673]$), SeaCache ($+0.00663$, $[-0.00566, +0.01861]$), and DiCache ($+0.00824$, $[-0.00398, +0.01992]$) include zero.
  \item \textbf{Distributional metrics (FID, FID2FC) and unified 3-CI rule:} Resampling paired indices $(i_1,\dots,i_N)$ with replacement introduces duplicate Inception embeddings that reduce within-resample covariance diversity and shift uncentered FID2FC percentile intervals away from full-set point deltas. On SD3.5 unified baselines, all seven raw FID2FC point deltas lie outside their uncentered 95\% percentile intervals (for example, SD3.5-8 vs.\ TaylorSeer has point delta $-16.154$ vs.\ uncentered 95\% CI $[-23.614, -21.139]$, and vs.\ ResilPhase has $-7.029$ vs.\ $[-11.260, -9.761]$). We therefore report full-set FID and FID2FC primarily as point estimates and anchor formal inference on per-image paired metrics. Across all matched-grid tables reporting FID2FC CIs (Tables~\ref{tab:ablation_4arch}, \ref{tab:app_flux10_matched}, \ref{tab:app_sd35_matched}, and~\ref{tab:app_flux_sens_hicache}), $^*$ requires all three 95\% CIs (percentile, bias-corrected centered, and reflected basic) to exclude zero, while $^{\dagger}$ conservatively marks cases where percentile and centered CIs exclude zero while the basic CI crosses zero.
\end{itemize}

\input{generated_tables/tab_app_exp27.tex}

\begin{proof}[Proof of Proposition~\ref{prop:lebesgue}]
Let $G_{\mathrm{time}} = Q \operatorname{diag}(\sigma_1, \dots, \sigma_{K-1}) Q^\top \succeq 0$ with $\bar{\sigma} = \frac{1}{K-1}\sum_{i=1}^{K-1}\sigma_i > 0$. Since $\sigma_{\max} \le \sum_i \sigma_i = (K-1)\bar{\sigma}$ and $\lambda_{\mathrm{time}} = r\bar{\sigma} + \varepsilon > r\bar{\sigma}$, the eigenvalues of $A = G_{\mathrm{time}} + \lambda_{\mathrm{time}} I_{K-1}$ lie in $[\lambda_{\mathrm{time}},\, (K-1)\bar{\sigma} + \lambda_{\mathrm{time}}]$, giving
\begin{equation*}
  \kappa(A) = \frac{\sigma_{\max} + \lambda_{\mathrm{time}}}{\sigma_{\min} + \lambda_{\mathrm{time}}} \le \frac{(K-1)\bar{\sigma} + r\bar{\sigma}}{r\bar{\sigma}} = 1 + \frac{K-1}{r}.
\end{equation*}
For $w = [\tilde{w}^\top,\; 1 - \mathbf{1}^\top \tilde{w}]^\top$, Cauchy--Schwarz yields $\|w\|_2 = \sqrt{\|\tilde{w}\|_2^2 + (1 - \mathbf{1}^\top \tilde{w})^2} \le 1 + \sqrt{K}\|\tilde{w}\|_2$. Let $\Delta E \in \R^{D_e \times (K-1)}$ have singular values $\sqrt{\sigma_i}$. Then $\tilde{w} = (\Delta E^\top \Delta E + \lambda_{\mathrm{time}} I)^{-1}\Delta E^\top \Delta \mathbf{e}_t$ has operator norm bounded by $\max_i \frac{\sqrt{\sigma_i}}{\sigma_i + \lambda_{\mathrm{time}}} \le \frac{1}{2\sqrt{\lambda_{\mathrm{time}}}} \le \frac{1}{2\sqrt{r\bar{\sigma}}}$ by AM--GM. Substituting yields the $\ell_2$ bound, and Cauchy--Schwarz gives $\|w\|_1 \le \sqrt{K}\|w\|_2$. Finally, if $O_{a_j} \equiv c$ for all $j$, every centered difference $O_{a_j} - O_{a_{K-1}}$ is identically zero in IEEE-754 BF16, so Eq.~\eqref{eq:Obar} evaluates to $c + 0 = c$ with exact constant-anchor reproduction regardless of $\tilde{w}$.
\end{proof}

\begin{proof}[Proof of Proposition~\ref{prop:exactness}]
Write $O_t = g(\mathbf{e}_t) + J_x I_t + \xi_t$ with $\xi_t := \xi(I_t, \mathbf{e}_t)$. Because $\sum_{j=0}^{K-1} w_j = 1$ in FP64, the centered affine combination satisfies
\begin{equation*}
  \Obar(t) = \sum_{j=0}^{K-1} w_j g(\mathbf{e}_{a_j}) + J_x \Ibar(t) + \sum_{j=0}^{K-1} w_j \xi_{a_j}.
\end{equation*}
Subtracting $O_t$, defining $\delta \xi_t := \xi_t - \sum_{j=0}^{K-1} w_j \xi_{a_j}$, adding $\klam(t) J_{m-1}\delta r_{I,t}$, and splitting $J_x \delta r_{I,t} = \klam(t) J_x \delta r_{I,t} + (1 - \klam(t)) J_x \delta r_{I,t}$ gives
\begin{align*}
  \hat{O}_t - O_t =\;& \Big(\sum_{j=0}^{K-1} w_j g(\mathbf{e}_{a_j}) - g(\mathbf{e}_t)\Big) - \delta \xi_t \\
  &+ \klam(t)(J_{m-1} - J_x)\delta r_{I,t} \\
  &- (1 - \klam(t))J_x \delta r_{I,t}.
\end{align*}
Applying the triangle inequality establishes part~(a).

For part~(b), consider any non-zero causal pair $(r_{I,k}, r_{O,k})$ entering the FIFO buffer before anchor $a_k$ is inserted, with non-state contamination $q_k := r_{O,k} - J_x r_{I,k} = \big(g(\mathbf{e}_{a_k}) - \sum_j w_j^{(k)} g(\mathbf{e}_{a_j})\big) + \delta\xi_{a_k}$. In the ridge-free, zero-forgetting limit ($r_x, \varepsilon \to 0, \eta \to 1$, skipping $r_{I,k}{=}0$), substituting $r_{O,k} = J_x r_{I,k} + q_k$ into Eq.~\eqref{eq:rec_broyden} yields
\begin{align*}
  E_k &= J_x - J_k = E_{k-1} - \frac{(E_{k-1} r_{I,k} + q_k)\, r_{I,k}^\top}{\|r_{I,k}\|_2^2} \\
  &= E_{k-1}(I - P_k) - \frac{q_k r_{I,k}^\top}{\|r_{I,k}\|_2^2}.
\end{align*}
When $g(\mathbf{e}) = g_0 + A\mathbf{e}$ is affine, $\xi \equiv 0$, $r \to 0$, and every non-zero FIFO pair satisfies $\Delta\mathbf{e}_{a_k} \in \operatorname{span}(\Delta E_{\mathrm{prev},k})$, the normal equation $\Delta E_{\mathrm{prev},k} \tilde{w}^{(k)} = \Delta\mathbf{e}_{a_k}$ holds exactly, so $q_k = 0$ for all $k$ and induction from $E_{-1} = J_x$ gives $E_{m-1} = J_x \prod_{k=0}^{m-1}(I - P_k)$. Similarly $\Delta\mathbf{e}_t \in \operatorname{span}(\Delta E)$ annihilates the first term in part~(a), and in the $r_x,\varepsilon \to 0$ limit $H_\lambda \to \Pi_{\mathcal{S}_I}$ so $\klam(t) \to 1$ for any $\delta r_{I,t} \in \mathcal{S}_I \setminus \{0\}$. Since $(I - P_{m-1})r_{I,m-1} = 0$, $\hat{O}_t = O_t$ exactly whenever $\delta r_{I,t} \in \operatorname{span}(r_{I,m-1})$, and for every $\delta r_{I,t} \in \mathcal{S}_I$ when $\{r_{I,k}\}$ are mutually orthogonal (where $\prod_{k=0}^{m-1}(I - P_k) = I - \Pi_{\mathcal{S}_I}$).
\end{proof}

\begin{proof}[Proof of Proposition~\ref{prop:trust_region}]
Write $O_t - O_{a_{K-1}} = \Delta O_t^{\mathrm{time}} + \Delta O_t^{\mathrm{dev}}$ where $\Delta O_t^{\mathrm{time}} := g(\mathbf{e}_t) + J_x\Ibar(t) - O_{a_{K-1}}$ and $\Delta O_t^{\mathrm{dev}} := O_t - O_{a_{K-1}} - \Delta O_t^{\mathrm{time}}$. When the open-loop time baseline is exact ($e_t^{\mathrm{time}} = \Delta O_t^{\mathrm{time}}$), global damping $\hat{O}_t^{\mathrm{glob}}(g) = O_{a_{K-1}} + g(e_t^{\mathrm{time}} + e_t^{\mathrm{dev}})$ satisfies
\begin{equation*}
  \hat{O}_t^{\mathrm{glob}}(g) - O_t = -(1-g)e_t^{\mathrm{time}} + (g e_t^{\mathrm{dev}} - \Delta O_t^{\mathrm{dev}}),
\end{equation*}
incurring systematic under-advancement lag $-(1-g)e_t^{\mathrm{time}}$ even when $e_t^{\mathrm{dev}} = \Delta O_t^{\mathrm{dev}} = 0$. Under selective scaling Eq.~\eqref{eq:pred_final}, the time-baseline lag is identically zero.

To bound the gated state update, let $R_I = U \Sigma V^\top$ be the thin SVD of $R_I \in \R^{N\times m}$ with singular values $\sigma_i \ge 0$. Then $H_\lambda = R_I(R_I^\top R_I + \lambda_p I_m)^{-1}R_I^\top = U \operatorname{diag}\!\big(\frac{\sigma_i^2}{\sigma_i^2 + \lambda_p}\big) U^\top$. Because $0 \le \frac{\sigma_i^2}{\sigma_i^2 + \lambda_p} \le 1$ on $\mathcal{S}_I = \operatorname{range}(R_I)$ and $H_\lambda = 0$ on $\mathcal{S}_I^\perp$, we have $0 \preceq H_\lambda \preceq \Pi_{\mathcal{S}_I}$ and $H_\lambda^2 \preceq \Pi_{\mathcal{S}_I}$, whence
\begin{equation*}
  \klam(t) = \frac{\|H_\lambda \delta r_{I,t}\|_2^2}{\|\delta r_{I,t}\|_2^2{+}\varepsilon} \le \frac{\|\Pi_{\mathcal{S}_I}\delta r_{I,t}\|_2^2}{\|\delta r_{I,t}\|_2^2} = \cos^2\theta(\delta r_{I,t}, \mathcal{S}_I).
\end{equation*}
Since $\operatorname{row}(J_{m-1}) \subseteq \mathcal{S}_I$, $J_{m-1}\delta r_{I,t} = J_{m-1}\Pi_{\mathcal{S}_I}\delta r_{I,t}$, and $\|\Pi_{\mathcal{S}_I}\delta r_{I,t}\|_2 = \cos\theta(\delta r_{I,t}, \mathcal{S}_I)\|\delta r_{I,t}\|_2$, giving
\begin{align*}
  &\|\klam(t) J_{m-1}\delta r_{I,t}\|_2 = \klam(t)\|J_{m-1}\Pi_{\mathcal{S}_I}\delta r_{I,t}\|_2 \\
  &\qquad\le \|J_{m-1}\|_2 \cos^3\theta(\delta r_{I,t}, \mathcal{S}_I)\,\|\delta r_{I,t}\|_2.
\end{align*}
This establishes component-wise zero time lag and cubic off-subspace state suppression without claiming total error is strictly smaller in adversarial cases where time lag and state error cancel.
\end{proof}

\paragraph{Schedule design rationale and screening scope (\S\ref{sec:method_sched}).}
To avoid offline per-model schedule calibration across samplers whose stiffness $\gamma^2$ (Eq.~\eqref{eq:gamma_sq}) spans $1.19$ to $42.50$, each schedule constant maps to a concrete sampler property. Specifically, $f_{\mathrm{cfg}}{=}0.75$ reflects ADM DiT-XL/2 applying CFG to three of four latent channels ($1.0$ otherwise), $\alpha_{\mathrm{solver}}{=}2.5$ applies a curvature penalty for multistep solvers (DPM++2M and UniPC) versus single-step Euler or DDIM ($\alpha_{\mathrm{solver}}{=}1.0$), and $\delta_{\max}{=}0.30$ caps the widest relative stride via $p \le \max(1, \delta_{\max}(\Nfc{-}1.5))$. The denominator $\Nfc{-}1.5$ accounts for fixed early endpoints ($a_0{=}0, a_1{=}1$) and places $a_{\Nfc-1}$ at $\tau_{\Nfc-2} = ((\Nfc{-}2)/(\Nfc{-}1.5))^p$, leaving roughly half a final stride unrefreshed. Core predictor hyperparameters ($W, r, m_x, \eta$) were chosen during offline screening on small slices ($N{=}16$--$32$) of the four image backbones and frozen before full-scale tests, while Wan2.1-T2V-1.3B was excluded from offline screening and evaluated with locked-tail power-law grids at 12 and 15 NFC and a periodic tail at 20 NFC due to sustained late-step motion (Table~\ref{tab:app_anchors}).

\input{generated_tables/tab_app_anchors.tex}
\input{generated_tables/tab_app_protocol_crosswalk.tex}

\section{Offline Screening, Negative Findings, and Design Evolution}
\label{app:evolution}

Before closed-loop large-scale evaluations, we conducted an offline FP64 screening study (Phase~0) across 11,504 step records on small slices ($N{=}32$ on DiT-XL/2 and SANA-600M, $N{=}16$ on SD3.5-Large and FLUX.1-dev, with maximum Pythagorean projection error $8.53{\times}10^{-14}$). Wan2.1-T2V-1.3B was excluded from this screening. Table~\ref{tab:app_phase0} evaluated \emph{pre-detrending} lifted secant operators prior to introducing joint semi-linear time detrending. Although inversion-free recursive rank-1 Good Broyden beat open-loop Taylor, batch Gram inversion ($G^{-1}$), scalar $\tau_t$ lifting, and channel-diagonal preconditioning across all six columns, its offline RelMSE exceeded $1.00$ (Reuse) on curved FLUX ($1.31$--$1.37$) and SD3.5 ($1.25$). That observation exposed raw state--time confounding and motivated decoupling the centered affine time baseline $(\Obar, \Ibar)$ first in SemiLinearCache. Key empirical findings from screening:
\begin{enumerate}[leftmargin=1.4em,itemsep=1.5pt,topsep=2pt]
  \item \textbf{Inversion-free recursive Good Broyden beats batch Gram inversion and open-loop Taylor:} Replacing batch $G^{-1}$ ($m{=}4$) with recursive rank-1 Good Broyden ($\eta{=}0.85$) lowers offline RelMSE across all four architectures and outperforms open-loop second-order Taylor extrapolation.
  \item \textbf{Scalar 1D time $\tau_t$ lifting degrades conditioning:} Lifting with scalar $\tau_t$ drives P95 lifted $m{=}4$ Gram condition numbers to $341$--$1{,}518$, whereas zero-cost $\mathbf{e}_t$ reduces conditioning by $2.4\times$--$5.0\times$.
  \item \textbf{Channel-diagonal preconditioning hurts accuracy:} Adding diagonal channel-wise secant priors raises the residual floor across all four architectures because cross-token attention mixes channels non-diagonally.
  \item \textbf{$2{\times}2$ Haar high-frequency reuse degrades closed-loop quality:} Splitting predictions via orthogonal $2{\times}2$ Haar wavelets and reusing high-frequency bands degraded all four tested backbones ($-6.2$ to $-7.0$\,dB on DiT, $+0.070^*$--$+0.092^*$ LPIPS on SD3.5, $+0.028^*$ LPIPS on FLUX, and $-0.80$\,dB on Wan2.1) and was discarded.
  \item \textbf{Global scalar damping blurs images:} Global gain damping ($g \approx 0.48$ on FLUX) slightly increased PSNR while visibly blurring outputs ($+0.025$ LPIPS), motivating our selective ridge-projection gate $\klam$ that leaves $\Obar(t)$ unattenuated.
\end{enumerate}

\input{generated_tables/tab_app_phase0.tex}

\section{Extended Benchmark, Breadth, Systems, and Baseline Tables}
\label{app:extended_tables}

This appendix presents the full quantitative tables supporting the main text: FLUX.1-dev MJHQ-2K and DrawBench-200 12 and 14 NFC (Table~\ref{tab:app_flux_mjhq}), complete even-NFC Pareto tables for FLUX.1-dev and SD3.5-Large (Table~\ref{tab:app_pareto}), extended tiers for DiT-XL/2 (7, 8, 12, and 14 NFC), SANA-600M (4, 8, and 12 NFC), and Wan2.1-T2V-1.3B (15 NFC) complementing Table~\ref{tab:dit_sana} (Table~\ref{tab:app_pareto_part2}), the five-backbone BD-Latency, iso-quality speedup, and GenEval 6-task summary (Table~\ref{tab:app_bd_summary}), seven-axis zero-tuning deployment breadth against ResilPhase and DiCache (Table~\ref{tab:app_breadth}), single-session VRAM and CUDA-Event micro-overhead profiles (Table~\ref{tab:app_systems_vram}), additional Wan2.1 and DiT baseline rows (Table~\ref{tab:app_full_baselines}), matched-anchor predictor isolation on FLUX-10 (Table~\ref{tab:app_flux10_matched}), matched-anchor isolation on SD3.5 at 8 and 12 NFC including Batch Regularized Multisecant (Table~\ref{tab:app_sd35_matched}), SD3.5-8 radial power-band energy diagnostics (Table~\ref{tab:app_sd35_freq_diag}), DiT-14 matched-anchor decoupling and ridge sweeps (Table~\ref{tab:app_dit14_matched}), SANA 6- and 8-NFC matched-anchor isolation (Table~\ref{tab:app_sana_matched}), FLUX-10 schedule sensitivity and official HiCache comparison (Table~\ref{tab:app_flux_sens_hicache}), Wan2.1 12-NFC matched-anchor isolation and 20-NFC schedule-tail tests (Table~\ref{tab:app_wan_matched}), and configurations for all ten baselines (Table~\ref{tab:app_baseline_configs}).

\input{generated_tables/tab_app_flux_mjhq.tex}
\input{generated_tables/tab_app_pareto_tables.tex}
\input{generated_tables/tab_app_breadth.tex}
\input{generated_tables/tab_app_systems_vram.tex}
\input{generated_tables/tab_app_full_baselines.tex}
\input{generated_tables/tab_app_flux10_matched.tex}
\input{generated_tables/tab_app_sd35_matched.tex}
\input{generated_tables/tab_app_sd35_freq_diag.tex}
\input{generated_tables/tab_app_dit14_matched.tex}
\input{generated_tables/tab_app_sana_matched.tex}
\input{generated_tables/tab_app_flux_sens_hicache.tex}
\input{generated_tables/tab_app_wan_matched.tex}
\input{generated_tables/tab_app_baseline_configs.tex}

\section{Extended Diagnostics and Qualitative Gallery}
\label{app:extended_figs}

\begin{figure*}[t]
  \centering
  \includegraphics[width=\textwidth]{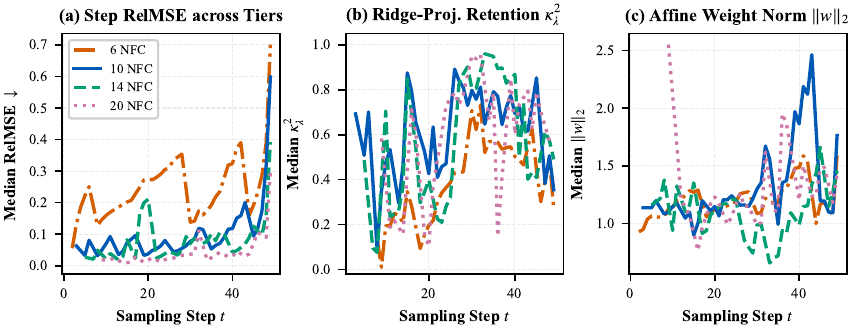}
  \caption{\textbf{Cross-tier diagnostic stability of SemiLinearCache on FLUX.1-dev ($\{6, 10, 14, 20\}$ NFC, 20 DrawBench prompts).} \textbf{(a)} Median step RelMSE decreases smoothly from 6 to 20 NFC. \textbf{(b)} Ridge-regularized projection retention $\klam(t)$ stays well-behaved across all four compression levels. \textbf{(c)} Windowed ridge regularization ($W{=}5, r{=}0.10$) keeps affine weight norm $\|w\|_2$ bounded without oscillation even under extreme 6-NFC strides.}
  \label{fig:app_flux_tiers}
\end{figure*}

\begin{figure*}[t]
  \centering
  \includegraphics[width=0.90\textwidth]{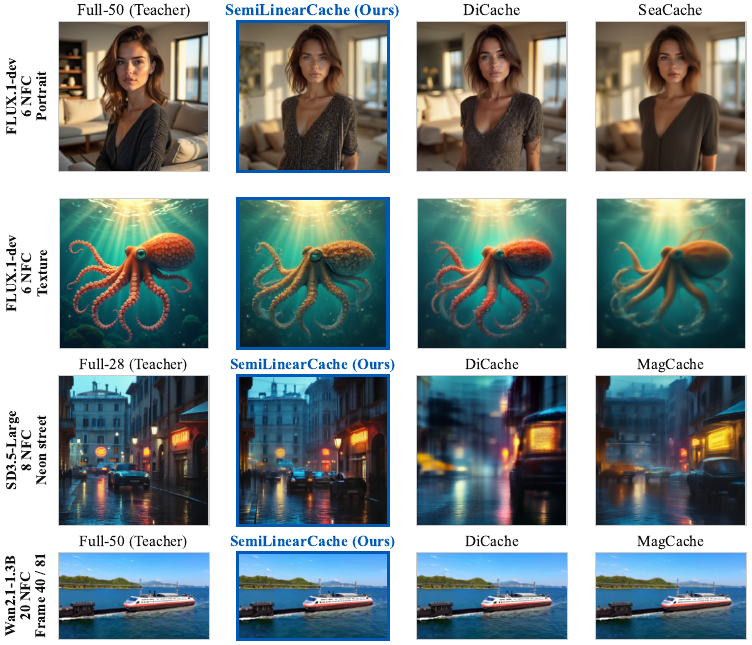}
  \caption{\textbf{Extended high-resolution qualitative gallery} (blue frame: SemiLinearCache, baselines labeled per row). \textbf{Rows 1--2 (FLUX.1-dev, 6 NFC):} preserves portrait lighting and octopus suction-cup texture where DiCache and SeaCache wash out detail at $7.76\times$. \textbf{Row 3 (SD3.5-Large, 8 NFC):} preserves architectural perspective and wet-street neon reflections relative to DiCache and MagCache. \textbf{Row 4 (Wan2.1-1.3B, 20 NFC, frame 40/81):} preserves crisp hull and shoreline geometry relative to DiCache and MagCache.}
  \label{fig:app_qual}
\end{figure*}

Figure~\ref{fig:app_flux_tiers} traces SemiLinearCache's internal diagnostics across four compression tiers ($\{6, 10, 14, 20\}$ NFC) on FLUX.1-dev, showing monotonic RelMSE reduction as NFC rises while $\klam(t)$ and $\|w\|_2$ remain smoothly bounded even at extreme 6-NFC compression ($7.76\times$). Figure~\ref{fig:app_qual} presents four additional high-resolution qualitative comparisons spanning FLUX 6-NFC portraits and underwater textures, SD3.5 8-NFC neon reflections, and Wan2.1 20-NFC single-frame (frame 40/81) spatial sharpness.

\section{Reproducibility}
\label{app:repro}

All experiments use fixed deterministic random seeds, frozen predictor hyperparameters ($W{=}5, r{=}0.10, m_x{=}4, \eta{=}0.85, r_x{=}10^{-4}$), and identical Teacher references per backbone. Before running any accelerated configuration, each model adapter is verified for exact identity reproduction against the unhooked Teacher when all sampling steps are evaluated. Every quantitative table in the main text and appendix (Tables~\ref{tab:main_flagship}--\ref{tab:ablation_4arch} and Appendix Tables~\ref{tab:app_exp27}--\ref{tab:app_wan_matched}) is generated programmatically from raw JSON experiment outputs, and all reported paired bootstrap confidence intervals use fixed seeds with 1,000 replicates. Code and reproduction scripts will be released upon publication.

\end{document}

%% file: generated_tables/tab_main_flagship.tex
\begin{table*}[t]
\centering
\caption{\textbf{High-resolution text-to-image benchmark on FLUX.1-dev and SD3.5-Large across six symmetric baselines} (\texttt{Reuse}/\texttt{Time}/\texttt{Space}/\textbf{\texttt{Non-Auto}}; \textbf{Bold}: \#1, \underline{underline}: \#2; speedup unranked). All methods per backbone are timed on a single dedicated GPU (\S\ref{sec:exp_setup}; Full-28 SD3.5 23.36\,s). On SD3.5-Large, SemiLinearCache leads all five quality and alignment metrics at both tiers and wins 24/24 BD-Latency comparisons across 6--14 NFC ($1.39\times$--$1.49\times$ iso-quality speedup at FID2FC$_{500}{\le}54.9$).}
\label{tab:main_flagship}
\setlength{\tabcolsep}{1.65pt}
\renewcommand{\arraystretch}{0.76}
\scriptsize
\begin{tabular}{@{}ll@{\hspace{4pt}}cccccc@{\hspace{5pt}}cccccc@{}}
\toprule
 & & \multicolumn{6}{c}{\textbf{FLUX.1-dev} (12B, $1024^2$, 50-step, DrawBench-200)} & \multicolumn{6}{c}{\textbf{SD3.5-Large} (8.15B, $1024^2$, 28-step, CFG\,4.5)} \\
\cmidrule(lr){3-8} \cmidrule(lr){9-14}
 & & Accel. & \multicolumn{3}{c}{Pixel Quality} & \multicolumn{2}{c}{Alignment} & Accel. & \multicolumn{3}{c}{Dist.\ \& Pixel Quality} & \multicolumn{2}{c}{Alignment} \\
\cmidrule(lr){3-3} \cmidrule(lr){4-6} \cmidrule(lr){7-8} \cmidrule(lr){9-9} \cmidrule(lr){10-12} \cmidrule(lr){13-14}
Method & Type & Spd$\uparrow$ & PSNR$\uparrow$ & SSIM$\uparrow$ & LPIPS$\downarrow$ & IR$\uparrow$ & HPS$\uparrow$ & Spd$\uparrow$ & FID/F2F$\downarrow$ & PSNR$\uparrow$ & LPIPS$\downarrow$ & IR$\uparrow$ & HPS$\uparrow$ \\
\midrule
\textit{Full Teacher (50 / 28 steps)} & \textit{Ref} & \textit{1.00$\times$} & -- & \textit{1.0000} & \textit{0.0000} & \textit{1.003} & \textit{0.2995} & \textit{1.00$\times$} & \textit{25.02/0.0} & -- & \textit{0.0000} & \textit{1.056} & \textit{0.2892} \\
\textit{Reduced-NFE (10 / 8 steps)} & \textit{Ref} & \textit{4.90$\times$} & \textit{14.19} & \textit{0.6134} & \textit{0.4968} & \textit{0.835} & \textit{0.2899} & \textit{3.34$\times$} & \textit{31.46/--} & \textit{13.23} & \textit{0.6491} & \textit{0.600} & \textit{0.2724} \\
\midrule
\multicolumn{14}{@{}l}{\textit{\textbf{Aggressive:} FLUX 6 NFC ($\approx 7.8\times$, DrawBench-200) \quad|\quad SD3.5 8 NFC ($\approx 3.1\times$, MJHQ-2K $N{=}2{,}000$; dist.\ col.\ reports FID$_{2\text{K}}$)}} \\
TeaCache (CVPR'25) & Reuse & 7.84$\times$ & 14.33 & 0.5889 & 0.5865 & 0.567 & 0.2790 & 3.31$\times$ & 29.64 & 14.56 & 0.5480 & 0.607 & 0.2715 \\
MagCache (NeurIPS'25) & Reuse & 7.93$\times$ & \textbf{17.71} & 0.6179 & 0.5072 & 0.404 & 0.2688 & 3.31$\times$ & 27.90 & \underline{17.16} & \underline{0.4419} & 0.739 & 0.2746 \\
SeaCache (CVPR'26) & Reuse & 7.78$\times$ & \underline{16.57} & \underline{0.6361} & 0.5152 & 0.575 & 0.2751 & 3.26$\times$ & 29.98 & 16.81 & 0.4966 & 0.700 & 0.2719 \\
TaylorSeer (ICCV'25) & Time & 5.94$\times$ & 11.44 & 0.3218 & 0.8168 & 0.074 & 0.2658 & 3.32$\times$ & 32.48 & 12.71 & 0.5986 & 0.324 & 0.2650 \\
ResilPhase (ECCV'26) & Time & 7.99$\times$ & 16.11 & 0.6155 & 0.5061 & \underline{0.839} & \underline{0.2837} & 3.32$\times$ & \underline{26.99} & 15.63 & 0.4648 & \underline{0.747} & \underline{0.2758} \\
DiCache (ICLR'26) & Space & 7.03$\times$ & 15.50 & \textbf{0.6382} & \underline{0.5056} & 0.780 & 0.2820 & 3.11$\times$ & 35.06 & 15.67 & 0.4982 & 0.368 & 0.2639 \\
\rowcolor{oursbg} \textbf{SemiLinearCache (Ours)} & \textbf{Non-Auto} & 7.76$\times$ & 16.14 & 0.6261 & \textbf{0.4789} & \textbf{0.888} & \textbf{0.2869} & 3.15$\times$ & \textbf{25.23} & \textbf{18.92} & \textbf{0.2968} & \textbf{0.930} & \textbf{0.2818} \\
\midrule
\multicolumn{14}{@{}l}{\textit{\textbf{Balanced:} FLUX 10 NFC ($\approx 4.8\times$, DrawBench-200) \quad|\quad SD3.5 12 NFC ($\approx 2.2\times$, MJHQ-500 $N{=}500$; dist.\ col.\ reports FID2FC$_{500}$)}} \\
TeaCache (CVPR'25) & Reuse & 4.84$\times$ & 15.54 & 0.6515 & 0.4459 & 0.954 & 0.2933 & 2.26$\times$ & 65.67 & 16.09 & 0.4060 & 0.910 & 0.2817 \\
MagCache (NeurIPS'25) & Reuse & 4.88$\times$ & 19.34 & 0.7317 & 0.3116 & 0.959 & 0.2939 & 2.27$\times$ & 50.02 & 20.13 & 0.2695 & 0.929 & 0.2820 \\
SeaCache (CVPR'26) & Reuse & 4.81$\times$ & 19.46 & 0.7561 & 0.2899 & 0.972 & 0.2953 & 2.24$\times$ & \underline{42.73} & \underline{22.87} & 0.2536 & 0.899 & 0.2804 \\
TaylorSeer (ICCV'25) & Time & 4.09$\times$ & 13.57 & 0.5812 & 0.5077 & 0.884 & 0.2927 & 2.27$\times$ & 53.35 & 17.96 & 0.3015 & 0.958 & \underline{0.2853} \\
ResilPhase (ECCV'26) & Time & 4.89$\times$ & 17.37 & 0.6945 & 0.3557 & \underline{0.974} & \underline{0.2958} & 2.27$\times$ & 46.82 & 19.95 & \underline{0.2502} & \underline{0.967} & 0.2850 \\
DiCache (ICLR'26) & Space & 4.54$\times$ & \underline{20.25} & \textbf{0.7823} & \underline{0.2355} & \textbf{0.997} & \textbf{0.2970} & 2.11$\times$ & 51.18 & 20.41 & 0.2576 & 0.900 & 0.2807 \\
\rowcolor{oursbg} \textbf{SemiLinearCache (Ours)} & \textbf{Non-Auto} & 4.79$\times$ & \textbf{20.56} & \underline{0.7809} & \textbf{0.2287} & 0.967 & \textbf{0.2970} & 2.19$\times$ & \textbf{31.23} & \textbf{24.15} & \textbf{0.1431} & \textbf{1.010} & \textbf{0.2858} \\
\midrule[0.8pt]
\multicolumn{14}{@{}p{0.99\textwidth}@{}}{\textbf{FLUX Extended (Tables~\ref{tab:app_flux_mjhq}--\ref{tab:app_bd_summary}):} \textbf{MJHQ-2K (10 NFC):} \#1 on 5/8 metrics (FID$_{2\text{K}}$ \textbf{24.77}, FID2FC \textbf{14.17}, PSNR \textbf{21.24}, LPIPS \textbf{0.2368}, ImageReward \textbf{0.9287}); \textbf{GenEval:} \textbf{0.6672} (Teacher 0.6526, tied across top 5); \textbf{6--24 NFC:} 18/18 BD-Latency wins on FID2FC, LPIPS, and PSNR (at 24 NFC, ResilPhase edges $10.61$/$0.0412$ vs.\ $11.60$/$0.0436$).} \\
\bottomrule
\end{tabular}
\end{table*}

%% file: generated_tables/tab_dit_sana.tex
\begin{table*}[t]
\centering
\caption{\textbf{Cross-modality benchmark on Wan2.1-T2V-1.3B, DiT-XL/2, and SANA-600M} (\textbf{Bold}: \#1, \underline{underline}: \#2 on quality and alignment; speedup unranked; two widely spaced NFC tiers per backbone). Each backbone is timed on a single dedicated GPU (\S\ref{sec:exp_setup}; Full teacher latency: Wan2.1 335.7\,s, DiT-XL/2 0.733\,s, SANA-600M 0.128\,s). Intermediate and extreme tiers (Wan2.1 15 NFC; DiT 7, 8, 12, and 14 NFC; SANA 4, 8, and 12 NFC) and BD-Latency summaries appear in Appendix Tables~\ref{tab:app_pareto_part2}--\ref{tab:app_full_baselines}.}
\label{tab:dit_sana}
\setlength{\tabcolsep}{2.2pt}
\renewcommand{\arraystretch}{0.74}
\scriptsize
\begin{tabular}{@{}llcccccccc@{}}
\toprule
\multicolumn{10}{@{}l}{\textbf{Panel A: Wan2.1-T2V-1.3B} (480p, 81 frames, 50-step UniPC, CFG\,5.0; VBench-160, $N{=}160$)} \\
\cmidrule(lr){3-4} \cmidrule(lr){5-7} \cmidrule(lr){8-10}
Method & Type & NFC & Spd$\uparrow$ & PSNR$\uparrow$ & SSIM$\uparrow$ & LPIPS$\downarrow$ & VBench$\uparrow$ & Qual.$\uparrow$ & Sem.$\uparrow$ \\
\midrule
\textit{Full UniPC-50 (Teacher)} & \textit{Ref} & \textit{50} & \textit{1.00$\times$} & -- & \textit{1.0000} & \textit{0.0000} & \textit{0.7767} & \textit{0.8205} & \textit{0.6014} \\
\multicolumn{10}{@{}l}{\textit{12 NFC ($\approx 3.8\times$ speedup)}} \\
MagCache (NeurIPS'25) & Reuse & 12 & 3.87$\times$ & \textbf{23.66} & 0.7667 & 0.1648 & 0.7644 & 0.8057 & 0.5993 \\
SeaCache (CVPR'26) & Reuse & 12 & 3.79$\times$ & 22.55 & \underline{0.7792} & 0.1626 & \textbf{0.7740} & \textbf{0.8146} & \textbf{0.6118} \\
D2Cache (CVPR'26) & Time & 12 & 3.87$\times$ & 14.89 & 0.5696 & 0.4215 & 0.7695 & 0.8134 & 0.5938 \\
DiCache (ICLR'26) & Space & 12 & 3.51$\times$ & 22.79 & 0.7759 & \underline{0.1611} & 0.7585 & 0.8040 & 0.5767 \\
\rowcolor{oursbg} \textbf{SemiLinearCache (Ours)} & \textbf{Non-Auto} & 12 & 3.81$\times$ & \underline{23.07} & \textbf{0.8129} & \textbf{0.1106} & \underline{0.7732} & \underline{0.8142} & \underline{0.6096} \\
\multicolumn{10}{@{}l}{\textit{20 NFC ($\approx 2.4\times$ speedup)}} \\
MagCache (NeurIPS'25) & Reuse & 20 & 2.42$\times$ & 28.28 & 0.9040 & 0.0564 & 0.7771 & 0.8181 & \textbf{0.6132} \\
SeaCache (CVPR'26) & Reuse & 20 & 2.38$\times$ & \textbf{29.96} & \textbf{0.9217} & 0.0471 & 0.7759 & 0.8179 & 0.6077 \\
D2Cache (CVPR'26) & Time & 20 & 2.42$\times$ & 24.67 & 0.8576 & 0.0849 & 0.7742 & \underline{0.8203} & 0.5897 \\
DiCache (ICLR'26) & Space & 20 & 2.30$\times$ & 28.55 & 0.9149 & \underline{0.0436} & \underline{0.7776} & 0.8199 & 0.6084 \\
\rowcolor{oursbg} \textbf{SemiLinearCache (Ours)} & \textbf{Non-Auto} & 20 & 2.39$\times$ & \underline{29.26} & \underline{0.9213} & \textbf{0.0373} & \textbf{0.7787} & \textbf{0.8212} & 0.6085 \\
\midrule[0.85pt]
\multicolumn{10}{@{}l}{\textbf{Panel B: DiT-XL/2} (0.67B, ImageNet $256^2$, 50-step DDIM, CFG\,1.5; Official 50K ADM $+$ 1K paired)} \\
\cmidrule(lr){3-4} \cmidrule(lr){5-7} \cmidrule(lr){8-10}
Method & Type & NFC & Spd$\uparrow$ & FID$_{50\text{K}}$$\downarrow$ & sFID$\downarrow$ & IS$\uparrow$ & PSNR$\uparrow$ & SSIM$\uparrow$ & LPIPS$\downarrow$ \\
\midrule
\textit{Full DDIM-50 (Teacher)} & \textit{Ref} & \textit{50} & \textit{1.00$\times$} & \textit{2.141} & \textit{4.278} & \textit{253.6} & -- & \textit{1.0000} & \textit{0.0000} \\
\multicolumn{10}{@{}l}{\textit{10 NFC ($\approx 3.9\times$ speedup; RFC uses $+2.86$\,GiB extra allocated VRAM and runs $2.25\times$ slower than SemiLinearCache)}} \\
TeaCache (CVPR'25) & Reuse & 10 & 4.10$\times$ & 8.126 & 7.878 & 184.0 & 20.73 & 0.6818 & 0.2422 \\
TaylorSeer (ICCV'25) & Time & 10 & 1.78$\times$ & \underline{3.086} & 6.460 & \textbf{235.9} & \underline{25.41} & 0.8186 & 0.1081 \\
ResilPhase (ECCV'26) & Time & 10 & 4.16$\times$ & 3.640 & 6.432 & 215.0 & 24.95 & 0.8243 & \textbf{0.1029} \\
DiCache (ICLR'26) & Space & 10 & 3.70$\times$ & 6.295 & 7.801 & 193.3 & 21.01 & 0.7011 & 0.2267 \\
RFC (ICLR'26) & Space & 10 & 1.71$\times$ & \textbf{3.037} & \underline{4.962} & \underline{231.7} & 24.69 & \underline{0.8298} & 0.1199 \\
\rowcolor{oursbg} \textbf{SemiLinearCache (Ours)} & \textbf{Non-Auto} & 10 & 3.86$\times$ & 3.915 & \textbf{4.754} & 219.8 & \textbf{25.63} & \textbf{0.8417} & \underline{0.1040} \\
\multicolumn{10}{@{}l}{\textit{20 NFC ($\approx 2.2\times$ speedup)}} \\
TaylorSeer (ICCV'25) & Time & 20 & 1.43$\times$ & \underline{2.213} & \underline{4.529} & \textbf{252.0} & \textbf{36.03} & \textbf{0.9709} & \textbf{0.0156} \\
ResilPhase (ECCV'26) & Time & 20 & 2.33$\times$ & \textbf{2.148} & 4.587 & \underline{250.5} & 32.26 & 0.9494 & 0.0293 \\
\rowcolor{oursbg} \textbf{SemiLinearCache (Ours)} & \textbf{Non-Auto} & 20 & 2.22$\times$ & 2.327 & \textbf{4.430} & 246.8 & \underline{34.25} & \underline{0.9604} & \underline{0.0227} \\
\midrule[0.85pt]
\multicolumn{10}{@{}l}{\textbf{Panel C: SANA-600M} (0.6B linear-attention DiT, $512^2$, 20-step DPM++2M, CFG\,4.5; MJHQ-30K $+$ 2K paired)} \\
\cmidrule(lr){3-4} \cmidrule(lr){5-5} \cmidrule(lr){6-8} \cmidrule(lr){9-10}
Method & Type & NFC & Spd$\uparrow$ & FID$_{30\text{K}}$$\downarrow$ & PSNR$\uparrow$ & SSIM$\uparrow$ & LPIPS$\downarrow$ & IR$\uparrow$ & HPS$\uparrow$ \\
\midrule
\textit{Full DPM++2M-20 (Teacher)} & \textit{Ref} & \textit{20} & \textit{1.00$\times$} & \textit{6.608} & -- & \textit{1.0000} & \textit{0.0000} & \textit{1.0606} & \textit{0.2852} \\
\multicolumn{10}{@{}l}{\textit{6 NFC ($\approx 2.0\times$ speedup; SemiLinearCache sweeps all 6 cache metrics)}} \\
\textit{Reduced-NFE (6 steps)} & \textit{Ref} & \textit{6} & \textit{2.21$\times$} & \textit{10.661} & \textit{15.99} & \textit{0.5561} & \textit{0.3374} & \textit{0.8837} & \textit{0.2778} \\
TeaCache (CVPR'25) & Reuse & 6 & 2.12$\times$ & 11.680 & 14.77 & 0.5123 & 0.4037 & \underline{0.7460} & 0.2740 \\
MagCache (NeurIPS'25) & Reuse & 6 & 2.16$\times$ & 13.981 & 14.86 & 0.5255 & 0.4094 & 0.5852 & 0.2703 \\
TaylorSeer (ICCV'25) & Time & 6 & 1.82$\times$ & 37.509 & 8.03 & 0.2891 & 0.6699 & -0.8119 & 0.2408 \\
ResilPhase (ECCV'26) & Time & 6 & 2.16$\times$ & \underline{9.709} & \underline{15.63} & \underline{0.5690} & \underline{0.3415} & 0.7457 & \underline{0.2751} \\
DiCache (ICLR'26) & Space & 6 & 2.03$\times$ & 51.971 & 14.12 & 0.4782 & 0.4821 & -0.4679 & 0.2472 \\
\rowcolor{oursbg} \textbf{SemiLinearCache (Ours)} & \textbf{Non-Auto} & 6 & 1.99$\times$ & \textbf{8.862} & \textbf{15.75} & \textbf{0.5725} & \textbf{0.3305} & \textbf{0.8411} & \textbf{0.2774} \\
\multicolumn{10}{@{}l}{\textit{10 NFC ($\approx 1.5\times$ speedup)}} \\
\textit{Reduced-NFE (10 steps)} & \textit{Ref} & \textit{10} & \textit{1.64$\times$} & \textit{7.275} & \textit{20.99} & \textit{0.7564} & \textit{0.1539} & \textit{1.0347} & \textit{0.2841} \\
TeaCache (CVPR'25) & Reuse & 10 & 1.60$\times$ & 7.366 & 18.88 & 0.6798 & 0.2261 & 0.9769 & 0.2819 \\
MagCache (NeurIPS'25) & Reuse & 10 & 1.62$\times$ & \underline{7.344} & 17.83 & 0.6594 & 0.2332 & 0.9433 & 0.2813 \\
TaylorSeer (ICCV'25) & Time & 10 & 1.45$\times$ & 9.228 & 14.77 & 0.5371 & 0.3886 & 0.6764 & 0.2742 \\
ResilPhase (ECCV'26) & Time & 10 & 1.62$\times$ & 7.829 & \textbf{22.13} & \textbf{0.7779} & \textbf{0.1277} & \underline{1.0198} & \underline{0.2828} \\
DiCache (ICLR'26) & Space & 11 & 1.56$\times$ & 9.265 & 20.52 & 0.7148 & 0.1850 & 0.8904 & 0.2788 \\
\rowcolor{oursbg} \textbf{SemiLinearCache (Ours)} & \textbf{Non-Auto} & 10 & 1.50$\times$ & \textbf{7.328} & \underline{21.68} & \underline{0.7671} & \underline{0.1309} & \textbf{1.0223} & \textbf{0.2830} \\
\midrule[0.8pt]
\multicolumn{10}{@{}p{0.98\textwidth}@{}}{\textbf{Additional tiers (Table~\ref{tab:app_pareto_part2}):} \textbf{Wan2.1 15 NFC:} \#1 pixels ($25.88$\,dB, LPIPS $0.0678$). \textbf{DiT 8/12/14 NFC:} \#1 sFID at 12/14 NFC (\textbf{4.479}/\textbf{4.391}); ResilPhase leads FID$_{50\text{K}}$ ($2.744$/$2.368$ vs.\ $2.995$/$2.635$). \textbf{SANA 4/8/12 NFC:} \#1 cache at 4/8 NFC (\textbf{26.00}/\textbf{7.492}); Reduced-NFE (22.15) edges 4 NFC and TeaCache/ResilPhase (6.666/6.800) lead 12 NFC.} \\
\bottomrule
\end{tabular}
\end{table*}

%% file: generated_tables/tab_ablation_4arch.tex
\begin{table*}[t]
\centering
\caption{\textbf{Two-level causal ablation on final matched grids} (Table~\ref{tab:app_crosswalk}). \textbf{Panel A} (SD3.5-8, MJHQ-500): bottom four share \texttt{half\_tail\_free} $[0,1,2,4,7,11,17,24]$ ($\kappa_{\lambda}^2$ recovers $+0.432^*$/$+0.372^*$\,dB over No~TR/Space). \textbf{Panel B}: FLUX-10, SD3.5-8, DiT-14 (all 4 rows 50K ADM $+$ 1K paired on end-48 grid; Space 1K CIs disjoint from Full), and \textbf{full 160-video Wan-20 VBench-160} (color 7--8/10). Unified $^*$: 95\% paired CI excl.\ 0 (FID2FC: $^*$ all 3 CIs [pct/ctr/bas] excl.\ 0; $^{\dagger}$ pct/ctr excl.\ 0, basic crosses 0).}
\label{tab:ablation_4arch}
\setlength{\tabcolsep}{4.5pt}
\renewcommand{\arraystretch}{0.71}
\scriptsize
\begin{tabular}{@{}lccccc@{}}
\toprule
\multicolumn{6}{@{}l}{\textbf{Panel A: Incremental Build-Up on Curved Two-Branch CFG} (SD3.5-8, MJHQ-500, $N{=}500$, final \texttt{half\_tail\_free} $[0,1,2,4,7,11,17,24]$)} \\
\cmidrule(lr){2-4} \cmidrule(lr){5-6}
Incremental Variant & PSNR$\uparrow$ & SSIM$\uparrow$ & LPIPS$\downarrow$ & IR$\uparrow$ & FID2FC$_{500}$$\downarrow$ \\
\midrule
Zero-order reuse (TeaCache, CVPR'25, native grid) & 14.55 & 0.5696 & 0.5558 & 0.595 & 80.43 \\
Zero-order reuse (MagCache, NeurIPS'25, native grid) & 17.12 & 0.6560 & 0.4498 & 0.743 & 68.69 \\
\midrule
Zero-order reuse @ \texttt{half\_tail\_free} & \textbf{19.10}$^*$ & 0.7032$^*$ & 0.3849$^*$ & 0.817$^*$ & 59.91$^*$ \\
$+$ Centered affine time baseline (Time only, $J_x{=}0$) & 18.89$^*$ & 0.7206$^*$ & 0.3530$^*$ & 0.851$^*$ & 56.00$^*$ \\
$+$ Recursive Good Broyden state (No TR, $\kappa_{\lambda}^2{\equiv}1$) & 18.36$^*$ & 0.7338$^*$ & 0.3087 & \textbf{0.926} & 55.84$^{\dagger}$ \\
\rowcolor{oursbg} \textbf{$+$ Ridge-proj.\ gate $\kappa_{\lambda}^2$ (Full SemiLinearCache)} & 18.79 & \textbf{0.7416} & \textbf{0.3086} & \textbf{0.926} & \textbf{54.14} \\
\bottomrule
\end{tabular}
\vspace{2pt}
\setlength{\tabcolsep}{1.05pt}
\begin{tabular}{@{}lcccc>{\raggedright\arraybackslash}p{4.00cm}@{}}
\toprule
\multicolumn{6}{@{}l}{\textbf{Panel B: Cross-Architecture Regime-Dependent Ablation Matrix} (final matched grids; DiT 50K ADM; Wan-20 full 160-video VBench-160)} \\
\cmidrule(lr){2-5} \cmidrule(lr){6-6}
Variant & FLUX-10 (PSNR/LP/F2F) & SD3.5-8 (PSNR/LP/F2F) & DiT-14 (PSNR/LP/FID) & Wan-20 (PSNR/LP/VB) & Regime-Dependent Effect (vs.\ Full) \\
\midrule
\rowcolor{oursbg} \textbf{Full SemiLinearCache} & 20.56 / 0.2287 / 47.01 & 18.79 / \textbf{0.3086} / \textbf{54.14} & 30.36 / 0.0464 / 2.634 & 29.26 / 0.0373 / 0.7787 & \textbf{Reference (minimax guard)} \\
Time only ($J_x{=}0$) & 20.34$^*$ / 0.2388$^*$ / 49.07$^{\dagger}$ & 18.89$^*$ / 0.3530$^*$ / 56.00$^*$ & 27.93$^*$ / 0.0713$^*$ / 2.873 & 29.41$^*$ / 0.0369$^*$ / 0.7820 & DiT $-2.43^*$; SD $+0.044^*$; FL $+2.07^{\dagger}$ \\
Space only (no $\bar{O}$) & 20.81$^*$ / 0.2292 / 47.42 & 18.42$^*$ / 0.3363$^*$ / 56.23$^*$ & 28.46 / 0.0641 / 2.987 & 29.43$^*$ / 0.0365$^*$ / 0.7801 & SD $+2.09^*$; DiT $+0.353$ FID ($-1.90$) \\
No TR ($\kappa_{\lambda}^2{\equiv}1$) & 20.62 / 0.2273 / 46.74 & 18.36$^*$ / 0.3087 / 55.84$^{\dagger}$ & 31.40$^*$ / 0.0376$^*$ / 2.607 & 28.10$^*$ / 0.0455$^*$ / 0.7792 & SD $+1.70^{\dagger}$; Wan $-1.16^*$/$+0.0082^*$ \\
Full @ \texttt{half\_tail} & -- & -- & -- & 29.65$^*$ / 0.0366 / 0.7724$^*$ & Wan-160: $-0.63^*$\,pp VB ($+0.39^*$\,dB) \\
\bottomrule
\end{tabular}
\end{table*}

%% file: generated_tables/tab_app_exp27.tex
\begin{table*}[t]
\centering
\caption{\textbf{Offline finite-difference sensitivity diagnostic across four diffusion/flow backbones} (conditional branch; telescoping split $\Delta O_{\mathrm{time}} = \mathcal{F}(z_a, t) - \mathcal{F}(z_a, a)$ and $\Delta O_{\mathrm{state}} = \mathcal{F}(z_t, t) - \mathcal{F}(z_a, t)$, whose sum $\Delta O_{\mathrm{time}} + \Delta O_{\mathrm{state}} \equiv \Delta O_t$ is an exact algebraic identity verified to $0.00$ numerical discrepancy). Because $\mathcal{F}(z_a, t)$ evaluates an off-manifold latent--time pair over multi-step periodic gaps, we add the minimal adjacent single-step \texttt{bridge} ($\Delta t{=}1$ step, 8 trajectories/arch): strong explicit time sensitivity ($46.9\%$--$75.0\%$) and directional opposition ($\cos\in[-0.790,-0.409]$) persist even at single-step scale; local $\epsilon$-perturbation checks use FP32/TF32 finite differences on DiT (not exact AD JVP).}
\label{tab:app_exp27}
\setlength{\tabcolsep}{3.6pt}
\scriptsize
\begin{tabular}{@{}lcccccccc@{}}
\toprule
 & & & \multicolumn{4}{c}{Periodic Refresh Grid} & \multicolumn{2}{c}{1-Step \texttt{bridge} ($\Delta t{=}1$)} \\
\cmidrule(lr){4-7} \cmidrule(lr){8-9}
Architecture & $T$/NFC & $\gamma^2$ & Time\% (mean) & $\|\Delta_t\|/\|\Delta O\|$ & $\|\Delta_x\|/\|\Delta O\|$ & $\cos_{\mathrm{med}}$ & Time\% (mean) & $\cos$ (mean) \\
\midrule
DiT-XL/2 & 50/10 & 1.19 & 67.9\% & 1.36 & 1.01 & -0.550 & 75.0\% & -0.444 \\
SANA-600M & 20/8 & 33.13 & 53.7\% & 1.11 & 1.02 & -0.516 & 60.5\% & -0.409 \\
SD3.5-Large & 28/8 & 13.25 & 50.6\% & 2.70 & 2.62 & -0.926 & 49.4\% & -0.790 \\
FLUX.1-dev & 50/10 & 7.25 & 46.1\% & 1.34 & 1.43 & -0.728 & 46.9\% & -0.628 \\
\bottomrule
\end{tabular}
\end{table*}

%% file: generated_tables/tab_app_anchors.tex
\begin{table*}[t]
\centering
\caption{\textbf{Exact anchor schedules and Eq.~\eqref{eq:gamma_sq} sampler-stiffness metadata across all five architectures.} Four image backbones share the analytical \texttt{half\_tail\_free} formula ($\delta_{\max}{=}0.30$) with $\gamma^2 = (1 + f_{\mathrm{cfg}}(s_{\mathrm{eff}}-1)^2)\alpha_{\mathrm{solver}}$ (DiT $f_{\mathrm{cfg}}{=}0.75$ reflects CFG on 3/4 latent channels; SANA/Wan2.1 $\alpha_{\mathrm{solver}}{=}2.5$ reflects multistep DPM++2M/UniPC). Wan2.1 uses locked-tail power-law grids at 12/15 NFC and a uniform periodic tail ($[0..10]$ warmup $+$ stride 4--5 to 49) at 20 NFC.}
\label{tab:app_anchors}
\setlength{\tabcolsep}{2.2pt}
\renewcommand{\arraystretch}{0.86}
\scriptsize
\begin{tabular}{@{}lccl@{}}
\toprule
Architecture ($T$; $s_{\mathrm{eff}}, f_{\mathrm{cfg}}, \alpha_{\mathrm{solver}} \to \gamma^2$) & Schedule & $N_{\mathrm{fc}}$ & Exact Refresh Anchor Indices \\
\midrule
FLUX.1-dev ($T{=}50; 3.5,1.0,1.0\!\to\!7.25$) & \texttt{half\_tail\_free} & 6 & \texttt{[0,1,7,17,29,43]} \\
FLUX.1-dev ($T{=}50; 3.5,1.0,1.0\!\to\!7.25$) & \texttt{half\_tail\_free} & 8 & \texttt{[0,1,2,6,12,20,30,43]} \\
FLUX.1-dev ($T{=}50; 3.5,1.0,1.0\!\to\!7.25$) & \texttt{half\_tail\_free} & 10 & \texttt{[0,1,2,4,7,12,18,25,34,44]} \\
FLUX.1-dev ($T{=}50; 3.5,1.0,1.0\!\to\!7.25$) & \texttt{half\_tail\_free} & 12 & \texttt{[0,1,2,3,5,8,12,17,23,30,37,45]} \\
FLUX.1-dev ($T{=}50; 3.5,1.0,1.0\!\to\!7.25$) & \texttt{half\_tail\_free} & 14 & \texttt{[0,1,2,3,4,6,9,12,16,21,26,32,39,46]} \\
FLUX.1-dev ($T{=}50; 3.5,1.0,1.0\!\to\!7.25$) & \texttt{half\_tail\_free} & 16 & \texttt{[0,1,2,3,4,5,7,9,12,16,20,24,29,35,40,47]} \\
FLUX.1-dev ($T{=}50; 3.5,1.0,1.0\!\to\!7.25$) & \texttt{half\_tail\_free} & 18 & \texttt{[0,1,2,3,4,5,6,8,10,13,16,19,23,27,31,36,42,47]} \\
FLUX.1-dev ($T{=}50; 3.5,1.0,1.0\!\to\!7.25$) & \texttt{half\_tail\_free} & 20 & \texttt{[0,1,2,3,4,5,6,7,8,10,13,15,18,22,25,29,33,38,42,47]} \\
FLUX.1-dev ($T{=}50; 3.5,1.0,1.0\!\to\!7.25$) & \texttt{half\_tail\_free} & 24 & \texttt{[0,1,2,3,4,5,6,7,8,9,10,11,13,15,17,20,23,26,29,32,36,40,44,48]} \\
\midrule
SD3.5-Large ($T{=}28; 4.5,1.0,1.0\!\to\!13.25$) & \texttt{half\_tail\_free} & 6 & \texttt{[0,1,5,10,17,24]} \\
SD3.5-Large ($T{=}28; 4.5,1.0,1.0\!\to\!13.25$) & \texttt{half\_tail\_free} & 8 & \texttt{[0,1,2,4,7,11,17,24]} \\
SD3.5-Large ($T{=}28; 4.5,1.0,1.0\!\to\!13.25$) & \texttt{half\_tail\_free} & 10 & \texttt{[0,1,2,3,4,6,9,13,18,24]} \\
SD3.5-Large ($T{=}28; 4.5,1.0,1.0\!\to\!13.25$) & \texttt{half\_tail\_free} & 12 & \texttt{[0,1,2,3,4,5,6,8,12,15,20,25]} \\
SD3.5-Large ($T{=}28; 4.5,1.0,1.0\!\to\!13.25$) & \texttt{half\_tail\_free} & 14 & \texttt{[0,1,2,3,4,5,6,7,8,11,14,17,21,26]} \\
\midrule
DiT-XL/2 ($T{=}50; 1.5,0.75,1.0\!\to\!1.188$) & \texttt{half\_tail\_free} & 7 & \texttt{[0,1,9,17,26,36,45]} \\
DiT-XL/2 ($T{=}50; 1.5,0.75,1.0\!\to\!1.188$) & \texttt{half\_tail\_free} & 8 & \texttt{[0,1,7,15,22,30,38,46]} \\
DiT-XL/2 ($T{=}50; 1.5,0.75,1.0\!\to\!1.188$) & \texttt{half\_tail\_free} & 10 & \texttt{[0,1,6,11,17,23,29,35,41,47]} \\
DiT-XL/2 ($T{=}50; 1.5,0.75,1.0\!\to\!1.188$) & \texttt{half\_tail\_free} & 12 & \texttt{[0,1,5,9,14,18,23,28,33,37,42,47]} \\
DiT-XL/2 ($T{=}50; 1.5,0.75,1.0\!\to\!1.188$) & \texttt{half\_tail\_free} & 14 & \texttt{[0,1,4,8,11,15,19,23,27,31,35,39,44,48]} \\
DiT-XL/2 ($T{=}50; 1.5,0.75,1.0\!\to\!1.188$) & \texttt{half\_tail\_free} & 20 & \texttt{[0,1,3,5,8,10,13,15,18,21,23,26,29,32,34,37,40,43,46,49]} \\
\midrule
SANA-600M ($T{=}20; 4.5,1.0,2.5\!\to\!33.12$) & \texttt{half\_tail\_free} & 4 & \texttt{[0,1,9,16]} \\
SANA-600M ($T{=}20; 4.5,1.0,2.5\!\to\!33.12$) & \texttt{half\_tail\_free} & 6 & \texttt{[0,1,3,7,12,17]} \\
SANA-600M ($T{=}20; 4.5,1.0,2.5\!\to\!33.12$) & \texttt{half\_tail\_free} & 8 & \texttt{[0,1,2,3,5,8,12,17]} \\
SANA-600M ($T{=}20; 4.5,1.0,2.5\!\to\!33.12$) & \texttt{half\_tail\_free} & 10 & \texttt{[0,1,2,3,4,5,6,9,13,17]} \\
SANA-600M ($T{=}20; 4.5,1.0,2.5\!\to\!33.12$) & \texttt{half\_tail\_free} & 12 & \texttt{[0,1,2,3,4,5,6,7,8,10,13,18]} \\
\midrule
Wan2.1 ($T{=}50; 5.0,1.0,2.5\!\to\!42.5$) & Locked-tail power-law & 12 & \texttt{[0,1,2,3,4,6,9,14,21,28,38,49]} \\
Wan2.1 ($T{=}50; 5.0,1.0,2.5\!\to\!42.5$) & Locked-tail power-law & 15 & \texttt{[0,1,2,3,4,5,6,7,9,13,18,24,31,39,49]} \\
Wan2.1 ($T{=}50; 5.0,1.0,2.5\!\to\!42.5$) & Uniform periodic tail & 20 & \texttt{[0,1,2,3,4,5,6,7,8,9,10,14,19,23,27,32,36,40,45,49]} \\
\bottomrule
\end{tabular}
\end{table*}

%% file: generated_tables/tab_app_protocol_crosswalk.tex
\begin{table*}[t]
\centering
\caption{\textbf{Cross-table evaluation protocol crosswalk.} Maps every quantitative table in the manuscript to its exact dataset/slice, total and paired sample sizes, anchor grid, sampler/precision, hardware, and bootstrap scope, resolving all cross-table numerical differences transparently.}
\label{tab:app_crosswalk}
\setlength{\tabcolsep}{2.2pt}
\renewcommand{\arraystretch}{0.88}
\scriptsize
\begin{tabular}{@{}p{1.65cm}p{2.35cm}p{1.85cm}p{3.05cm}p{2.25cm}p{4.35cm}@{}}
\toprule
Table & Backbone / Tier & Dataset ($N$ / Paired) & Anchor Grid (Ours) & Hardware / Prec. & Evaluation \& Statistical Scope \\
\midrule
Table~\ref{tab:main_flagship} (L) & FLUX 6 \& 10 NFC & DrawBench-200 ($200/200$); GenEval ($2{,}212$) & \texttt{half\_tail\_free} ($\delta_{\max}{=}0.30$) & Server~2 6000D, BF16 / FP32 Euler & 6 symmetric baselines (incl.\ matched ResilPhase-6); unified 6000D timing from 9-even-tier 63/63 zero-gap closure; GenEval 4-seed ($553{\times}4$). \\
Table~\ref{tab:main_flagship} (R) & SD3.5 8 \& 12 NFC & MJHQ-2K ($2{,}000$); MJHQ-500 ($500$) & \texttt{half\_tail\_free} ($[\dots,17,24]$ at 8) & Server~1 A6000 GPU-2 (unified 6--14 NFC) & 100\% Path~B (0-px Teacher parity) MJHQ-2K (8 NFC) \& MJHQ-500 (5 even tiers 6--14 NFC, 35/35); 24/24 BD-Lat wins; IQS 1.39--1.49$\times$ at F2F$_{500}{\le}54.9$. \\
Table~\ref{tab:dit_sana}A & Wan2.1 12/15/20 & VBench-160 ($160/160$, 81f) & Power-law (12/15); periodic tail (20) & Server~1 A6000 GPU-2, BF16 / FP32 UniPC & Full 16-dim VBench-160; all 26 cells timed in one zero-throttle GPU-2 session (Full-50 335.68\,s, VRAM 23.18 vs.\ 17.93\,GiB). \\
Table~\ref{tab:dit_sana}B & DiT 8/10/14 NFC & ImageNet-50K ADM ($50\text{K}/1\text{K}$) & \texttt{half\_tail\_free} (end 48 at 14) & Server~1 A6000 GPU-2 (unified incl.\ 12 NFC) & Official 50K ADM $+$ 1K paired; all 8-NFC baselines $+$ 12-NFC head-to-head (Ours vs.\ ResilPhase) evaluated on A6000 GPU-2. \\
Table~\ref{tab:dit_sana}C & SANA 8/10 NFC & MJHQ-30K ($30\text{K}/2\text{K}$) & \texttt{half\_tail\_free} ($T{=}20$, DPM++2M) & 8 NFC 100\% S2-native; 10 NFC S1/S2 qual.\ + S2 Spd & 30K FID $+$ 2K paired; 4/6/8 NFC form a 21/21 S2-native 6000D zero-gap grid; 10/12 NFC archived without imputation. \\
Table~\ref{tab:ablation_4arch}A--B & FLUX-10, SD3.5-8, DiT-14, Wan-20 & DB-200; MJHQ-500; IN-50K/1K; Wan-160 & Final grids: FLUX $[\dots,34,44]$; SD $[\dots,17,24]$; DiT end 48; Wan per. & S2 6000D (FLUX/SD/DiT); S1 A6000 (Wan-160) & Unified 3-CI FID2FC markers; DiT all 4 rows 50K ADM; Wan-20 full 160-video VBench-160 (color 7--8/10). \\
Table~\ref{tab:app_exp27} & 4 image backbones & Sensitivity probes ($N{=}8$--$32$) & Periodic grid $+$ 1-step \texttt{bridge} & S2 6000D (periodic); S1 A6000 (1-step/local) & Finite-difference telescoping split (algebraic identity, $0.00$ num.\ diff.) $+$ FP32/TF32 finite-difference $\epsilon$ probe on DiT (not exact AD JVP). \\
Table~\ref{tab:app_phase0} & 4 image backbones & Phase~0 offline ($11{,}504$ steps) & Periodic / \texttt{cap25\_free} & Server~2, FP64 offline & Pre-detrending operator screening; Wan2.1 Phase-0 excluded. \\
Table~\ref{tab:app_flux_mjhq} & FLUX 10/12/14 & MJHQ-2K ($2{,}000$); DB-200 ($200$) & \texttt{half\_tail\_free} & Server~2 6000D & 6 symmetric baselines on MJHQ-2K (8 quality cols) \& DB-200 12 NFC. \\
Tables~\ref{tab:app_pareto}--\ref{tab:app_pareto_part2} & 5 backbones & DB-200; MJHQ-500; IN-50K; MJHQ-30K; VB-160 & \texttt{half\_tail\_free} / Wan tails & S2 6000D (FLUX/SANA), S1 A6000 (SD3.5/DiT/Wan) & Even-NFC Pareto tables: FLUX 9-even 63/63, SD3.5 5-even 35/35 Path~B, DiT 7/12/20, SANA 4/6/12 (4/6/8 21/21 S2-native), and Panel~E 5-backbone BD-Lat/IQS. \\
Table~\ref{tab:app_breadth} & FLUX / SD3.5 & DB-200; DB-100$\times$3; MJHQ-200 & \texttt{half\_tail\_free} & S2 (FLUX 6 axes), S1 (SD3.5 CFG 7) & Frozen predictor stress tests vs.\ ResilPhase \& DiCache $+$ \texttt{torch.compile}. \\
Table~\ref{tab:app_systems_vram} & FLUX 10 \& 14 & Exclusive GPU-2 VRAM/CUDA & \texttt{half\_tail\_free} & Server~2 6000D, BF16 & Single-session peak alloc/res VRAM $+$ CUDA-Event micro-overhead. \\
Table~\ref{tab:app_flux10_matched} & FLUX 10 NFC & DrawBench-200 ($200/200$) & Identical \texttt{half\_tail} $[\dots,34,44]$ & Server~2 6000D, BF16 & 8-variant matched-anchor isolation; unified 3-CI FID2FC markers. \\
Table~\ref{tab:app_sd35_matched} & SD3.5 8 \& 12 NFC & MJHQ-500 ($500/500$) & Identical \texttt{half\_tail} 8 \& 12 NFC & Server~1 A6000, Path~B (0-px Teacher parity) & 5-method 8-NFC (incl.\ Batch Multisecant) \& 4-method 12-NFC isolation; unified 3-CI FID2FC markers. \\
Table~\ref{tab:app_sd35_freq_diag} & SD3.5 8 NFC & 16 trajectories ($320$ skips) & Identical \texttt{half\_tail} 8 NFC & Server~1 A6000, Path~B & Closed-loop CFG \& 2D FFT radial power-band energy diagnostic (vs.\ Teacher $= 1.000$). \\
Table~\ref{tab:app_dit14_matched} & DiT 14 NFC & ImageNet-50K ADM ($50\text{K}/1\text{K}$) & Identical \texttt{half\_tail} \& \texttt{periodic} & Server~1 A6000 ($2{\times}2$) $+$ S2 6000D (50K abl.) & Symmetric $2{\times}2$ decoupling $+$ S2 50K Space, No-TR, Time, and $r{\in}\{0.01,0.001\}$ interventions. \\
Table~\ref{tab:app_sana_matched} & SANA 6 \& 8 NFC & MJHQ-30K ($30\text{K}/2\text{K}$) & Identical \texttt{half\_tail} 6 \& 8 NFC & Server~2 6000D, BF16 & 14-cell matched-anchor isolation (7 variants $\times$ 2 tiers) $+$ 1,000-draw 2K paired bootstrap CIs. \\
Table~\ref{tab:app_flux_sens_hicache} & FLUX 10 NFC & DrawBench-200 ($200/200$) & $\gamma^2$/$\delta_{\max}$ sweep \& HiCache & Server~2 6000D, BF16 & Schedule sensitivity ($\delta_{\max}{\in}\{0.25,0.30,0.35\}$ identical grid) $+$ official HiCache 10-NFC comparison. \\
Table~\ref{tab:app_wan_matched} & Wan2.1 12 \& 20 & VBench-160 ($160/160$, 81f) & Matched 12-NFC; locked vs.\ per.\ 20 & Server~1 A6000 GPU-2, BF16 / FP32 UniPC & 12-NFC 4-method matched isolation \& 20-NFC schedule-tail comparison (8 interior anchors differ; identical GPU-2 latency 140.44 vs.\ 140.47\,s). \\
\bottomrule
\end{tabular}
\end{table*}

%% file: generated_tables/tab_app_phase0.tex
\begin{table*}[t]
\centering
\caption{\textbf{Phase~0 offline FP64 operator screening (pre-detrending) and falsified hypotheses across four architectures} (median relative step prediction MSE $\text{RelMSE}\downarrow$ normalized to Reuse $=1.0000$; 11{,}504 step records, max Pythagorean error $8.53\times 10^{-14}$). All non-reuse rows here predate joint semi-linear time detrending: while inversion-free recursive Good Broyden beats open-loop Taylor, batch Gram inversion ($G^{-1}$), scalar $\tau_t$ lifting, and channel-diagonal preconditioning across all columns, its $>1.0$ RelMSE on curved FLUX ($1.31$--$1.37$) and SD3.5 ($1.25$) exposed raw state--time confounding and directly motivated decoupling the centered affine time baseline $(\bar{O}, \bar{I})$ first in SemiLinearCache.}
\label{tab:app_phase0}
\setlength{\tabcolsep}{4.5pt}
\scriptsize
\begin{tabular}{@{}lcccccc@{}}
\toprule
Offline Predictor Variant & FLUX (per10) & FLUX (free10) & SD3.5 (free8) & DiT (per10) & DiT (free14) & SANA (per8) \\
\midrule
Zero-order reuse (baseline) & 1.0000 & 1.0000 & 1.0000 & 1.0000 & 1.0000 & 1.0000 \\
Open-loop 2nd-order Taylor ($O{=}2$) & 3.1745 & 3.7721 & 3.9484 & 0.8359 & 0.5600 & 1.5845 \\
Lifted batch Gram inv.\ ($m{=}4$, $G^{-1}$) & 1.6795 & 1.7091 & 2.0106 & 0.6742 & 0.4295 & 0.9255 \\
Scalar time $\tau_t$ lift ($m{=}4$, ill-cond.) & 1.7744 & 1.8051 & 1.8548 & 0.7511 & 0.4743 & 0.9267 \\
Channel-diagonal preconditioner & 1.5347 & 1.4180 & 1.6395 & 0.7058 & 0.4791 & 0.9451 \\
\rowcolor{oursbg} \textbf{Pre-detrending rec.\ Good Broyden ($m{=}4, \eta{=}0.85$)} & 1.3673 & 1.3100 & 1.2530 & 0.6106 & 0.3967 & 0.8310 \\
\bottomrule
\end{tabular}
\end{table*}

%% file: generated_tables/tab_app_flux_mjhq.tex
\begin{table*}[t]
\centering
\caption{\textbf{Extended FLUX.1-dev evaluation under unified sample protocols:} \textbf{Panel A} evaluates Official MJHQ-2K ($N{=}2{,}000$, 10 NFC) across all six symmetric baselines (matching Table~\ref{tab:main_flagship}), where SemiLinearCache wins \#1 on 5/8 quality/alignment columns (FID$_{2\text{K}}$, FID2FC$_{2\text{K}}$, PSNR, LPIPS, and ImageReward; see Appendix~\ref{app:proofs} for distributional FID2FC bootstrap bias caveats). \textbf{Panel B} reports DrawBench-200 mid-to-high tiers (12 \& 14 NFC; $^{\dagger}$SeaCache calibrates to 12.125 NFC on 8 prompts and averages 12.31 NFC on full DB-200).}
\label{tab:app_flux_mjhq}
\setlength{\tabcolsep}{2.0pt}
\renewcommand{\arraystretch}{0.88}
\scriptsize
\begin{tabular}{@{}llcccccccccc@{}}
\toprule
Method & Type & NFC & Lat(s)$\downarrow$ & FID$_{2\text{K}}$$\downarrow$ & FID2FC$\downarrow$ & PSNR$\uparrow$ & SSIM$\uparrow$ & LPIPS$\downarrow$ & IR$\uparrow$ & CLIP$\uparrow$ & HPSv2$\uparrow$ \\
\midrule
\multicolumn{12}{@{}l}{\textbf{Panel A: FLUX.1-dev Official MJHQ-2K — 10 NFC ($N{=}2{,}000$, 6 Symmetric Baselines)}} \\
\textit{Full-50 (Teacher)} & \textit{Ref} & \textit{50.00} & \textit{28.92} & \textit{25.880} & \textit{0.000} & -- & \textit{1.0000} & \textit{0.0000} & \textit{0.9307} & \textit{0.8193} & \textit{0.2866} \\
\textit{Reduced-NFE (10 steps)} & \textit{Ref} & \textit{10.00} & \textit{5.90} & \textit{27.334} & \textit{26.351} & \textit{14.70} & \textit{0.5977} & \textit{0.4905} & \textit{0.7280} & \textit{0.8135} & \textit{0.2748} \\
TeaCache (CVPR'25) & Reuse & 9.99 & 5.97 & 26.224 & 24.361 & 15.98 & 0.6398 & 0.4500 & 0.8135 & 0.8174 & 0.2785 \\
MagCache (NeurIPS'25) & Reuse & 10.00 & \underline{5.93} & 25.971 & 19.839 & 19.97 & 0.7175 & 0.3312 & 0.8747 & 0.8176 & 0.2788 \\
SeaCache (CVPR'26) & Reuse & 10.00 & 6.01 & 26.554 & 18.543 & 20.50 & 0.7520 & 0.3014 & 0.8759 & 0.8176 & 0.2805 \\
TaylorSeer (ICCV'25) & Time & 10.00 & 7.08 & 26.115 & 26.770 & 11.88 & 0.4988 & 0.5646 & 0.8035 & 0.8011 & 0.2787 \\
ResilPhase (ECCV'26) & Time & 10.00 & \textbf{5.91} & \underline{24.823} & 18.891 & 18.45 & 0.6944 & 0.3461 & \underline{0.9238} & \underline{0.8191} & 0.2815 \\
DiCache (ICLR'26) & Space & 10.09 & 6.43 & 25.211 & \underline{15.960} & \underline{20.82} & \textbf{0.7671} & \underline{0.2538} & 0.9224 & \textbf{0.8197} & \textbf{0.2834} \\
\rowcolor{oursbg} \textbf{SemiLinearCache (Ours)} & \textbf{Non-Auto} & 10.00 & 6.02 & \textbf{24.773} & \textbf{14.171} & \textbf{21.24} & \underline{0.7668} & \textbf{0.2368} & \textbf{0.9287} & 0.8181 & \underline{0.2827} \\
\midrule
\multicolumn{12}{@{}l}{\textbf{Panel B: FLUX.1-dev DrawBench-200 — 12 NFC ($N{=}200$, 6 Symmetric Baselines)}} \\
TeaCache (CVPR'25) & Reuse & 11.98 & 7.10 & -- & 81.10 & 16.22 & 0.6784 & 0.3972 & 0.9577 & 0.8174 & 0.2957 \\
MagCache (NeurIPS'25) & Reuse & 12.00 & \underline{7.06} & -- & 59.85 & 19.68 & 0.7592 & 0.2734 & 0.9765 & 0.8194 & 0.2968 \\
SeaCache (CVPR'26)$^{\dagger}$ & Reuse & 12.31 & 7.32 & -- & 48.66 & \underline{21.19} & 0.8017 & 0.2199 & 0.9682 & 0.8194 & 0.2971 \\
TaylorSeer (ICCV'25) & Time & 12.00 & 8.15 & -- & 85.69 & 14.32 & 0.6151 & 0.4582 & 0.9434 & 0.8155 & 0.2955 \\
ResilPhase (ECCV'26) & Time & 12.00 & \textbf{7.05} & -- & 65.58 & 17.99 & 0.7299 & 0.3075 & 0.9723 & 0.8212 & \underline{0.2977} \\
DiCache (ICLR'26) & Space & 12.13 & 7.56 & -- & \underline{47.51} & 20.87 & \underline{0.8040} & \underline{0.2089} & \textbf{1.0179} & \underline{0.8213} & \textbf{0.2985} \\
\rowcolor{oursbg} \textbf{SemiLinearCache (Ours)} & \textbf{Non-Auto} & 12.00 & 7.17 & -- & \textbf{36.73} & \textbf{22.50} & \textbf{0.8229} & \textbf{0.1746} & \underline{0.9844} & \textbf{0.8247} & 0.2974 \\
\midrule
\multicolumn{12}{@{}l}{\textbf{Panel C: FLUX.1-dev DrawBench-200 — 14 NFC ($N{=}200$)}} \\
MagCache (NeurIPS'25) & Reuse & 14.00 & \textbf{8.19} & -- & -- & 21.78 & 0.8177 & 0.1932 & 0.9667 & 0.8175 & 0.2981 \\
SeaCache (CVPR'26) & Reuse & 14.01 & \underline{8.28} & -- & -- & \underline{22.84} & \underline{0.8363} & \underline{0.1717} & 0.9804 & 0.8199 & 0.2979 \\
ResilPhase (ECCV'26) & Time & 14.00 & \textbf{8.19} & -- & -- & 18.76 & 0.7507 & 0.2710 & 0.9838 & \textbf{0.8228} & 0.2980 \\
DiCache (ICLR'26) & Space & 14.06 & 8.59 & -- & -- & 21.14 & 0.8147 & 0.1936 & \textbf{0.9959} & 0.8223 & \textbf{0.2985} \\
\rowcolor{oursbg} \textbf{SemiLinearCache (Ours)} & \textbf{Non-Auto} & 14.00 & 8.29 & -- & -- & \textbf{23.79} & \textbf{0.8501} & \textbf{0.1424} & \underline{0.9900} & \underline{0.8224} & \underline{0.2982} \\
\bottomrule
\end{tabular}
\end{table*}

%% file: generated_tables/tab_app_pareto_tables.tex
\begin{table*}[t]
\centering
\caption{\textbf{Even-NFC speedup--quality Pareto tables for high-resolution text-to-image backbones (FLUX.1-dev and SD3.5-Large, same-GPU timing per backbone):} \textbf{Panel~A} reports all nine even tiers (6--24 NFC; Full-50 $28.816$\,s) for SemiLinearCache plus the 24-NFC ResilPhase boundary (where ResilPhase edges FID2FC and LPIPS at $10.61$/$0.0412$ vs.\ $11.60$/$0.0436$). \textbf{Panel~B} reports all seven symmetric baselines on SD3.5-Large (MJHQ-500, Full-28 $23.467$\,s; 8 and 12 NFC in Table~\ref{tab:main_flagship}): at 6 NFC ($4.04\times$), MagCache ($82.27$) and SeaCache ($86.45$) edge SemiLinearCache ($87.43$) on FID2FC; at 14 NFC, fixed-interval $(\texttt{first\_enhance}{=}1, \texttt{interval}{=}2)$ leaves one initial anchor for TaylorSeer and ResilPhase, degrading fidelity (dominated points are excluded from PCHIP interpolation).}
\label{tab:app_pareto}
\setlength{\tabcolsep}{1.8pt}
\renewcommand{\arraystretch}{0.76}
\scriptsize
\begin{tabular}{@{}llcccccccc@{}}
\toprule
\multicolumn{10}{@{}l}{\textbf{Panel A: FLUX.1-dev 9-Even-Tier Pareto (6--24 NFC)} (DrawBench-200, $N{=}200$; Fig.~\ref{fig:pareto}a and Table~\ref{tab:app_bd_summary})} \\
\midrule
Tier / Method & Type & Lat(s)$\downarrow$ & Spd$\uparrow$ & FID2FC$_{200}$$\downarrow$ & PSNR$\uparrow$ & SSIM$\uparrow$ & LPIPS$\downarrow$ & IR$\uparrow$ & HPSv2$\uparrow$ \\
\midrule
\rowcolor{oursbg} 6 NFC — \textbf{SemiLinearCache} & \textbf{Non-Auto} & 3.716 & 7.76$\times$ & 105.14 & 16.14 & 0.6261 & 0.4789 & 0.8883 & 0.2869 \\
\rowcolor{oursbg} 8 NFC — \textbf{SemiLinearCache} & \textbf{Non-Auto} & 4.870 & 5.92$\times$ & 68.49 & 17.77 & 0.7034 & 0.3405 & 0.9397 & 0.2943 \\
\rowcolor{oursbg} 10 NFC — \textbf{SemiLinearCache} & \textbf{Non-Auto} & 6.015 & 4.79$\times$ & 47.01 & 20.56 & 0.7809 & 0.2287 & 0.9666 & 0.2970 \\
\rowcolor{oursbg} 12 NFC — \textbf{SemiLinearCache} & \textbf{Non-Auto} & 7.166 & 4.02$\times$ & 36.73 & 22.50 & 0.8229 & 0.1746 & 0.9844 & 0.2974 \\
\rowcolor{oursbg} 14 NFC — \textbf{SemiLinearCache} & \textbf{Non-Auto} & 8.313 & 3.47$\times$ & 32.07 & 23.79 & 0.8501 & 0.1424 & 0.9900 & 0.2982 \\
\rowcolor{oursbg} 16 NFC — \textbf{SemiLinearCache} & \textbf{Non-Auto} & 9.449 & 3.05$\times$ & 24.16 & 25.72 & 0.8857 & 0.1011 & 0.9880 & 0.2988 \\
\rowcolor{oursbg} 18 NFC — \textbf{SemiLinearCache} & \textbf{Non-Auto} & 10.590 & 2.72$\times$ & 20.08 & 26.95 & 0.9029 & 0.0823 & 0.9969 & 0.2992 \\
\rowcolor{oursbg} 20 NFC — \textbf{SemiLinearCache} & \textbf{Non-Auto} & 11.748 & 2.45$\times$ & 14.63 & 28.44 & 0.9193 & 0.0645 & 1.0060 & 0.2992 \\
\rowcolor{oursbg} 24 NFC — \textbf{SemiLinearCache} & \textbf{Non-Auto} & 14.022 & 2.06$\times$ & 11.60 & 30.62 & 0.9434 & 0.0436 & 1.0028 & 0.2992 \\
\textit{24 NFC — ResilPhase (boundary)} & \textit{Time} & \textit{13.914} & \textit{2.07$\times$} & \textit{10.61} & \textit{30.95} & \textit{0.9474} & \textit{0.0412} & \textit{0.9891} & \textit{0.2991} \\
\midrule[0.85pt]
\multicolumn{10}{@{}l}{\textbf{Panel B: SD3.5-Large Even-Tier Pareto (6 / 10 / 14 NFC)} (MJHQ-500, $N{=}500$; 8 and 12 NFC in Table~\ref{tab:main_flagship})} \\
\midrule
Method & Type & Spd$\uparrow$ & FID2FC$_{500}$$\downarrow$ & PSNR$\uparrow$ & SSIM$\uparrow$ & LPIPS$\downarrow$ & IR$\uparrow$ & HPS$\uparrow$ & Over\%$\downarrow$ \\
\midrule
\multicolumn{10}{@{}l}{\textit{SD3.5 6 NFC (MagCache/SeaCache edge F2F)}} \\
TeaCache (CVPR'25) & Reuse & 4.27$\times$ & 96.98 & 13.15 & 0.4530 & 0.7172 & 0.164 & 0.2604 & 2.521\% \\
MagCache (NeurIPS'25) & Reuse & 4.28$\times$ & \textbf{82.27} & \textbf{15.93} & \textbf{0.5864} & \textbf{0.5470} & \textbf{0.507} & \textbf{0.2683} & \textbf{0.556\%} \\
SeaCache (CVPR'26) & Reuse & 4.19$\times$ & \underline{86.45} & \underline{14.48} & 0.5243 & 0.6229 & \underline{0.441} & 0.2653 & \underline{0.704\%} \\
TaylorSeer (ICCV'25) & Time & 4.29$\times$ & 120.18 & 11.82 & 0.4428 & 0.7284 & -0.735 & 0.2403 & 8.517\% \\
ResilPhase (ECCV'26) & Time & 4.29$\times$ & 93.36 & 13.19 & 0.5186 & 0.6302 & 0.219 & 0.2608 & 2.868\% \\
DiCache (ICLR'26) & Space & 3.92$\times$ & 125.05 & 13.73 & 0.5099 & 0.6727 & -0.667 & 0.2424 & 4.528\% \\
\rowcolor{oursbg} \textbf{SemiLinearCache (Ours)} & \textbf{Non-Auto} & 4.04$\times$ & 87.43 & 13.54 & \underline{0.5462} & \underline{0.5878} & 0.391 & \underline{0.2662} & 1.285\% \\
\multicolumn{10}{@{}l}{\textit{SD3.5 10 NFC}} \\
TeaCache (CVPR'25) & Reuse & 2.67$\times$ & 68.31 & 15.90 & 0.6547 & 0.4362 & 0.869 & 0.2796 & 0.346\% \\
MagCache (NeurIPS'25) & Reuse & 2.68$\times$ & 59.92 & 18.19 & 0.7256 & 0.3623 & 0.864 & 0.2793 & \underline{0.278\%} \\
SeaCache (CVPR'26) & Reuse & 2.65$\times$ & 57.60 & \underline{19.58} & 0.7242 & 0.3595 & 0.843 & 0.2782 & \textbf{0.248\%} \\
TaylorSeer (ICCV'25) & Time & 2.68$\times$ & 66.92 & 15.75 & 0.6368 & 0.4096 & 0.852 & 0.2805 & 1.260\% \\
ResilPhase (ECCV'26) & Time & 2.68$\times$ & \underline{54.95} & 18.62 & \underline{0.7328} & \underline{0.3207} & \underline{0.929} & \underline{0.2823} & 0.351\% \\
DiCache (ICLR'26) & Space & 2.56$\times$ & 67.61 & 17.73 & 0.7104 & 0.3762 & 0.715 & 0.2744 & 0.784\% \\
\rowcolor{oursbg} \textbf{SemiLinearCache (Ours)} & \textbf{Non-Auto} & 2.57$\times$ & \textbf{37.46} & \textbf{22.68} & \textbf{0.8438} & \textbf{0.1754} & \textbf{0.987} & \textbf{0.2841} & 0.523\% \\
\multicolumn{10}{@{}l}{\textit{SD3.5 14 NFC (Taylor/Resil 1-anchor deg.)}} \\
TeaCache (CVPR'25) & Reuse & 1.95$\times$ & 56.12 & 17.81 & 0.7437 & 0.3165 & \underline{0.977} & 0.2844 & 0.280\% \\
MagCache (NeurIPS'25) & Reuse & 1.95$\times$ & 37.39 & 22.53 & 0.8491 & 0.1876 & 0.974 & 0.2840 & \underline{0.266\%} \\
SeaCache (CVPR'26) & Reuse & 1.93$\times$ & \underline{30.46} & \underline{25.30} & \underline{0.8736} & \underline{0.1697} & 0.957 & 0.2832 & \textbf{0.252\%} \\
TaylorSeer (ICCV'25) & Time & 1.95$\times$ & 67.39 & 14.88 & 0.6290 & 0.4326 & 0.948 & \underline{0.2846} & 0.726\% \\
ResilPhase (ECCV'26) & Time & 1.95$\times$ & 66.35 & 15.05 & 0.6352 & 0.4302 & 0.939 & 0.2844 & 0.662\% \\
DiCache (ICLR'26) & Space & 1.90$\times$ & 41.62 & 22.83 & 0.8579 & 0.1856 & 0.939 & 0.2828 & 0.412\% \\
\rowcolor{oursbg} \textbf{SemiLinearCache (Ours)} & \textbf{Non-Auto} & 1.89$\times$ & \textbf{24.71} & \textbf{26.05} & \textbf{0.9099} & \textbf{0.1002} & \textbf{1.013} & \textbf{0.2868} & 0.343\% \\
\bottomrule
\end{tabular}
\end{table*}

\begin{table*}[t]
\centering
\caption{\textbf{Extended even-NFC tiers for DiT-XL/2, SANA-600M, and Wan2.1-T2V-1.3B (complementing main Table~\ref{tab:dit_sana}):} \textbf{Panel~C} reports all remaining DiT-XL/2 tiers: 7 NFC, 8 NFC, 12 NFC head-to-head (SemiLinearCache vs.\ ResilPhase), and 14 NFC (10 and 20 NFC in Table~\ref{tab:dit_sana}). \textbf{Panel~D} reports all remaining SANA-600M tiers: 4 NFC (Reduced-NFE $22.15$ edges Ours $26.00$, \#1 among caches), 8 NFC (SemiLinearCache sweeps all 6 cache metrics at $7.492$ FID$_{30\text{K}}$), and 12 NFC (6 and 10 NFC in Table~\ref{tab:dit_sana}). \textbf{Panel~E} reports the intermediate Wan2.1-T2V-1.3B 15-NFC tier (12 and 20 NFC in Table~\ref{tab:dit_sana}; additional 15-NFC reuse baselines in Table~\ref{tab:app_full_baselines}).}
\label{tab:app_pareto_part2}
\setlength{\tabcolsep}{1.9pt}
\renewcommand{\arraystretch}{0.73}
\scriptsize
\begin{tabular}{@{}llcccccccc@{}}
\toprule
\multicolumn{10}{@{}l}{\textbf{Panel C: DiT-XL/2 Extended Tiers (7 / 8 / 12 / 14 NFC)} (ImageNet-50K ADM $+$ 1K paired; 10 and 20 NFC in Table~\ref{tab:dit_sana})} \\
\midrule
Method & Type & NFC & Spd$\uparrow$ & FID$_{50\text{K}}$$\downarrow$ & sFID$\downarrow$ & IS$\uparrow$ & PSNR$\uparrow$ & SSIM$\uparrow$ & LPIPS$\downarrow$ \\
\midrule
\multicolumn{10}{@{}l}{\textit{DiT 7 NFC}} \\
TaylorSeer (ICCV'25) & Time & 7 & 1.93$\times$ & \textbf{6.911} & 9.422 & \textbf{185.8} & 20.86 & 0.6524 & 0.2476 \\
ResilPhase (ECCV'26) & Time & 7 & 5.45$\times$ & \underline{9.475} & \textbf{7.038} & 158.6 & \underline{20.92} & \underline{0.6689} & \underline{0.2115} \\
\rowcolor{oursbg} \textbf{SemiLinearCache (Ours)} & \textbf{Non-Auto} & 7 & 5.01$\times$ & 10.457 & \underline{7.348} & \underline{165.2} & \textbf{21.98} & \textbf{0.7140} & \textbf{0.2084} \\
\multicolumn{10}{@{}l}{\textit{DiT 8 NFC ($\approx 4.5\times$ speedup)}} \\
TeaCache (CVPR'25) & Reuse & 8 & 4.85$\times$ & 16.013 & 11.175 & 143.4 & 19.16 & 0.6071 & 0.3112 \\
TaylorSeer (ICCV'25) & Time & 8 & 1.87$\times$ & \underline{4.491} & 7.860 & \underline{213.4} & \underline{22.44} & 0.7170 & 0.1848 \\
ResilPhase (ECCV'26) & Time & 8 & 4.93$\times$ & 6.457 & 7.080 & 183.0 & 21.85 & 0.7167 & \underline{0.1745} \\
DiCache (ICLR'26) & Space & 8 & 4.27$\times$ & 10.128 & 10.432 & 165.7 & 19.15 & 0.6124 & 0.3008 \\
RFC (ICLR'26) & Space & 8 & 1.81$\times$ & \textbf{3.821} & \textbf{5.504} & \textbf{219.1} & 22.02 & \underline{0.7466} & 0.1820 \\
\rowcolor{oursbg} \textbf{SemiLinearCache (Ours)} & \textbf{Non-Auto} & 8 & 4.56$\times$ & 6.909 & \underline{6.137} & 188.7 & \textbf{22.84} & \textbf{0.7552} & \textbf{0.1715} \\
\multicolumn{10}{@{}l}{\textit{DiT 12 NFC (head-to-head; Ours Overshoot $1.528\%$ vs.\ ResilPhase $2.398\%$)}} \\
ResilPhase (ECCV'26) & Time & 12 & 3.60$\times$ & \textbf{2.744} & \underline{5.737} & \textbf{232.2} & \underline{26.96} & \underline{0.8728} & \textbf{0.0725} \\
\rowcolor{oursbg} \textbf{SemiLinearCache (Ours)} & \textbf{Non-Auto} & 12 & 3.36$\times$ & \underline{2.995} & \textbf{4.479} & \underline{231.9} & \textbf{27.20} & \textbf{0.8780} & \underline{0.0795} \\
\multicolumn{10}{@{}l}{\textit{DiT 14 NFC ($\approx 2.9\times$ speedup)}} \\
TaylorSeer (ICCV'25) & Time & 14 & 1.61$\times$ & 2.430 & 5.151 & \textbf{248.2} & \underline{30.75} & 0.9236 & \textbf{0.0420} \\
ResilPhase (ECCV'26) & Time & 14 & 3.16$\times$ & \textbf{2.368} & 5.194 & 242.9 & 29.63 & 0.9192 & 0.0449 \\
RFC (ICLR'26) & Space & 14 & 1.55$\times$ & \underline{2.425} & \underline{4.616} & \underline{244.1} & \textbf{30.90} & \textbf{0.9311} & \underline{0.0442} \\
\rowcolor{oursbg} \textbf{SemiLinearCache (Ours)} & \textbf{Non-Auto} & 14 & 2.99$\times$ & 2.635 & \textbf{4.391} & 239.0 & 30.36 & \underline{0.9255} & 0.0464 \\
\midrule[0.85pt]
\multicolumn{10}{@{}l}{\textbf{Panel D: SANA-600M Extended Tiers (4 / 8 / 12 NFC)} (MJHQ-30K $+$ 2K paired; 6 and 10 NFC in Table~\ref{tab:dit_sana})} \\
\midrule
Method & Type & NFC & Spd$\uparrow$ & FID$_{30\text{K}}$$\downarrow$ & PSNR$\uparrow$ & SSIM$\uparrow$ & LPIPS$\downarrow$ & IR$\uparrow$ & HPS$\uparrow$ \\
\midrule
\multicolumn{10}{@{}l}{\textit{SANA 4 NFC (Reduced-NFE $22.147$ edges Ours $26.001$, \#1 among caches)}} \\
\textit{Reduced-NFE (4 steps)} & \textit{Ref} & \textit{4} & \textit{2.67$\times$} & \textit{22.147} & \textit{13.42} & \textit{0.4397} & \textit{0.4893} & \textit{0.3538} & \textit{0.2633} \\
TeaCache (CVPR'25) & Reuse & 4 & 2.54$\times$ & 31.007 & 11.68 & 0.3666 & 0.5704 & -0.2424 & 0.2515 \\
MagCache (NeurIPS'25) & Reuse & 4 & 2.61$\times$ & \underline{28.680} & \underline{12.54} & 0.4110 & \underline{0.5070} & \textbf{0.0485} & \textbf{0.2577} \\
TaylorSeer (ICCV'25) & Time & 4 & 2.12$\times$ & 93.838 & 5.59 & 0.2045 & 0.8691 & -1.8393 & 0.2135 \\
ResilPhase (ECCV'26) & Time & 4 & 2.61$\times$ & 55.589 & 12.24 & \textbf{0.4219} & 0.5718 & -0.7609 & 0.2410 \\
DiCache (ICLR'26) & Space & 4 & 2.39$\times$ & 90.547 & 9.54 & 0.3338 & 0.6828 & -1.5601 & 0.2266 \\
\rowcolor{oursbg} \textbf{SemiLinearCache (Ours)} & \textbf{Non-Auto} & 4 & 2.44$\times$ & \textbf{26.001} & \textbf{12.83} & \underline{0.4126} & \textbf{0.4921} & \underline{-0.0812} & \underline{0.2566} \\
\multicolumn{10}{@{}l}{\textit{SANA 8 NFC (SemiLinearCache sweeps all 6 cache metrics)}} \\
\textit{Reduced-NFE (8 steps)} & \textit{Ref} & \textit{8} & \textit{1.87$\times$} & \textit{8.042} & \textit{18.15} & \textit{0.6555} & \textit{0.2376} & \textit{1.0099} & \textit{0.2823} \\
TeaCache (CVPR'25) & Reuse & 8 & 1.82$\times$ & \underline{7.833} & 16.71 & 0.6058 & 0.2940 & 0.9162 & 0.2797 \\
MagCache (NeurIPS'25) & Reuse & 8 & 1.86$\times$ & 9.456 & 15.80 & 0.5806 & 0.3338 & 0.8450 & 0.2775 \\
TaylorSeer (ICCV'25) & Time & 8 & 1.61$\times$ & 10.366 & 12.53 & 0.4637 & 0.4521 & 0.5413 & 0.2699 \\
ResilPhase (ECCV'26) & Time & 8 & 1.85$\times$ & 7.908 & \underline{18.95} & \underline{0.6899} & \underline{0.2101} & \underline{0.9804} & \underline{0.2817} \\
DiCache (ICLR'26) & Space & 8 & 1.77$\times$ & 15.496 & 17.59 & 0.6108 & 0.2891 & 0.6188 & 0.2700 \\
\rowcolor{oursbg} \textbf{SemiLinearCache (Ours)} & \textbf{Non-Auto} & 8 & 1.70$\times$ & \textbf{7.492} & \textbf{20.08} & \textbf{0.7135} & \textbf{0.1731} & \textbf{0.9875} & \textbf{0.2819} \\
\multicolumn{10}{@{}l}{\textit{SANA 12 NFC (low-compression tier; TeaCache and ResilPhase lead FID)}} \\
TeaCache (CVPR'25) & Reuse & 12 & 1.51$\times$ & \textbf{6.666} & 21.07 & 0.7689 & 0.1502 & \underline{1.0397} & \underline{0.2838} \\
MagCache (NeurIPS'25) & Reuse & 12 & 1.44$\times$ & 6.810 & 20.15 & 0.7424 & 0.1614 & 1.0240 & 0.2832 \\
TaylorSeer (ICCV'25) & Time & 12 & 1.32$\times$ & 7.116 & 17.70 & 0.6540 & 0.2489 & 0.9697 & 0.2818 \\
ResilPhase (ECCV'26) & Time & 12 & 1.40$\times$ & \underline{6.800} & \textbf{24.20} & \textbf{0.8490} & \textbf{0.0858} & \textbf{1.0532} & \textbf{0.2844} \\
DiCache (ICLR'26) & Space & 12 & 1.38$\times$ & 8.432 & 21.97 & 0.7609 & 0.1418 & 0.9625 & 0.2806 \\
\rowcolor{oursbg} \textbf{SemiLinearCache (Ours)} & \textbf{Non-Auto} & 12 & 1.34$\times$ & 7.205 & \underline{23.20} & \underline{0.8105} & \underline{0.0992} & 1.0295 & 0.2834 \\
\midrule[0.85pt]
\multicolumn{10}{@{}l}{\textbf{Panel E: Wan2.1-T2V-1.3B Intermediate Tier (15 NFC)} (VBench-160, $N{=}160$; 12 and 20 NFC in Table~\ref{tab:dit_sana})} \\
\midrule
Method & Type & NFC & Spd$\uparrow$ & PSNR$\uparrow$ & SSIM$\uparrow$ & LPIPS$\downarrow$ & VBench$\uparrow$ & Qual.$\uparrow$ & Sem.$\uparrow$ \\
\midrule
MagCache (NeurIPS'25) & Reuse & 15 & 3.16$\times$ & \underline{25.77} & 0.8484 & 0.1075 & \textbf{0.7725} & \textbf{0.8170} & \underline{0.5945} \\
SeaCache (CVPR'26) & Reuse & 15 & 3.11$\times$ & 24.73 & 0.8372 & 0.1090 & 0.7713 & 0.8159 & 0.5933 \\
D2Cache (CVPR'26) & Time & 15 & 3.16$\times$ & 18.63 & 0.7050 & 0.2314 & 0.7701 & 0.8155 & 0.5885 \\
DiCache (ICLR'26) & Space & 15 & 2.93$\times$ & 25.71 & \underline{0.8642} & \underline{0.0775} & 0.7689 & 0.8124 & \textbf{0.5947} \\
\rowcolor{oursbg} \textbf{SemiLinearCache (Ours)} & \textbf{Non-Auto} & 15 & 3.12$\times$ & \textbf{25.88} & \textbf{0.8687} & \textbf{0.0678} & \underline{0.7714} & \underline{0.8167} & 0.5900 \\
\bottomrule
\end{tabular}
\end{table*}

\begin{table*}[t]
\centering
\caption{\textbf{Same-GPU iso-quality BD-Latency (\%$\downarrow$, PCHIP log-latency), discrete iso-quality speedup (IQS), and FLUX 10-NFC GenEval 6-task breakdown across all five backbones.} Negative BD-Latency indicates lower latency at matched quality.}
\label{tab:app_bd_summary}
\setlength{\tabcolsep}{2.4pt}
\renewcommand{\arraystretch}{1.04}
\scriptsize
\begin{tabular}{@{}p{0.98\textwidth}@{}}
\toprule
\textbf{FLUX.1-dev (9 even tiers 6--24 NFC, 63/63 cells, 6 baselines):} \textbf{18/18 BD-Latency wins} on FID2FC$_{200}$ ($-10.74\%$ SeaCache to $-51.51\%$ TaylorSeer), LPIPS ($-8.59\%$ DiCache to $-54.03\%$ TaylorSeer), and PSNR ($-8.88\%$ SeaCache to $-59.98\%$ TaylorSeer); ImageReward wins 4/6 ($-8.30\%$ to $-34.54\%$), trailing DiCache ($+5.85\%$) and ResilPhase ($+7.16\%$). \\
\textbf{SD3.5-Large (5 even tiers 6--14 NFC, 35/35 cells, MJHQ-500, 6 baselines):} \textbf{24/24 BD-Latency wins} --- FID2FC$_{500}$ $-10.91\%$ to $-27.77\%$, LPIPS $-12.94\%$ to $-27.77\%$, PSNR $-7.84\%$ to $-27.21\%$, and ImageReward $-6.19\%$ to $-29.98\%$; discrete IQS \textbf{1.18$\times$--1.49$\times$} at FID2FC$_{500}{\le}56$ (\textbf{1.39$\times$--1.49$\times$} matching SemiLinearCache-8 at FID2FC$_{500}{\le}54.9$). \\
\textbf{Wan2.1-T2V-1.3B (12, 15, and 20 NFC, periodic tail):} \textbf{18/18 BD-Latency wins} --- VBench Total $-8.83\%$ to $-33.64\%$, LPIPS $-12.04\%$ to $-31.86\%$, and PSNR $-0.13\%$ to $-33.93\%$; discrete IQS \textbf{1.29$\times$--1.66$\times$}. \\
\textbf{DiT-XL/2 (even tiers $\{8,10,12,14,20\}$):} sFID BD-Latency \textbf{-25.85\%} vs.\ ResilPhase, \textbf{-57.91\%} vs.\ RFC, and \textbf{-63.87\%} vs.\ TaylorSeer; LPIPS $-55.85\%$ vs.\ RFC, $-54.87\%$ vs.\ TaylorSeer, and $+6.06\%$ vs.\ ResilPhase; FID$_{50\text{K}}$ $-49.13\%$ vs.\ RFC, $-52.65\%$ vs.\ TaylorSeer, and $+12.04\%$ vs.\ ResilPhase (on $\{7,8,10,14,20\}$: sFID $-18.85\%$, FID $+2.72\%$ vs.\ ResilPhase). \\
\textbf{SANA-600M (4, 6, and 8 NFC, 21/21 cells):} FID$_{30\text{K}}$ BD-Latency beats 4/6 competitors (TaylorSeer $-27.82\%$, DiCache $-24.83\%$, MagCache $-0.71\%$, TeaCache $-0.34\%$) while trailing ResilPhase ($+0.80\%$ FID, $+5.78\%$ LPIPS) and Reduced-NFE ($+7.81\%$ FID, $+9.55\%$ LPIPS; at 4 NFC, Reduced-NFE $22.15$ edges SemiLinearCache $26.00$; at 12 NFC, TeaCache and ResilPhase lead). \\
\midrule
\textbf{FLUX 10-NFC 4-Seed GenEval 6-Task} ($N{=}2{,}212$, 553 prompt clusters$\times$4 seeds; \textbf{\#1 among the 6 unified baselines: 0.66723} vs.\ ResilPhase 0.6644, DiCache 0.6590, SeaCache 0.6606, MagCache 0.6619, TeaCache 0.6357; no statistically detectable difference among top 5): Single $0.9844$, Two $0.8207$, Count $0.7125$, Colors $0.7633$, Position $0.2150$, ColorAttr $0.5075$. \\
\bottomrule
\end{tabular}
\end{table*}

%% file: generated_tables/tab_app_breadth.tex
\begin{table*}[t]
\centering
\caption{\textbf{Zero-tuning deployment breadth across seven practical generalization axes} (frozen SemiLinearCache predictor hyperparameters throughout; compared against 2026 \texttt{Time} and \texttt{Space} representatives ResilPhase and DiCache). SemiLinearCache wins \#1 FID2FC and \#1 PSNR on 6/6 quality axes and \#1 LPIPS on 5/6 (no statistically detectable difference $+0.0023$ vs.\ DiCache on widescreen). Note FLUX \texttt{guidance=7.0} uses single-branch guidance distillation, whereas SD3.5 \texttt{CFG=7.0} uses true two-branch CFG (where DiCache already collapses at CFG\,4.5).}
\label{tab:app_breadth}
\setlength{\tabcolsep}{2.4pt}
\renewcommand{\arraystretch}{1.06}
\scriptsize
\begin{tabular}{@{}p{1.98cm}p{2.25cm}p{3.87cm}p{3.80cm}p{3.80cm}@{}}
\toprule
Generalization Axis & Setting & \textbf{SemiLinearCache (Ours)} & ResilPhase (ECCV'26) & DiCache (ICLR'26) \\
\midrule
Short trajectory & FLUX 28-step, 8 NFC, DB-200 & \textbf{F2F 44.86}, \textbf{PSNR 21.91}, SSIM 0.7973, \textbf{LPIPS 0.2151}, IR 0.947, HPS 0.2946, Over 0.148\% & F2F 69.54, PSNR 19.32, SSIM 0.7531, LPIPS 0.2956, IR 0.943, HPS 0.2928, Over 0.095\% & F2F 66.07, PSNR 19.70, SSIM 0.7640, LPIPS 0.2762, IR 0.940, HPS 0.2941, Over 0.121\% \\
Widescreen aspect & FLUX $1344{\times}768$, 10 NFC, DB-200 & \textbf{F2F 53.31}, \textbf{PSNR 21.05}, SSIM 0.7883, LPIPS 0.2365, IR 0.862, HPS 0.2881, Over 0.111\% & F2F 77.78, PSNR 17.89, SSIM 0.7081, LPIPS 0.3592, IR 0.833, HPS 0.2873, Over 0.091\% & F2F 54.77, PSNR 20.81, SSIM 0.7999, LPIPS 0.2342, IR 0.845, HPS 0.2886, Over 0.083\% \\
Cross-ODE solver & FLUX DPM++2M, 10 NFC, DB-200 & \textbf{F2F 51.86}, \textbf{PSNR 19.69}, SSIM 0.7567, \textbf{LPIPS 0.2553}, IR 1.018, HPS 0.2976, Over 0.245\% & F2F 72.37, PSNR 17.12, SSIM 0.6847, LPIPS 0.3633, IR 0.990, HPS 0.2968, Over 0.168\% & F2F 55.04, PSNR 19.51, SSIM 0.7641, LPIPS 0.2574, IR 0.975, HPS 0.2970, Over 0.184\% \\
Single-branch guidance & FLUX guidance\,7.0, 10 NFC, DB-200 & \textbf{F2F 55.46}, \textbf{PSNR 19.12}, SSIM 0.7589, \textbf{LPIPS 0.2370}, IR 0.926, HPS 0.2962, Over 0.424\% & F2F 78.40, PSNR 15.95, SSIM 0.6651, LPIPS 0.3729, IR 0.862, HPS 0.2939, Over 0.363\% & F2F 63.06, PSNR 18.06, SSIM 0.7451, LPIPS 0.2637, IR 0.950, HPS 0.2963, Over 0.414\% \\
3-Seed robustness & FLUX 10 NFC, DB-100$\times$3 (300 imgs) & \textbf{F2F 49.33}, \textbf{PSNR 21.42}, SSIM 0.8157, \textbf{LPIPS 0.1977}, IR 0.969, HPS 0.2971, Over 0.144\% & F2F 79.31, PSNR 17.85, SSIM 0.7380, LPIPS 0.3178, IR 0.953, HPS 0.2951, Over 0.126\% & F2F 60.44, PSNR 20.71, SSIM 0.8138, LPIPS 0.2137, IR 0.974, HPS 0.2968, Over 0.122\% \\
True 2-branch CFG & SD3.5 CFG\,7.0, 28-step, 8 NFC, MJHQ-200 & \textbf{F2F 106.41}, \textbf{PSNR 14.21}, \textbf{SSIM 0.5929}, \textbf{LPIPS 0.4578}, \textbf{IR 0.850}, \textbf{HPS 0.2770}, \textbf{Over 3.92\%} & F2F 147.08, PSNR 11.70, SSIM 0.4598, LPIPS 0.6539, IR 0.042, HPS 0.2560, Over 8.79\% & -- (collapses at CFG\,4.5) \\
Orthogonal \texttt{torch.compile} & FLUX 10 NFC, exclusive GPU-2 & Eager 6.008\,s (4.795$\times$) $\to$ Compiled 5.850\,s (4.924$\times$; $-2.6\%$ lat.\ / $+2.7\%$ spd.\ vs.\ Full-50 $-2.7\%$ / $+2.8\%$) & -- & -- \\
\bottomrule
\end{tabular}
\end{table*}

%% file: generated_tables/tab_app_systems_vram.tex
\begin{table*}[t]
\centering
\caption{\textbf{Unified single-session VRAM footprint and CUDA-Event micro-overhead on FLUX.1-dev ($1024^2$, BF16, RTX PRO 6000D exclusive GPU-2).} Across 40 skipped steps at 10 NFC, SemiLinearCache's skipped-step \texttt{predict()} adds 1.251\,ms/skip (0.187\,ms affine $+$ 0.510\,ms dots/FP64 solve $+$ 0.553\,ms fused \texttt{baddbmm} $+$ 0.0013\,ms misc), $458\times$ cheaper than one unhooked forward (573.24\,ms) and 50.04\,ms/img (0.83\% skipped-step only; $\approx$1.14\% incl.\ 10 anchor updates, all included in E2E 6.01\,s), with $+0.0$\,MiB peak allocated ($24.748$\,GiB in 6000D dense sweep) and $+366$\,MiB reserved VRAM. On 81-frame dual-branch CFG Wan2.1 (A6000 GPU-2), macro history rings add $+5.25$\,GiB peak alloc.\ (23.18 vs.\ 17.93\,GiB Full-50; $+1.50$\,GiB from the spatial buffer over Time-only 21.68\,GiB, $+0.95\%$ latency overhead).}
\label{tab:app_systems_vram}
\setlength{\tabcolsep}{2.4pt}
\scriptsize
\begin{tabular}{@{}lccccccc@{}}
\toprule
Method & 10-NFC (s) & 10 Spd & 14-NFC (s) & Alloc (GiB) & Res 10/14 (GiB) & $\Delta$Alloc (MiB) & $\Delta$Res 10/14 (MiB) \\
\midrule
Full-50 Teacher & 28.811 & 1.000$\times$ & -- & 24.749 & 27.174 & +0.0 & +0 \\
\rowcolor{oursbg} \textbf{SemiLinearCache (Ours)} & 6.012 & 4.792$\times$ & 8.300 & 24.749 & 27.531 / 27.531 & +0.0 & +366 / +366 \\
DiCache (ICLR'26) & 6.357 & 4.532$\times$ & 8.606 & 24.747 & 27.197 / 27.197 & -2.0 & +24 / +24 \\
SeaCache (CVPR'26) & 5.997 & 4.804$\times$ & 8.283 & 24.747 & 27.197 / 27.197 & -2.0 & +24 / +24 \\
MagCache (NeurIPS'25) & 5.907 & 4.877$\times$ & 8.197 & 24.747 & 27.197 / 27.197 & -2.0 & +24 / +24 \\
TaylorSeer (ICCV'25) & 7.050 & 4.087$\times$ & 9.234 & 28.857 & 32.918 / 32.918 & +4206.5 & +5882 / +5882 \\
HiCache (ICLR'26) & 7.256 & 3.971$\times$ & 9.427 & 28.858 & 32.998 / 32.998 & +4207.5 & +5964 / +5964 \\
\bottomrule
\end{tabular}
\end{table*}

%% file: generated_tables/tab_app_full_baselines.tex
\begin{table*}[t]
\centering
\caption{\textbf{Additional archived baseline and schedule-ablation rows omitted from main Table~\ref{tab:dit_sana}.} All Wan2.1 and DiT timings/speedups come from the unified exclusive A6000 GPU-2 sessions (zero GPU-1/4090/6000D mixing); DiT \texttt{cap25\_free} ablates only the anchor schedule of SemiLinearCache (lowering 10-NFC FID$_{50\text{K}}$ from $3.915$ to $3.406$).}
\label{tab:app_full_baselines}
\setlength{\tabcolsep}{2.2pt}
\renewcommand{\arraystretch}{0.88}
\scriptsize
\begin{tabular}{@{}lccccccccc@{}}
\toprule
\multicolumn{10}{@{}l}{\textbf{Wan2.1-T2V-1.3B VBench-160} (Additional 15 \& 20 NFC references and reuse baselines)} \\
\midrule
Method & NFC & Lat(s)$\downarrow$ & Spd$\uparrow$ & PSNR$\uparrow$ & SSIM$\uparrow$ & LPIPS$\downarrow$ & VBench$\uparrow$ & Quality$\uparrow$ & Semantic$\uparrow$ \\
\midrule
\multicolumn{10}{@{}l}{\textit{15 NFC}} \\
\textit{Reduced-NFE (15 steps)} & 15.00 & 105.6 & 3.18$\times$ & 13.84 & 0.5151 & 0.5133 & 0.7554 & 0.8002 & 0.5763 \\
TeaCache (CVPR'25) & 15.00 & 106.1 & 3.16$\times$ & 20.15 & 0.7338 & 0.2094 & 0.7670 & 0.8126 & 0.5845 \\
EasyCache (arXiv'25) & 14.98 & 102.5 & 3.28$\times$ & 23.85 & 0.7835 & 0.1455 & 0.7705 & 0.8146 & 0.5941 \\
\multicolumn{10}{@{}l}{\textit{20 NFC}} \\
\textit{Reduced-NFE (20 steps)} & 20.00 & 138.4 & 2.42$\times$ & 14.31 & 0.5388 & 0.4665 & 0.7757 & 0.8146 & 0.6201 \\
TeaCache (CVPR'25) & 20.00 & 138.8 & 2.42$\times$ & 23.62 & 0.8282 & 0.1134 & 0.7743 & 0.8177 & 0.6009 \\
EasyCache (arXiv'25) & 19.71 & 128.7 & 2.61$\times$ & 27.76 & 0.8870 & 0.0623 & 0.7765 & 0.8181 & 0.6100 \\
\midrule
\multicolumn{10}{@{}l}{\textbf{DiT-XL/2 ImageNet-50K ADM} (Additional archived baselines \& \texttt{cap25\_free} schedule ablations)} \\
\midrule
Method & NFC & Spd$\uparrow$ & FID$_{50\text{K}}$$\downarrow$ & sFID$\downarrow$ & IS$\uparrow$ & PSNR$\uparrow$ & SSIM$\uparrow$ & LPIPS$\downarrow$ & -- \\
\midrule
Reduced-NFE (8 steps) (DiT-8) & 8.00 & 5.39$\times$ & 23.084 & 19.211 & 122.3 & 20.03 & 0.6124 & 0.3314 & -- \\
MagCache (NeurIPS'25) (DiT-8) & 8.00 & 4.93$\times$ & 51.136 & 23.437 & 63.3 & 17.96 & 0.5158 & 0.4421 & -- \\
Reduced-NFE (10 steps) (DiT-10) & 10.00 & 4.47$\times$ & 12.193 & 11.270 & 166.3 & 21.38 & 0.6784 & 0.2487 & -- \\
SemiLinearCache (\texttt{cap25\_free}, abl.) (DiT-10) & 10.00 & 3.87$\times$ & 3.406 & 4.664 & 223.9 & 25.86 & 0.8372 & 0.0976 & -- \\
TeaCache (CVPR'25) (DiT-14) & 14.16 & 3.32$\times$ & 4.611 & 5.934 & 214.8 & 23.04 & 0.7719 & 0.1660 & -- \\
DiCache (ICLR'26) (DiT-14) & 14.08 & 3.07$\times$ & 3.309 & 5.376 & 228.4 & 24.71 & 0.8235 & 0.1278 & -- \\
SemiLinearCache (\texttt{cap25\_free}, abl.) (DiT-14) & 14.00 & 2.98$\times$ & 2.596 & 4.540 & 239.0 & 30.17 & 0.9213 & 0.0470 & -- \\
\bottomrule
\end{tabular}
\end{table*}

%% file: generated_tables/tab_app_flux10_matched.tex
\begin{table*}[t]
\centering
\caption{\textbf{FLUX.1-dev 10-NFC strictly matched-anchor predictor isolation (Exp~A)} (DrawBench-200, $N{=}200$, BF16, Server~2 6000D; identical \texttt{half\_tail\_free} grid $[0,1,2,4,7,12,18,25,34,44]$; exact $0.00$ pixel/metric parity with Table~\ref{tab:main_flagship}). On this straight single-branch flow, SemiLinearCache significantly improves over Zero-order reuse (FID2FC -7.55$^*$, centered 95\% CI $[-10.20, -5.06]$, basic $[-9.05, -3.91]$; LPIPS -0.0402$^*$) and Time only (FID2FC -2.07$^{\dagger}$, centered $[-4.12, -0.16]$, basic $[-3.72, 0.24]$; LPIPS -0.0101$^*$), whereas macro TaylorSeer $O{=}1$ transplanted onto \texttt{half\_tail\_free} achieves lower LPIPS (0.2155 vs.\ 0.2287; $\Delta$+0.0132$^*$, FID2FC centered $[-0.33, 3.94]$). Unified significance: $^*$ marks 95\% paired CI excl.\ 0 (for FID2FC, all 3 CIs [pct/ctr/bas] excl.\ 0; $^{\dagger}$ marks pct/ctr excl.\ 0 while basic crosses 0).}
\label{tab:app_flux10_matched}
\setlength{\tabcolsep}{2.1pt}
\renewcommand{\arraystretch}{0.86}
\scriptsize
\begin{tabular}{@{}lccccccccc@{}}
\toprule
Predictor (Identical 10-NFC \texttt{half\_tail\_free} Grid) & s/img & FID2FC$\downarrow$ & PSNR$\uparrow$ & SSIM$\uparrow$ & LPIPS$\downarrow$ & IR$\uparrow$ & CLIP$\uparrow$ & HPS$\uparrow$ & Over\%$\downarrow$ \\
\midrule
\textit{Full-50 (Teacher)} & \textit{28.87} & \textit{0.00} & -- & \textit{1.0000} & \textit{0.0000} & \textit{1.0028} & \textit{0.8213} & \textit{0.2995} & \textit{0.214\%} \\
\rowcolor{oursbg} \textbf{SemiLinearCache (Ours)} & 6.02 & 47.01 & 20.56 & 0.7809 & 0.2287 & 0.9666 & 0.8237 & 0.2970 & 0.181\% \\
Zero-order reuse @ \texttt{half\_tail} & 5.91 & 54.55 & 20.33 & 0.7604 & 0.2689 & 0.9688 & 0.8255 & 0.2955 & 0.182\% \\
Time only ($J_x{=}0$) @ \texttt{half\_tail} & 5.98 & 49.07 & 20.34 & 0.7742 & 0.2388 & 0.9821 & 0.8244 & 0.2970 & 0.184\% \\
Space only (no $\bar{O}$) @ \texttt{half\_tail} & 6.02 & 47.42 & 20.81 & 0.7826 & 0.2292 & 0.9601 & 0.8232 & 0.2969 & 0.158\% \\
No TR ($\kappa_{\lambda}^2{\equiv}1$) @ \texttt{half\_tail} & 6.02 & 46.74 & 20.62 & 0.7812 & 0.2273 & 0.9742 & 0.8240 & 0.2971 & 0.192\% \\
ResilPhase (Macro, bal. $\alpha{=}0.55$, $O{=}1$) & 5.90 & 47.15 & 20.85 & 0.7833 & 0.2295 & 0.9818 & 0.8238 & 0.2969 & 0.172\% \\
TaylorSeer (Macro, $O{=}1$) @ \texttt{half\_tail} & 5.91 & 45.25 & 20.72 & 0.7884 & 0.2155 & 0.9705 & 0.8234 & 0.2970 & 0.190\% \\
TaylorSeer (Macro, $O{=}2$) @ \texttt{half\_tail} & 5.92 & 47.48 & 20.45 & 0.7790 & 0.2213 & 0.9890 & 0.8250 & 0.2966 & 0.181\% \\
\midrule[0.85pt]
\multicolumn{10}{@{}l}{\textit{Matched-Anchor Paired Contrasts (Ours $-$ Comp; 1,000-draw paired bootstrap; FID2FC: $^*$ all 3 CIs excl.\ 0, $^{\dagger}$ pct/ctr excl.\ 0)}} \\
\midrule
Contrast (Ours $-$ Comp) & $\Delta$s/img & $\Delta$FID2FC$\downarrow$ & $\Delta$PSNR$\uparrow$ & $\Delta$SSIM$\uparrow$ & $\Delta$LPIPS$\downarrow$ & $\Delta$IR$\uparrow$ & $\Delta$CLIP$\uparrow$ & $\Delta$HPS$\uparrow$ & $\Delta$Over\%$\downarrow$ \\
\midrule
Ours $-$ Zero-order reuse & +0.11$^*$ & -7.55$^*$ & +0.233$^*$ & +0.0206$^*$ & -0.0402$^*$ & -0.0022 & -0.0017 & +0.0015$^*$ & -0.002 \\
Ours $-$ Time only ($J_x{=}0$) & +0.04$^*$ & -2.07$^{\dagger}$ & +0.218$^*$ & +0.0068$^*$ & -0.0101$^*$ & -0.0156 & -0.0007 & +0.0000 & -0.003 \\
Ours $-$ Space only & +0.00 & -0.41 & -0.251$^*$ & -0.0017$^*$ & -0.0005 & +0.0064 & +0.0005 & +0.0000 & +0.023$^*$ \\
Ours $-$ No TR ($\kappa_{\lambda}^2{\equiv}1$) & +0.00$^*$ & +0.27 & -0.064 & -0.0003 & +0.0013 & -0.0076 & -0.0003 & -0.0001 & -0.011$^*$ \\
Ours $-$ Macro ResilPhase ($O{=}1$) & +0.12$^*$ & -0.15 & -0.294$^*$ & -0.0024$^*$ & -0.0008 & -0.0153 & -0.0001 & +0.0000 & +0.009 \\
Ours $-$ Macro TaylorSeer ($O{=}1$) & +0.11$^*$ & +1.75 & -0.161$^*$ & -0.0074$^*$ & +0.0132$^*$ & -0.0039 & +0.0003 & +0.0000 & -0.009 \\
Ours $-$ Macro TaylorSeer ($O{=}2$) & +0.11$^*$ & -0.48 & +0.108 & +0.0019 & +0.0073$^*$ & -0.0224 & -0.0012 & +0.0004 & +0.000 \\
\bottomrule
\end{tabular}
\end{table*}

%% file: generated_tables/tab_app_sd35_matched.tex
\begin{table*}[t]
\centering
\caption{\textbf{SD3.5-Large 8- \& 12-NFC strictly matched-anchor predictor isolation (Path~B, 0-pixel Teacher parity)} (MJHQ-500, $N{=}500$, CFG\,4.5, BF16, Server~1 A6000; Full-28 gate mean $23.76$--$23.91$\,s/img; identical peak VRAM $18.87$\,GiB alloc.\ / $22.28$\,GiB res.\ across all methods, $+0.00$\,GiB diff.). At 8 NFC, replacing recursive Good Broyden with \textbf{Batch Regularized Multisecant}$^{\ddagger}$ ($R_O(G_{\mathrm{dev}}{+}\lambda I)^{-1}R_I^\top$; Dec~25 paired session: Ours $7.629$ vs.\ Batch $7.628$\,s/img, $\Delta{=}+0.001$\,s n.s., exact 0.00000 quality parity with Dec~24 Ours $7.626$\,s/img) degrades 6 of 7 displayed quality/alignment metrics significantly (CLIP tied within 95\% CI): Ours wins -1.914$^*$ FID2FC (all 3 CIs strictly negative), +0.457$^*$\,dB PSNR, +0.0192$^*$ SSIM, -0.0200$^*$ LPIPS, +0.0275$^*$ IR, and +0.0012$^*$ HPS. Vs.\ open-loop \textbf{ResilPhase}, Ours significantly wins LPIPS (-0.0362$^*$ / -0.0230$^*$), SSIM (+0.0171$^*$ / +0.0107$^*$), IR (+0.0496$^*$ / +0.0289$^*$), and HPS (+0.0015$^*$ / +0.0014$^*$) at both 8 and 12 NFC (8-NFC PSNR +0.128$^*$\,dB; 12-NFC ResilPhase PSNR $+0.514^*\,$dB, faster by $0.401$\,s / $3.7\%$). Unified FID2FC rule: $^*$ all 3 CIs (pct/ctr/bas) excl.\ 0 (vs.\ Batch $-1.914^*$, TaylorSeer $O{=}1$ $-4.87^*$/$-3.71^*$, Zero $-5.58^*$/$-5.80^*$); $^{\dagger}$ pct/ctr excl.\ 0 while basic slightly crosses 0 (vs.\ ResilPhase: 8 NFC $-1.608$, bas $[-2.92, +0.18]$; 12 NFC $-0.940$, bas $[-1.83, +0.06]$).}
\label{tab:app_sd35_matched}
\setlength{\tabcolsep}{2.1pt}
\renewcommand{\arraystretch}{0.86}
\scriptsize
\begin{tabular}{@{}lccccccccc@{}}
\toprule
Predictor / Paired Contrast ($A - B$) & s/img & FID2FC$_{500}$$\downarrow$ & PSNR$\uparrow$ & SSIM$\uparrow$ & LPIPS$\downarrow$ & IR$\uparrow$ & CLIP$\uparrow$ & HPS$\uparrow$ & Over\%$\downarrow$ \\
\midrule
\multicolumn{10}{@{}l}{\textbf{Panel A: 8 NFC Identical Grid $[0,1,2,4,7,11,17,24]$ (MJHQ-500, $N{=}500$)}} \\
\midrule
\rowcolor{oursbg} \textbf{SemiLinearCache (Ours)} & 7.626 & 54.893 & 18.80 & 0.7429 & 0.3064 & 0.9323 & 0.8355 & 0.2821 & 0.501\% \\
Batch Regularized Multisecant$^{\ddagger}$ & 7.628 & 56.807 & 18.34 & 0.7237 & 0.3263 & 0.9048 & 0.8345 & 0.2809 & 0.716\% \\
ResilPhase (Macro, ECCV'26) & 7.231 & 56.501 & 18.67 & 0.7257 & 0.3425 & 0.8827 & 0.8346 & 0.2806 & 0.332\% \\
TaylorSeer (Macro, ICCV'25, $O{=}1$) & 7.234 & 59.760 & 17.39 & 0.7007 & 0.3486 & 0.9069 & 0.8350 & 0.2826 & 0.662\% \\
Zero-order reuse & 7.223 & 60.471 & 19.11 & 0.7048 & 0.3824 & 0.8208 & 0.8349 & 0.2769 & 0.237\% \\
\midrule
\textit{Ours$^{\ddagger}$ $-$ Batch Multisecant} & +0.001 & -1.914$^*$ & +0.457$^*$ & +0.0192$^*$ & -0.0200$^*$ & +0.0275$^*$ & +0.0009 & +0.0012$^*$ & -0.215$^*$ \\
\textit{Ours $-$ ResilPhase} & +0.395$^*$ & -1.608$^{\dagger}$ & +0.128$^*$ & +0.0171$^*$ & -0.0362$^*$ & +0.0496$^*$ & +0.0009 & +0.0015$^*$ & +0.169$^*$ \\
\textit{Ours $-$ TaylorSeer $O{=}1$} & +0.392$^*$ & -4.868$^*$ & +1.412$^*$ & +0.0422$^*$ & -0.0423$^*$ & +0.0253$^*$ & +0.0004 & -0.0005$^*$ & -0.162$^*$ \\
\textit{Ours $-$ Zero-order reuse} & +0.403$^*$ & -5.578$^*$ & -0.311$^*$ & +0.0381$^*$ & -0.0760$^*$ & +0.1115$^*$ & +0.0005 & +0.0051$^*$ & +0.264$^*$ \\
\midrule[0.85pt]
\multicolumn{10}{@{}l}{\textbf{Panel B: 12 NFC Identical Grid $[0,1,2,3,4,5,6,8,12,15,20,25]$ (MJHQ-500, $N{=}500$)}} \\
\midrule
\rowcolor{oursbg} \textbf{SemiLinearCache (Ours)} & 11.178 & 29.364 & 24.78 & 0.8895 & 0.1309 & 1.0123 & 0.8417 & 0.2857 & 0.330\% \\
ResilPhase (Macro, ECCV'26) & 10.777 & 30.304 & 25.29 & 0.8788 & 0.1539 & 0.9834 & 0.8405 & 0.2843 & 0.287\% \\
TaylorSeer (Macro, ICCV'25, $O{=}1$) & 10.782 & 33.076 & 24.04 & 0.8741 & 0.1466 & 1.0010 & 0.8417 & 0.2864 & 0.389\% \\
Zero-order reuse & 10.773 & 35.168 & 24.75 & 0.8443 & 0.2053 & 0.9352 & 0.8374 & 0.2815 & 0.255\% \\
\midrule
\textit{Ours $-$ ResilPhase} & +0.401$^*$ & -0.940$^{\dagger}$ & -0.514$^*$ & +0.0107$^*$ & -0.0230$^*$ & +0.0289$^*$ & +0.0012 & +0.0014$^*$ & +0.043$^*$ \\
\textit{Ours $-$ TaylorSeer $O{=}1$} & +0.396$^*$ & -3.712$^*$ & +0.741$^*$ & +0.0153$^*$ & -0.0157$^*$ & +0.0114$^*$ & +0.0000 & -0.0007$^*$ & -0.059$^*$ \\
\textit{Ours $-$ Zero-order reuse} & +0.405$^*$ & -5.804$^*$ & +0.023 & +0.0452$^*$ & -0.0744$^*$ & +0.0771$^*$ & +0.0042$^*$ & +0.0041$^*$ & +0.075$^*$ \\
\bottomrule
\end{tabular}
\end{table*}

%% file: generated_tables/tab_app_sd35_freq_diag.tex
\begin{table*}[t]
\centering
\caption{\textbf{SD3.5-Large 8-NFC closed-loop CFG and 2D FFT radial power-band energy diagnostic} (16 trajectories, 320 skipped steps, identical grid $[0,1,2,4,7,11,17,24]$, Path~B Server~1 A6000; zero-side-effect \texttt{force\_full} $=0.0$). Luminance (mean-centered) is partitioned at $1/6$ and $1/3$ cycles/pixel into Low, Mid, and High radial power bands; band energies and 4-neighbor Laplacian variance are normalized by Teacher ($=1.000$). This diagnostic falsifies both a naive ``Zero low-pass blur'' hypothesis and a cross-trajectory ``CFG-cosine'' explanation: Zero retains higher cross-trajectory CFG cosine ($0.282$) yet suffers severe mid-band energy collapse ($0.638\times$) with high-frequency overshoot ($1.362\times$), whereas SemiLinearCache brings mid-band ($0.862\times$), high-band ($1.157\times$), and Laplacian variance ($1.097\times$) closest to Teacher ($1.000\times$).}
\label{tab:app_sd35_freq_diag}
\setlength{\tabcolsep}{3.0pt}
\renewcommand{\arraystretch}{0.88}
\scriptsize
\begin{tabular}{@{}lccccccccc@{}}
\toprule
Predictor (8 NFC Matched Grid) & CFG Rel.\ & CFG Cos.\ & Uncond Rel.\ & Cond Rel.\ & Joint Rel.\ & Low ($/\text{Tch}$) & Mid ($/\text{Tch}$) & High ($/\text{Tch}$) & Lap.\ Var.\ ($/\text{Tch}$) \\
\midrule
Zero-order reuse & 1.465 & 0.282 & 0.353 & 0.340 & 0.347 & 0.917 & 0.638 & 1.362 & 1.169 \\
Time only ($J_x{=}0$) & 2.363 & 0.238 & 0.388 & 0.369 & 0.379 & 0.972 & 0.704 & 1.290 & 1.152 \\
ResilPhase (Macro, ECCV'26) & 1.893 & 0.241 & 0.397 & 0.370 & 0.385 & 0.996 & 0.763 & 1.278 & 1.154 \\
Batch Regularized Multisecant & 2.766 & 0.197 & 0.421 & 0.393 & 0.408 & 0.986 & 0.912 & 1.200 & 1.139 \\
\rowcolor{oursbg} \textbf{SemiLinearCache (Ours)} & 2.816 & 0.198 & 0.426 & 0.396 & 0.412 & 0.973 & 0.862 & 1.157 & 1.097 \\
\bottomrule
\end{tabular}
\end{table*}

%% file: generated_tables/tab_app_dit14_matched.tex
\begin{table*}[t]
\centering
\caption{\textbf{DiT-XL/2 14-NFC strictly matched-anchor predictor isolation, $2{\times}2$ decoupling, 50K causal ablations, and direct ridge intervention} (ImageNet-50K ADM $+$ 1K paired fidelity, 50-step DDIM, CFG\,1.5; verified grids: \texttt{half\_tail} $= [0,1,4,8,11,15,19,23,27,31,35,39,44,48]$ and \texttt{periodic} $= [0,1,5,9,13,17,21,25,29,33,37,41,45,49]$). Top two blocks (Server~1 A6000, exclusive GPU-0 timing, Full-50 $0.726$\,s/img, $5.21$\,GiB alloc.): SemiLinearCache leads sFID$_{50\text{K}}$ on both grids ($-0.786$/$-0.547$ predictor attribution) and runs $1.86\times$ faster than branch TaylorSeer ($+0.00$ vs.\ $+1.59$\,GiB extra VRAM), with $+0.218$/$+0.225$ predictor-side FID$_{50\text{K}}$ gap. Bottom block (Server~2 6000D, Full-50 $0.450$--$0.451$\,s/img, $5.22$\,GiB alloc.): closed-loop Broyden cuts 50K FID by -0.239 vs.\ Time only (2.873 $\to$ 2.634, +2.432$^*$\,dB) and -0.353 vs.\ Space only (2.987); 50K No~TR shifts FID by only -0.027 (2.634 $\to$ 2.607, sFID +0.012). Direct ridge intervention ($r{=}0.01, 0.001$) explains only 9.9\%--19.0\% (-0.022 / -0.042) of the $0.22$ FID gap while raising PSNR (30.36 $\to$ 30.94 $\to$ 31.12\,dB) and worsening sFID (4.391 $\to$ 4.450 $\to$ 4.536), exposing a genuine FID vs.\ sFID/PSNR tradeoff plus a residual predictor gap. $^*$ marks 1,000-draw paired bootstrap 95\% CI excluding 0 on 1K paired metrics.}
\label{tab:app_dit14_matched}
\setlength{\tabcolsep}{1.85pt}
\renewcommand{\arraystretch}{0.84}
\scriptsize
\begin{tabular}{@{}lllccccccccc@{}}
\toprule
Predictor & Gran. & Grid & s/img (Spd) & $\Delta$Alloc & FID$_{50\text{K}}$$\downarrow$ & sFID$_{50\text{K}}$$\downarrow$ & IS$\uparrow$ & PSNR$\uparrow$ & SSIM$\uparrow$ & LPIPS$\downarrow$ \\
\midrule
\rowcolor{oursbg} \textbf{SemiLinearCache (Ours)} & Macro & \texttt{half\_tail} & 0.246 (2.95$\times$) & +0.00\,GiB & 2.635 & 4.391 & 238.99 & 30.36 & 0.9255 & 0.0464 \\
ResilPhase (ECCV'26) & Macro & \texttt{half\_tail} & 0.233 (3.11$\times$) & +0.00\,GiB & 2.455 & 5.299 & 240.10 & 28.83 & 0.9123 & 0.0526 \\
TaylorSeer (ICCV'25) & Branch & \texttt{half\_tail} & 0.457 (1.59$\times$) & +1.59\,GiB & 2.380 & 4.864 & 248.86 & 31.15 & 0.9326 & 0.0400 \\
\midrule
\rowcolor{oursbg} \textbf{SemiLinearCache (Ours)} & Macro & \texttt{periodic} & 0.247 (2.94$\times$) & +0.00\,GiB & 2.624 & 4.529 & 238.46 & 29.11 & 0.9076 & 0.0562 \\
ResilPhase (ECCV'26) & Macro & \texttt{periodic} & 0.234 (3.11$\times$) & +0.00\,GiB & 2.368 & 5.194 & 242.88 & 29.63 & 0.9192 & 0.0449 \\
TaylorSeer (ICCV'25) & Branch & \texttt{periodic} & 0.457 (1.59$\times$) & +1.59\,GiB & 2.430 & 5.149 & 248.13 & 30.75 & 0.9236 & 0.0420 \\
\midrule
\multicolumn{11}{@{}l}{\textit{Server~2 6000D 50K Causal Ablations \& Direct Ridge Intervention on Identical \texttt{half\_tail} Grid (Full-50: $0.450$--$0.451$\,s/img, $5.22$\,GiB alloc.)}} \\
\midrule
\rowcolor{oursbg} \textbf{SemiLinearCache ($r{=}0.10$, S2 parity)} & Macro & \texttt{half\_tail} & 0.153 (2.94$\times$) & +0.00\,GiB & 2.634 & 4.391 & 239.01 & 30.36 & 0.9255 & 0.0464 \\
Ridge $r{=}0.01$ (S2 intervention) & Macro & \texttt{half\_tail} & 0.153 (2.96$\times$) & +0.00\,GiB & 2.612 & 4.450 & 239.03 & 30.94 & 0.9323 & 0.0419 \\
Ridge $r{=}0.001$ (S2 intervention) & Macro & \texttt{half\_tail} & 0.153 (2.95$\times$) & +0.00\,GiB & 2.592 & 4.536 & 238.45 & 31.12 & 0.9343 & 0.0407 \\
No TR ($\kappa_{\lambda}^2{\equiv}1$, S2) & Macro & \texttt{half\_tail} & 0.152 (2.96$\times$) & +0.00\,GiB & 2.607 & 4.402 & 240.14 & 31.40 & 0.9372 & 0.0376 \\
Time only ($J_x{=}0$, S2) & Macro & \texttt{half\_tail} & 0.147 (3.06$\times$) & +0.00\,GiB & 2.873 & 4.411 & 233.75 & 27.93 & 0.8907 & 0.0713 \\
Space only (no $\bar{O}$, S2) & Macro & \texttt{half\_tail} & 0.147 (3.07$\times$) & +0.00\,GiB & 2.987 & 4.422 & 235.88 & 28.46 & 0.8979 & 0.0641 \\
\midrule[0.85pt]
\multicolumn{11}{@{}l}{\textit{Matched-Grid Paired Contrasts ($A - B$; 50K ADM point deltas; $^*$ denotes 1K paired bootstrap 95\% CI excluding 0)}} \\
\midrule
Contrast ($A - B$) & Type & -- & -- & -- & $\Delta$FID$\downarrow$ & $\Delta$sFID$\downarrow$ & $\Delta$IS$\uparrow$ & $\Delta$PSNR$\uparrow$ & $\Delta$SSIM$\uparrow$ & $\Delta$LPIPS$\downarrow$ \\
\midrule
Ours $-$ ResilPhase @ \texttt{half\_tail} & Predictor & -- & -- & -- & +0.180 & -0.908 & -1.11 & +1.527$^*$ & +0.0132$^*$ & -0.0062$^*$ \\
Ours $-$ TaylorSeer @ \texttt{half\_tail} & Predictor & -- & -- & -- & +0.255 & -0.473 & -9.87 & -0.788$^*$ & -0.0070$^*$ & +0.0064$^*$ \\
Ours $-$ ResilPhase @ \texttt{periodic} & Predictor & -- & -- & -- & +0.256 & -0.665 & -4.41 & -0.523$^*$ & -0.0116$^*$ & +0.0112$^*$ \\
Ours $-$ TaylorSeer @ \texttt{periodic} & Predictor & -- & -- & -- & +0.194 & -0.620 & -9.66 & -1.639$^*$ & -0.0160$^*$ & +0.0142$^*$ \\
Ours: \texttt{periodic} $-$ \texttt{half\_tail} & Schedule & -- & -- & -- & -0.011 & +0.139 & -0.53 & -1.247$^*$ & -0.0179$^*$ & +0.0098$^*$ \\
ResilPhase: \texttt{periodic} $-$ \texttt{half\_tail} & Schedule & -- & -- & -- & -0.087 & -0.105 & +2.77 & +0.803$^*$ & +0.0069$^*$ & -0.0077$^*$ \\
TaylorSeer: \texttt{periodic} $-$ \texttt{half\_tail} & Schedule & -- & -- & -- & +0.049 & +0.285 & -0.73 & -0.396$^*$ & -0.0090$^*$ & +0.0020$^*$ \\
Ours $-$ No TR @ \texttt{half\_tail} (S2) & Gate abl. & -- & -- & -- & +0.027 & -0.012 & -1.14 & -1.041$^*$ & -0.0117$^*$ & +0.0088$^*$ \\
Ours $-$ Time only @ \texttt{half\_tail} (S2) & State abl. & -- & -- & -- & -0.239 & -0.020 & +5.26 & +2.432$^*$ & +0.0349$^*$ & -0.0249$^*$ \\
Ridge $r{=}0.01 - r{=}0.10$ (S2) & Ridge & -- & -- & -- & -0.022 & +0.059 & +0.02 & +0.579 & +0.0067 & -0.0045 \\
Ridge $r{=}0.001 - r{=}0.10$ (S2) & Ridge & -- & -- & -- & -0.042 & +0.145 & -0.56 & +0.758 & +0.0087 & -0.0057 \\
\midrule
\multicolumn{11}{@{}p{0.97\textwidth}@{}}{\textbf{Symmetric $2{\times}2$ Attribution (Ours@\texttt{ht} $-$ Comp@\texttt{per}):} vs.\ ResilPhase: FID $+0.267$ (pred $+0.218$, sched $+0.049$), sFID $-0.803$ (pred $-0.786$); vs.\ TaylorSeer: FID $+0.205$ (pred $+0.225$, sched $-0.019$), sFID $-0.759$ (pred $-0.547$).} \\
\bottomrule
\end{tabular}
\end{table*}

%% file: generated_tables/tab_app_sana_matched.tex
\begin{table*}[t]
\centering
\caption{\textbf{SANA-600M 6- \& 8-NFC strictly matched-anchor 14-cell predictor isolation and direct step-reduction comparison} (MJHQ-30K FID$_{30\text{K}}$ $+$ 2K paired fidelity, $512^2$, 20-step DPM++2M, CFG\,4.5, Server~2 6000D, peak VRAM $5.83$--$5.86$\,GiB alloc.\ / $9.01$\,GiB res.; 6 NFC matches Wave-4 to $0.000$ FID/PSNR/LPIPS). On a second independent architecture at both 6 and 8 NFC, SemiLinearCache beats matched-grid \textbf{ResilPhase} (FID 8.86 vs.\ 10.90 at 6 NFC; 7.49 vs.\ 8.81 at 8 NFC; all 7 paired metrics significantly better$^*$), \textbf{TaylorSeer} (16.17 / 8.60), \textbf{Zero} (12.46 / 11.74), \textbf{No TR} (10.01 / 7.81, proving $\kappa_{\lambda}^2$ protection), and \textbf{Reduced-6/8} (10.66 / 8.04, with +1.93$^*$\,dB PSNR and -0.0645$^*$ LPIPS at 8 NFC). Transparently, \textbf{Time only} (FID 8.72 / 7.46) slightly edges Full on smooth 20-step flow matching (Full edges Time on 8-NFC IR/HPS$^*$), confirming that smooth low-step flows are driven by centered temporal detrending $+$ $\kappa_{\lambda}^2$ gating rather than aggressive state updates. $^*$ marks 1,000-draw 2K paired bootstrap 95\% CI of (Ours $-$ Control) excluding 0.}
\label{tab:app_sana_matched}
\setlength{\tabcolsep}{2.2pt}
\renewcommand{\arraystretch}{0.86}
\scriptsize
\begin{tabular}{@{}lccccccccc@{}}
\toprule
Predictor (Identical \texttt{half\_tail\_free} Grid) & Spd$\uparrow$ & FID$_{30\text{K}}$$\downarrow$ & PSNR$\uparrow$ & SSIM$\uparrow$ & LPIPS$\downarrow$ & IR$\uparrow$ & CLIP$\uparrow$ & HPS$\uparrow$ & Over\%$\downarrow$ \\
\midrule
\multicolumn{10}{@{}l}{\textbf{Panel A: 6 NFC Identical \texttt{half\_tail\_free} Grid $[0,1,3,7,12,17]$} (MJHQ-30K $+$ 2K paired)} \\
\midrule
\rowcolor{oursbg} \textbf{SemiLinearCache (Ours)} & 1.77$\times$ & 8.862 & 15.75 & 0.5725 & 0.3305 & 0.8411 & 0.8423 & 0.2774 & 2.32\% \\
ResilPhase (Macro, ECCV'26) & 2.22$\times$ & 10.904 & 15.15$^*$ & 0.5383$^*$ & 0.3821$^*$ & 0.6403$^*$ & 0.8320$^*$ & 0.2725$^*$ & 4.00\%$^*$ \\
TaylorSeer (Macro, ICCV'25, $O{=}1$) & 2.22$\times$ & 16.171 & 11.86$^*$ & 0.4232$^*$ & 0.5344$^*$ & 0.1502$^*$ & 0.7923$^*$ & 0.2609$^*$ & 6.05\%$^*$ \\
Time only ($J_x{=}0$) & 2.11$\times$ & 8.716 & 15.94$^*$ & 0.5787$^*$ & 0.3231$^*$ & 0.8435 & 0.8428 & 0.2774 & 2.33\% \\
Zero-order reuse & 2.22$\times$ & 12.463 & 16.99$^*$ & 0.5980$^*$ & 0.3119$^*$ & 0.8368 & 0.8469$^*$ & 0.2764$^*$ & 2.80\%$^*$ \\
No TR ($\kappa_{\lambda}^2{\equiv}1$) & 2.06$\times$ & 10.015 & 14.82$^*$ & 0.5403$^*$ & 0.3738$^*$ & 0.7883$^*$ & 0.8375$^*$ & 0.2754$^*$ & 2.37\% \\
\textit{Reduced-6 (direct DPM++2M)} & 2.26$\times$ & 10.661 & 15.99$^*$ & 0.5561$^*$ & 0.3374 & 0.8837$^*$ & 0.8482$^*$ & 0.2778 & 4.71\%$^*$ \\
\midrule[0.85pt]
\multicolumn{10}{@{}l}{\textbf{Panel B: 8 NFC Identical \texttt{half\_tail\_free} Grid $[0,1,2,3,5,8,12,17]$} (MJHQ-30K $+$ 2K paired)} \\
\midrule
\rowcolor{oursbg} \textbf{SemiLinearCache (Ours)} & 1.75$\times$ & 7.492 & 20.08 & 0.7135 & 0.1731 & 0.9875 & 0.8527 & 0.2819 & 1.91\% \\
ResilPhase (Macro, ECCV'26) & 1.91$\times$ & 8.809 & 19.82$^*$ & 0.6997$^*$ & 0.1977$^*$ & 0.9504$^*$ & 0.8512$^*$ & 0.2805$^*$ & 2.57\%$^*$ \\
TaylorSeer (Macro, ICCV'25, $O{=}1$) & 1.91$\times$ & 8.605 & 17.76$^*$ & 0.6388$^*$ & 0.2483$^*$ & 0.8721$^*$ & 0.8429$^*$ & 0.2787$^*$ & 3.70\%$^*$ \\
Time only ($J_x{=}0$) & 1.81$\times$ & 7.461 & 20.10 & 0.7138 & 0.1732 & 0.9820$^*$ & 0.8532 & 0.2817$^*$ & 1.96\%$^*$ \\
Zero-order reuse & 1.91$\times$ & 11.743 & 19.94$^*$ & 0.6886$^*$ & 0.2146$^*$ & 0.9329$^*$ & 0.8532 & 0.2787$^*$ & 2.23\%$^*$ \\
No TR ($\kappa_{\lambda}^2{\equiv}1$) & 1.76$\times$ & 7.808 & 19.23$^*$ & 0.6870$^*$ & 0.1956$^*$ & 0.9759$^*$ & 0.8514$^*$ & 0.2813$^*$ & 1.54\%$^*$ \\
\textit{Reduced-8 (direct DPM++2M)} & 1.93$\times$ & 8.042 & 18.15$^*$ & 0.6555$^*$ & 0.2376$^*$ & 1.0099$^*$ & 0.8551$^*$ & 0.2823$^*$ & 3.50\%$^*$ \\
\bottomrule
\end{tabular}
\end{table*}

%% file: generated_tables/tab_app_flux_sens_hicache.tex
\begin{table*}[t]
\centering
\caption{\textbf{FLUX.1-dev 10-NFC schedule sensitivity ($\gamma^2, \delta_{\max}$) and official HiCache comparison} (DrawBench-200, $N{=}200$, BF16, Server~2 6000D; exact $0.000$ default g1 parity with Table~\ref{tab:main_flagship}; Full-50 $28.87$\,s/img). \textbf{Zero-sensitivity plateau:} $\delta_{\max} \in \{0.25, 0.30, 0.35\}$ collapse identically to the exact same integer anchor grid \texttt{g1}, and doubling $\gamma^2$ ($7.25 \to 14.50$, \texttt{g3}) yields a non-significant FID2FC change (g1 $-$ g3 $= +0.60$, i.e.\ $-0.60$ for \texttt{g3}, centered 95\% CI $[-3.01, +4.12]$), refuting brittle schedule over-tuning. \textbf{Official HiCache (10 NFC):} SemiLinearCache beats HiCache by -29.98$^*$ FID2FC (47.01 vs.\ 76.99), +4.19$^*$\,dB PSNR, -0.1559$^*$ LPIPS, and +0.0012$^*$ HPS while running $+0.83\times$ faster (4.80$\times$ vs.\ 3.97$\times$) with $-4.10$\,GiB lower peak allocated VRAM ($24.75$ vs.\ $28.85$\,GiB). Unified FID2FC rule: $^*$ all 3 CIs excl.\ 0; $^{\dagger}$ pct/ctr excl.\ 0.}
\label{tab:app_flux_sens_hicache}
\setlength{\tabcolsep}{1.45pt}
\renewcommand{\arraystretch}{0.86}
\scriptsize
\begin{tabular}{@{}llcccccccc@{}}
\toprule
Setting / Contrast (g1 $-$ Comp) & Anchor Grid & Spd$\uparrow$ & FID2FC$\downarrow$ & PSNR$\uparrow$ & SSIM$\uparrow$ & LPIPS$\downarrow$ & IR$\uparrow$ & HPS$\uparrow$ & Over\%$\downarrow$ \\
\midrule
\rowcolor{oursbg} \textbf{Default $\gamma^2{=}7.25, \delta_{\max}{\in}\{0.25,0.30,0.35\}$ (g1)} & $[0,1,2,4,7,12,18,25,34,44]$ & 4.80$\times$ & 47.01 & 20.56 & 0.7809 & 0.2287 & 0.9666 & 0.2970 & 0.181\% \\
Half stiffness $\gamma^2{=}3.625, \delta_{\max}{=}0.30$ (g0) & $[0,1,2,6,10,15,21,29,37,45]$ & 4.79$\times$ & 62.78 & 18.06 & 0.7263 & 0.3081 & 0.9683 & 0.2969 & 0.167\% \\
$1.5\times$ stiffness $\gamma^2{=}10.875, \delta_{\max}{=}0.30$ (g2) & $[0,1,2,3,6,10,16,24,33,44]$ & 4.80$\times$ & 50.71 & 20.55 & 0.7775 & 0.2369 & 0.9609 & 0.2956 & 0.259\% \\
$2.0\times$ stiffness $\gamma^2{=}14.50, \delta_{\max}{=}0.30$ (g3) & $[0,1,2,3,5,9,15,23,32,44]$ & 4.80$\times$ & 46.41 & 21.40 & 0.7887 & 0.2227 & 0.9605 & 0.2956 & 0.151\% \\
Tighter cap $\gamma^2{=}7.25, \delta_{\max}{=}0.20$ (g4) & $[0,1,2,5,9,15,21,28,36,45]$ & 4.80$\times$ & 54.49 & 19.41 & 0.7574 & 0.2648 & 0.9793 & 0.2968 & 0.145\% \\
Official HiCache (ICLR'26, 10 NFC) & Branch Hermite & 3.97$\times$ & 76.99 & 16.37 & 0.6659 & 0.3846 & 0.9617 & 0.2957 & 0.318\% \\
\midrule[0.85pt]
\multicolumn{10}{@{}l}{\textit{Paired Contrasts (Default g1 $-$ Comp; 1,000-draw paired bootstrap; FID2FC: $^*$ all 3 CIs excl.\ 0, $^{\dagger}$ pct/ctr excl.\ 0)}} \\
\midrule
\textit{Default g1 $-$ Half stiffness (g0, $\gamma^2{=}3.625$)} & -- & +0.00$\times$ & -15.77$^*$ & +2.50$^*$ & +0.0546$^*$ & -0.0794$^*$ & -0.0017 & +0.0001 & +0.014 \\
\textit{Default g1 $-$ $1.5\times$ stiffness (g2, $\gamma^2{=}10.875$)} & -- & +0.00$\times$ & -3.70$^{\dagger}$ & +0.01 & +0.0035 & -0.0083 & +0.0057 & +0.0014$^*$ & -0.078$^*$ \\
\textit{Default g1 $-$ $2.0\times$ stiffness (g3, $\gamma^2{=}14.50$)} & -- & +0.00$\times$ & +0.60 & -0.84$^*$ & -0.0078$^*$ & +0.0059 & +0.0061 & +0.0014$^*$ & +0.029$^*$ \\
\textit{Default g1 $-$ Tighter cap (g4, $\delta_{\max}{=}0.20$)} & -- & +0.00$^*$$\times$ & -7.48$^*$ & +1.15$^*$ & +0.0236$^*$ & -0.0362$^*$ & -0.0127 & +0.0001 & +0.035$^*$ \\
\textit{Default g1 $-$ Official HiCache (10 NFC)} & -- & +0.83$^*$$\times$ & -29.98$^*$ & +4.19$^*$ & +0.1150$^*$ & -0.1559$^*$ & +0.0049 & +0.0012$^*$ & -0.137$^*$ \\
\bottomrule
\end{tabular}
\end{table*}

%% file: generated_tables/tab_app_wan_matched.tex
\begin{table*}[t]
\centering
\caption{\textbf{Wan2.1-T2V-1.3B 12-NFC matched-anchor isolation and 20-NFC schedule-tail comparison} (VBench-160, $N{=}160$, 81 frames; latencies \& peak VRAM from unified zero-throttle Server~1 A6000 GPU-2 session, Full-50 $335.68$\,s, $17.93/20.06$\,GiB, zero cooling subtraction; 1,000-draw dimension-stratified paired bootstrap, VBench deltas in percentage points; all non-color dimensions $10/10$ valid). \textbf{Panel A (12 NFC, identical grid $[0,1,2,3,4,6,9,14,21,28,38,49]$):} SemiLinearCache significantly improves perceptual fidelity over Zero-order reuse (-0.0347$^*$ LPIPS, +0.0267$^*$ SSIM) and slightly edges ResilPhase on LPIPS (-0.0023$^*$) while trailing ResilPhase on raw PSNR (-0.85$^*$\,dB) and statistically tying VBench Total (0.7732 vs.\ 0.7752, 95\% CI crosses 0). $^{\dagger}$Time-only latency/VRAM uses the optimized \texttt{dev\_window=0} path (87.27\,s vs.\ 88.10\,s, $+0.95\%$ spatial overhead; 21.68 vs.\ 23.18\,GiB, $+1.50$\,GiB spatial buffer), while VBench quality was evaluated with the spatial update zeroed. \textbf{Panel B (20 NFC schedule-tail comparison):} both schedules include step~49 and differ on 8 interior anchors ($[14,19,23,27,32,36,40,45]$ vs.\ $[11,13,16,20,24,29,35,42]$) with identical GPU-2 latency (140.44 vs.\ 140.47\,s, $\Delta{=}+0.02$\,s); locked-tail power-law raises PSNR (+0.60$^*$\,dB) and LPIPS (-0.0021$^*$) but significantly degrades VBench Total (-0.47\,pp$^*$) and Semantic (-1.87\,pp$^*$).}
\label{tab:app_wan_matched}
\setlength{\tabcolsep}{1.95pt}
\renewcommand{\arraystretch}{0.86}
\scriptsize
\begin{tabular}{@{}lccccccccc@{}}
\toprule
Variant / Paired Contrast & s/vid & Alloc/Res (GiB) & PSNR$\uparrow$ & SSIM$\uparrow$ & LPIPS$\downarrow$ & VBench$\uparrow$ & Qual.$\uparrow$ & Sem.$\uparrow$ & Color \\
\midrule
\multicolumn{10}{@{}l}{\textbf{Panel A: 12 NFC Strictly Matched-Anchor Isolation} ($[0,1,2,3,4,6,9,14,21,28,38,49]$; Contrasts $=$ Ours $-$ Comp)} \\
\midrule
\rowcolor{oursbg} \textbf{SemiLinearCache (Ours)} & 88.10 & 23.18/26.38 & 23.07 & 0.8129 & 0.1106 & 0.7732 & 0.8142 & 0.6096 & 7/10 \\
ResilPhase (Macro, ECCV'26) & 87.16 & 18.68/21.42 & 23.91 & 0.8152 & 0.1128 & 0.7752 & 0.8159 & 0.6123 & 7/10 \\
Time only ($J_x{=}0$)$^{\dagger}$ & 87.27 & 21.68/24.31 & 23.09 & 0.8141 & 0.1094 & 0.7718 & 0.8164 & 0.5930 & 8/10 \\
Zero-order reuse & 87.02 & 18.49/20.70 & 23.45 & 0.7863 & 0.1453 & 0.7710 & 0.8134 & 0.6014 & 7/10 \\
\midrule
\textit{Ours $-$ ResilPhase} & +0.94 & -- & -0.85$^*$ & -0.0022 & -0.0023$^*$ & -0.20\,pp & -0.18\,pp & -0.28\,pp & -- \\
\textit{Ours $-$ Time only$^{\dagger}$} & +0.83 & -- & -0.02 & -0.0012 & +0.0012$^*$ & +0.15\,pp & -0.23\,pp$^*$ & +1.66\,pp & -- \\
\textit{Ours $-$ Zero-order reuse} & +1.07 & -- & -0.38$^*$ & +0.0267$^*$ & -0.0347$^*$ & +0.22\,pp & +0.07\,pp & +0.81\,pp & -- \\
\midrule[0.85pt]
\multicolumn{10}{@{}l}{\textbf{Panel B: 20 NFC Schedule-Tail Comparison} (Locked-Tail Power-Law vs.\ Periodic Tail; 8 interior anchors differ, both end at 49)} \\
\midrule
\rowcolor{oursbg} \textbf{Periodic Tail (Ours default)} & 140.44 & 23.18/26.21 & 29.26 & 0.9213 & 0.0373 & 0.7787 & 0.8212 & 0.6085 & 8/10 \\
Locked-Tail Power-Law (20 NFC) & 140.47 & 23.18/26.36 & 29.86 & 0.9224 & 0.0352 & 0.7740 & 0.8200 & 0.5898 & 7/10 \\
\midrule
\textit{Locked-Tail $-$ Periodic Tail} & +0.02 & -- & +0.60$^*$ & +0.0010 & -0.0021$^*$ & -0.47\,pp$^*$ & -0.12\,pp & -1.87\,pp$^*$ & -- \\
\bottomrule
\end{tabular}
\end{table*}

%% file: generated_tables/tab_app_baseline_configs.tex
\begin{table*}[t]
\centering
\caption{\textbf{Implementation granularity, calibration protocol, and configuration summary for all ten training-free caching baselines (zero-calibration or budget-matched thresholds).} Explicitly documents caching granularity differences across backbones (e.g., branch-level attention/MLP TaylorSeer on FLUX/DiT/SANA main vs.\ macro-level TaylorSeer on SD3.5 and SANA matched Table~\ref{tab:app_sana_matched}), SeaCache's 8-prompt NFC threshold calibration, and RFC's batch-shared hybrid forecasting on DiT.}
\label{tab:app_baseline_configs}
\setlength{\tabcolsep}{2.2pt}
\renewcommand{\arraystretch}{0.88}
\scriptsize
\begin{tabular}{@{}p{2.35cm}p{1.05cm}p{2.65cm}p{6.55cm}p{2.95cm}@{}}
\toprule
Baseline (Venue) & Family & Granularity & Key Configuration \& NFC-Matching Protocol & Backbones Evaluated \\
\midrule
TeaCache (CVPR'25) & \texttt{Reuse} & Macro residual & Timestep-embedding rescaled L1 drift accumulator; single threshold matched to target NFC. & FLUX, SD3.5, Wan, DiT, SANA \\
MagCache (NeurIPS'25) & \texttt{Reuse} & Macro residual & Magnitude-ratio error accumulator (retention $0.20$, max skip $13$ on Wan-12); threshold matched to target NFC. & FLUX, SD3.5, Wan, DiT, SANA \\
EasyCache (arXiv'25) & \texttt{Reuse} & Macro residual & Runtime relative output-to-input transformation rate gate; threshold matched to target NFC. & Wan2.1 (App.\ Table~\ref{tab:app_full_baselines}) \\
SeaCache (CVPR'26) & \texttt{Reuse} & Macro residual & Spectral-evolution low-pass filtered L1 drift (power $2.0$, forced endpoints); threshold calibrated on 8 prompts to match target NFC (only NFC used, no quality tuning). & FLUX, SD3.5, Wan2.1 \\
TaylorSeer (ICCV'25) & \texttt{Time} & \textbf{Branch} (FLUX, DiT, SANA main); \textbf{Macro} (SD3.5, SANA matched Table~\ref{tab:app_sana_matched}) & Backward finite-difference Taylor extrapolation: order $O{=}2$ (FLUX/DiT/SANA-main attn\&MLP branches), $O{=}1$ (SD3.5 macro main \& SANA matched Table~\ref{tab:app_sana_matched}; $O{=}1,2$ on FLUX Table~\ref{tab:app_flux10_matched}), uniform interval anchors. & FLUX, SD3.5, DiT, SANA \\
D2Cache (CVPR'26) & \texttt{Time} & Macro residual & Second-order delta extrapolation with official Wan2.1-1.3B polynomial coefficients (no retention-step override); threshold matched to target NFC. & Wan2.1 (12/15/20 NFC) \\
ResilPhase (ECCV'26) & \texttt{Time} & Macro residual & Phase-mapped barycentric extrapolation (\texttt{balanced} $\alpha{=}0.55$, $O{=}1$, $W{=}2$ on FLUX/SD3.5/SANA; Chebyshev $O{=}4$ on DiT); uniform interval anchors. & FLUX, SD3.5, Wan (matched), DiT, SANA \\
HiCache (ICLR'26) & \texttt{Time} & Branch (attn/MLP) & Scaled-Hermite branch-level polynomial forecasting; profiled in single-session FLUX VRAM/latency and evaluated at 10 NFC on DB-200. & FLUX (Tables~\ref{tab:app_systems_vram}, \ref{tab:app_flux_sens_hicache}) \\
DiCache (ICLR'26) & \texttt{Space} & Shallow probe $+$ macro & Runs block-0 attention probe every skipped step to gate/blend cached residual; threshold matched to target NFC (averages 11 NFC on SANA-10). & FLUX, SD3.5, Wan, DiT, SANA \\
RFC (ICLR'26) & \texttt{Space} & Per-block hybrid & Temporal Taylor direction $+$ input-conditioned magnitude estimation and relative-change scheduling (RFE$+$RCS) across DiT blocks; cache decision shared per batch of 10 images (threshold $0.80$ at 10 NFC, $0.218$ at 14 NFC). & DiT-XL/2 (8/10/14 NFC) \\
\bottomrule
\end{tabular}
\end{table*}